\documentclass[11pt]{article}

\usepackage[preprint]{acl}

\usepackage{times}
\usepackage{latexsym}
\usepackage[T1]{fontenc}
\usepackage[utf8]{inputenc}
\usepackage{microtype}
\usepackage{inconsolata}
\usepackage{graphicx}
\usepackage{amsmath}
\usepackage{booktabs}
\usepackage{multirow}
\usepackage{array}
\usepackage{tabularx}
\usepackage{dblfloatfix}
\usepackage{adjustbox}
\usepackage{colortbl}
\usepackage{placeins}
\usepackage{amssymb}
\usepackage{algorithm} 
\usepackage{algpseudocode}
\usepackage{tikz}
\usepackage{pgfplots}
\pgfplotsset{compat=1.17}
\usetikzlibrary{patterns,arrows.meta,positioning,calc}
\usepgfplotslibrary{groupplots}
\definecolor{cBlue}{HTML}{2A78D6}
\definecolor{cOrange}{HTML}{EB6834}
\definecolor{cGreen}{HTML}{1BAF7A}
\definecolor{cYellow}{HTML}{EDA100}
\definecolor{cPink}{HTML}{E87BA4}
\definecolor{cInk}{HTML}{0B0B0B}
\definecolor{cInkTwo}{HTML}{52514E}
\definecolor{cGrid}{HTML}{E6E5E1}
\pgfplotsset{
  paperaxis/.style={
    axis lines*=left,
    axis line style={cInkTwo},
    tick style={cInkTwo},
    tick label style={font=\scriptsize, color=cInkTwo},
    label style={font=\footnotesize, color=cInk},
    title style={font=\footnotesize, color=cInk},
    legend style={draw=none, fill=none, font=\scriptsize, text=cInk},
    legend cell align=left,
  },
  paperbars/.style={
    paperaxis,
    ybar,
    ymajorgrids, grid style={cGrid},
    xtick style={draw=none},
    enlarge x limits=0.1,
    ymin=0,
  },
  series1/.style={fill=cBlue, draw=white},
  series2/.style={fill=cOrange, draw=white, postaction={pattern=north east lines, pattern color=white}},
  series3/.style={fill=cGreen, draw=white, postaction={pattern=dots, pattern color=white}},
  barlabels1/.style={nodes near coords={\pgfmathprintnumber[fixed,precision=1]{\pgfplotspointmeta}},
                     every node near coord/.append style={font=\tiny, color=cInk, rotate=0}},
  barlabels0/.style={nodes near coords={\pgfmathprintnumber[fixed,precision=0]{\pgfplotspointmeta}},
                     every node near coord/.append style={font=\tiny, color=cInk}},
  barlabels2/.style={nodes near coords={\pgfmathprintnumber[fixed,fixed zerofill,precision=2]{\pgfplotspointmeta}},
                     every node near coord/.append style={font=\tiny, color=cInk}},
}

\DeclareRobustCommand{\secref}[1]{\hyperref[#1]{\S\ref*{#1}}}
\newcommand{\entgood}[1]{{\setlength{\fboxsep}{1pt}\colorbox{cGreen!18}{\textcolor{cGreen!55!black}{\textbf{#1}}}}}
\newcommand{\entbad}[1]{{\setlength{\fboxsep}{1pt}\colorbox{cPink!18}{\textcolor{red!65!black}{\textit{#1}}}}}
\usepackage{etoolbox}
\title{Streaming Contextual Biasing for On-Device Speech LLMs}

\author{Mohammad Sadegh Rasooli \and Chao-Wei Huang \and Suwon Shon \\
        Meta Reality Labs \\ \{rasooli, chaoweihuang, sshon\}@meta.com }

\begin{document}
\maketitle

\begin{abstract}
Prompt-based contextual biasing, which gives a speech large language model (speech LLM) a list of relevant names in its prompt, improves automatic speech recognition, but current models are too large and too slow with long lists for devices such as wearables. We bring prompt-based biasing to a small streaming speech LLM through two parallel efforts. For \textbf{accuracy}, biasing supervised fine-tuning (SFT) on lists that mix true entities with many distractors is followed by \textbf{biasing-aware reinforcement learning} (RL) that rewards the right list entries and penalizes wrong ones. For \textbf{efficiency}, \textbf{batch-shared lists} let training utterances share one list, \textbf{masked list attention} exposes the list to only a few decoder layers, and a train-free \textbf{per-step top-k retrieval} keeps only the best-matching entries visible at each step. With 1000-entry lists, the model reduces word error rate (WER) by \textbf{10\%} on six public test sets, with \textbf{69\%} fewer entity-word errors, and by \textbf{46\%} on non-public test sets with each user's contact list, all relative to non-biasing baselines. On device with 4-bit weights, top-k retrieval makes each decoding step \textbf{1.9X} faster than attending to the whole list, and without a list, the model stays within 0.2 WER points of a model trained without lists.

\end{abstract}

\section{Introduction}
\label{sec:introduction}

\begin{figure}[t]
\centering
\resizebox{\columnwidth}{!}{%
\begin{tikzpicture}[
    font=\scriptsize,
    box/.style={draw=cInkTwo, rounded corners=3pt, line width=0.6pt, align=center, fill=white, inner sep=3pt, minimum height=0.8cm},
    outbox/.style={draw=cInkTwo, rounded corners=3pt, line width=0.5pt, align=left, fill=white, inner sep=3pt, minimum width=2.5cm},
    arr/.style={-{Stealth[length=4pt]}, line width=0.6pt, color=cInkTwo},
  ]
  \fill[cInkTwo] (0.45,1.95) circle (0.17);
  \fill[cInkTwo] (0.13,1.45) .. controls (0.13,1.80) and (0.77,1.80) .. (0.77,1.45) -- cycle;
  \node[draw=cInkTwo, rounded corners=4pt, fill=cYellow!15, inner sep=2.5pt, font=\scriptsize\itshape]
       (say) at (1.55,2.45) {``Call Mikayla''};
  \draw[cInkTwo, line width=0.5pt] (0.7,2.08) -- ([xshift=0.35cm]say.south west);

  \begin{scope}[shift={(0.2,-1.15)}]
    \draw[cInkTwo, line width=0.8pt, rounded corners=5pt, fill=white] (0,0) rectangle (1.55,2.05);
    \fill[cInkTwo] (0.62,1.93) rectangle (0.93,1.97);
    \node[font=\tiny\bfseries, anchor=west] at (0.12,1.74) {Contacts};
    \foreach \y/\n in {1.45/Maya, 1.15/Mehdi, 0.85/Mikayla, 0.55/Mina, 0.25/Mustafa} {
      \fill[cGrid] (0.22,\y) circle (0.08);
      \node[font=\tiny, anchor=west] at (0.34,\y) {\n};
    }
    \draw[cBlue, line width=0.7pt, rounded corners=2pt, fill=cBlue, fill opacity=0.12] (0.08,0.72) rectangle (1.47,0.98);
  \end{scope}
  \node[font=\tiny, text=cInkTwo] at (0.97,-1.33) {user's contact list};

  \node[box, minimum width=2.1cm] (base) at (3.45,1.55) {Speech LLM\\without list};
  \node[box, minimum width=2.1cm, draw=cBlue, fill=cBlue!8, line width=0.9pt] (ours) at (3.45,-0.05) {\textbf{Ours}: streaming\\speech LLM + list};

  \draw[arr] (0.85,1.55) -- (base.west);
  \draw[arr] (2.05,1.55) |- ([yshift=0.15cm]ours.west);
  \draw[arr, cOrange, dashed] (1.75,-0.25) -- node[below, font=\tiny, text=cOrange] {in prompt} ([yshift=-0.2cm]ours.west);

  \node[outbox] (o1) at (6.35,1.55) {call \textcolor{red!70!black}{\textbf{Michaela}} \textcolor{red!70!black}{$\times$}};
  \node[outbox, draw=cGreen, line width=0.8pt] (o2) at (6.35,-0.05) {call \textcolor{cGreen!60!black}{\textbf{Mikayla}} \textcolor{cGreen!60!black}{\ensuremath{\checkmark}}\\[-1pt]{\tiny\color{cInkTwo} matches the stored contact}};
  \draw[arr] (base.east) -- (o1.west);
  \draw[arr] (ours.east) -- (o2.west);
\end{tikzpicture}%
}%
\caption{Motivating example. The user says ``Call Mikayla''. Without the contact list, a speech LLM writes a common spelling such as Michaela, Makayla or Mikaela, so the call cannot be matched to a contact. With the contact list in its prompt, our streaming model writes the spelling of the stored contact.}
\label{fig:motivation}
\end{figure}
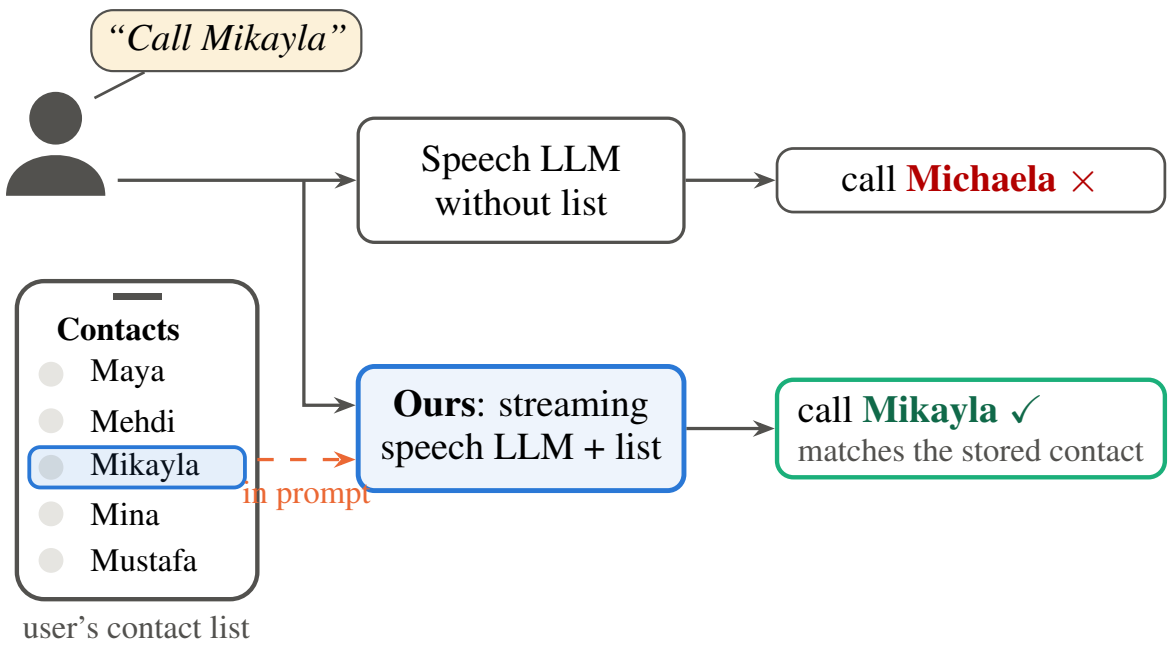

Automatic speech recognition (ASR) has become highly accurate since the early 2010s. Deep neural network acoustic models \citep{hinton-etal-2012-deep} reached human parity on conversational speech \citep{xiong-etal-2017-toward}. End-to-end models followed, such as connectionist temporal classification (CTC), attention-based encoder-decoders and transducers \citep{graves-etal-2006-connectionist,chan-etal-2016-listen,graves-2012-sequence}, together with Conformer encoders \citep{gulati-etal-2020-conformer}, self-supervised pretraining \citep{baevski-etal-2020-wav2vec} and large-scale weak supervision \citep{radford-etal-2022-robust}. Users, however, judge an assistant by whether it gets \textit{their} words right. When a user says ``call Mikayla'', a recognizer without context may write Michaela, Makayla or Mikaela. All of them are plausible spellings of the same sound, and only the user's contact list reveals which one is meant (Figure~\ref{fig:motivation}). Such names are rare or absent in training data, so a recognizer falls back on a common spelling or a similar-sounding word. \textbf{Contextual biasing} addresses this by giving the recognizer a list of entities that may occur, such as the user's contacts. It has long been part of production voice assistants \citep{aleksic-etal-2015-bringing,hall-etal-2015-composition,pundak-etal-2018-deep}.

Most existing biasing methods were designed for single-task, ASR-only models, whether end-to-end or not. They include weighted finite-state transducer (WFST) and shallow-fusion biasing at decoding time, neural list encoders attached to the acoustic model, and second-pass rescoring \citep{aleksic-etal-2015-bringing,williams-etal-2018-contextual,pundak-etal-2018-deep,yang-etal-2023-generative}. These methods need separate tuning and often run offline. They also fit poorly with an end-to-end speech LLM that is further fine-tuned to call tools or perform natural language understanding (NLU) directly from audio. Each of them adds a component built around a transcript, such as a decoding graph, a list encoder or a rescoring pass, but such a model need not produce a transcript at all. Prompt-based biasing fits this setting naturally, because a speech LLM \citep{fathullah-etal-2024-prompting,tang-etal-2023-salmonn,chu-etal-2023-qwen} reads the list as ordinary prompt text. These models, however, are large and run offline. A long prompt also stays costly on a device even when its keys and values are cached, because a streaming decoder attends to every cached list token at every step. On a related on-device model with global attention in every layer, a cached 1000-name list makes each decoding step 10x slower.

We propose an approach that brings prompt-based biasing to a small streaming speech LLM. For accuracy, biasing supervised fine-tuning (SFT) trains the model on lists that mix true entities with random distractors (\secref{sec:biasing_sft}). Biasing-aware reinforcement learning (RL) then rewards the right list entries and penalizes distractors (\secref{sec:biasing_aware_reinforcement_learning}). For speed, batch-shared lists cut the training cost, and masked list attention exposes the list to only 4 of the 14 decoder layers (\secref{sec:masked_list_attention}). At inference, a train-free per-step top-$k$ retrieval keeps only the best-matching entries visible at each step (\secref{sec:per_step_top_k_list_retrieval}). The same decoder also acts as the endpointer.

Our contributions are threefold. First, we build an accurate streaming biasing model that has the lowest entity error of any published streaming system on the IS21 benchmark and stays robust when no list is given. Second, we propose efficiency techniques that keep most of this accuracy while removing most of the list's per-step cost. Third, we evaluate the approach on six public and four non-public test sets. With 1000-entry lists, top-$k$ retrieval reduces word error rate (WER) by 9\% and entity-word errors by 62\% on the public sets, both relative to a non-biasing baseline. With 4-bit weights in our on-device runtime, it makes each decoding step 1.9 times faster than attending to the whole list. On the non-public sets, the model reduces WER by 46\% relative on average.

\section{Problem Formulation}
\label{sec:background}
\label{sec:formulation}

\label{sec:form_asr}
Let $\mathbf{x}$ be an audio signal and $\mathbf{y}^\star$ its reference transcript over a text vocabulary $\mathcal{V}$. A streaming encoder maps the audio to embeddings $\mathbf{a}_1,\dots,\mathbf{a}_M$, one every $\tau$ seconds (the last one possibly an empty end-of-audio embedding), each depending only on audio up to a fixed look-ahead. The decoder reads a single interleaved stream
\begin{equation}
  \mathbf{z} = \big(\mathbf{p},\, \mathbf{a}_1, \mathbf{s}_1,\, \dots,\, \mathbf{a}_M, \mathbf{s}_M\big),
\end{equation}
where $\mathbf{p}$ is the token sequence of the system prompt and $\mathbf{s}_m$ is the (possibly empty) sequence of text tokens emitted after reading $\mathbf{a}_m$, closed by a special token $\langle\text{next}\rangle$ that tells the decoder to read the next audio embedding. The last segment ends with the end-of-turn token $\langle\text{eos}\rangle$ instead. A model without biasing uses a fixed prompt $\mathbf{p}_0$, such as a plain transcription instruction, or any other prompt that later tasks, such as tool calling, can reuse. In training, each word $u$ goes to the first step whose audio extends a commit delay $\Delta$ past the word's end time $e_u$ from forced alignment:
\begin{equation}
  m_u = \min\big(\big\lceil (e_u + \Delta)/\tau \big\rceil,\; M\big) ,
\end{equation}
so $\mathbf{s}_m$ holds the tokens of the words with $m_u = m$, followed by $\langle\text{next}\rangle$ for $m < M$ and by $\langle\text{eos}\rangle$ for $m = M$. When words are due after the audio ends, we append an empty audio embedding as $\mathbf{a}_M$, so they go to the last segment. The model factorizes the text stream $\mathbf{y} = (\mathbf{s}_1,\dots,\mathbf{s}_M)$ causally:
\begin{equation}
  p_\theta(\mathbf{y} \mid \mathbf{x}, \mathbf{p}) = \prod_{m=1}^{M} \prod_{j=1}^{|\mathbf{s}_m|} p_\theta\big(s_{m,j} \mid c_{m,j}\big),
  \label{eq:stream_factor}
\end{equation}
where the context $c_{m,j}$ is the prefix of $\mathbf{z}$ that precedes $s_{m,j}$. Indexing generated tokens by $t$, we write this prefix as the decoder state $h_t$. Greedy streaming decoding emits the most likely token at each step and reads the next audio embedding whenever it emits $\langle\text{next}\rangle$.

\paragraph{Biasing prompt.}
\label{sec:form_bias}
A biasing list $\mathcal{B} = (b_1,\dots,b_N)$ is a list of entity strings. The tokenizer turns entry $b_i$ into $|b_i|$ tokens at the prompt positions $J_i$. The biasing prompt is
\begin{equation}
  \mathbf{p}(\mathcal{B}) = \mathbf{p}_{\text{inst}} \,\Vert\, b_1, b_2, \dots, b_N \,\Vert\, \mathbf{p}_{\text{end}},
  \label{eq:bias_prompt}
\end{equation}
and the model is the same factorization, Eq.~\eqref{eq:stream_factor}, with $\mathbf{p} = \mathbf{p}(\mathcal{B})$.

\section{Our Approach}
\label{sec:method}

We describe the model (\secref{sec:streaming_speech_llm}), its training with biasing SFT and biasing-aware RL (\secref{sec:model_training}), and efficient decoding with masked list attention and per-step top-$k$ retrieval (\secref{sec:efficient_decoding}).

\subsection{Model Architecture}
\label{sec:streaming_speech_llm}
\begin{figure}[t]
\centering
\resizebox{\linewidth}{!}{%
\begin{tikzpicture}[
    font=\scriptsize,
    box/.style={draw=cInkTwo, rounded corners=3pt, line width=0.6pt, align=center, fill=white, inner sep=2pt, font=\scriptsize},
    layer/.style={draw=black!25, rounded corners=2pt, line width=0.4pt, minimum width=3.0cm, minimum height=0.36cm,
                  font=\scriptsize, text=cInkTwo, fill=white},
    vislayer/.style={layer, draw=cBlue, line width=1pt, fill=cBlue!8, text=cInk},
    arr/.style={-{Stealth[length=4pt]}, line width=0.6pt, color=cInkTwo},
    listarr/.style={arr, color=cOrange, dashed},
    topkarr/.style={arr, color=cGreen},
  ]
  \foreach \i in {0,...,13} {
    \node[layer] (L\i) at (5.0, 0.46*\i) {Layer \i\quad list masked};
  }
  \foreach \i in {1,5,9,13} {
    \node[vislayer] (L\i) at (5.0, 0.46*\i) {Layer \i\quad list visible};
  }
  \node[font=\footnotesize\bfseries, text=cInk] at (5.0, 6.55) {Decoder, 14 layers};

  \node[box, minimum width=2.3cm, minimum height=0.6cm] (audio) at (1.15, 0.0) {Audio (16\,kHz)};
  \node[box, minimum width=2.3cm, minimum height=1.0cm] (enc) at (1.15, 1.6) {Streaming audio\\encoder (100M)\\12.5 frames/s};
  \node[box, minimum width=2.3cm, minimum height=0.8cm] (txt) at (1.15, 3.2) {Transcript so far\\(500\,ms behind)};
  \node[box, draw=cOrange, fill=cOrange!8, minimum width=2.3cm, minimum height=1.3cm] (prompt) at (1.15, 5.1)
       {System prompt:\\instruction +\\entity list};
  \node[box, minimum width=3.0cm, minimum height=0.45cm] (inter) at (5.0, -0.85) {Interleaved audio embeddings and text};
  \draw[arr] (audio) -- (enc);
  \draw[arr] (enc.east) -- ++(0.35,0) |- ([yshift=-0.08cm]inter.west);
  \draw[arr] (txt.east) -- ++(0.6,0) |- ([yshift=0.08cm]inter.west);
  \draw[arr] (inter.north) -- (L0.south);
  \foreach \i in {1,5,9,13} { \draw[listarr] (prompt.east) -- (L\i.west); }

  \node[box, draw=cGreen, fill=cGreen!8, minimum width=3.1cm, minimum height=1.2cm] (topk) at (8.95, 3.7)
       {Top-$k$ retrieval (inference):\\one global head scores entries,\\top $k$ kept for next step};
  \node[box, minimum width=3.1cm, minimum height=0.9cm] (out) at (8.95, 6.0)
       {Streaming transcript\\``\ldots{} the wetar strait\\separates wetar from timor''};
  \draw[topkarr] (L13.east) -- (topk.north west);
  \draw[topkarr, dashed] (topk.south west) -- (L5.east);
  \node[font=\tiny, text=cInkTwo, align=center] at (8.95, 2.45) {visible-entry mask fed back\\to layers 1, 5, 9, 13};
  \draw[arr] (L13.east) ++(0,0.1) -- (out.west);
  \node[font=\tiny, text=cInk, align=left, anchor=north west] at (7.4, 1.2)
       {Training: masked SFT, then RL\\with a WER + list-pick reward};
\end{tikzpicture}%
}%
\caption{Model overview. The entity list sits in the system prompt but is visible only to four decoder layers. At inference, top-$k$ retrieval keeps only the $k$ highest-scoring entries visible at each step after the first.}
\label{fig:f1}
\end{figure}
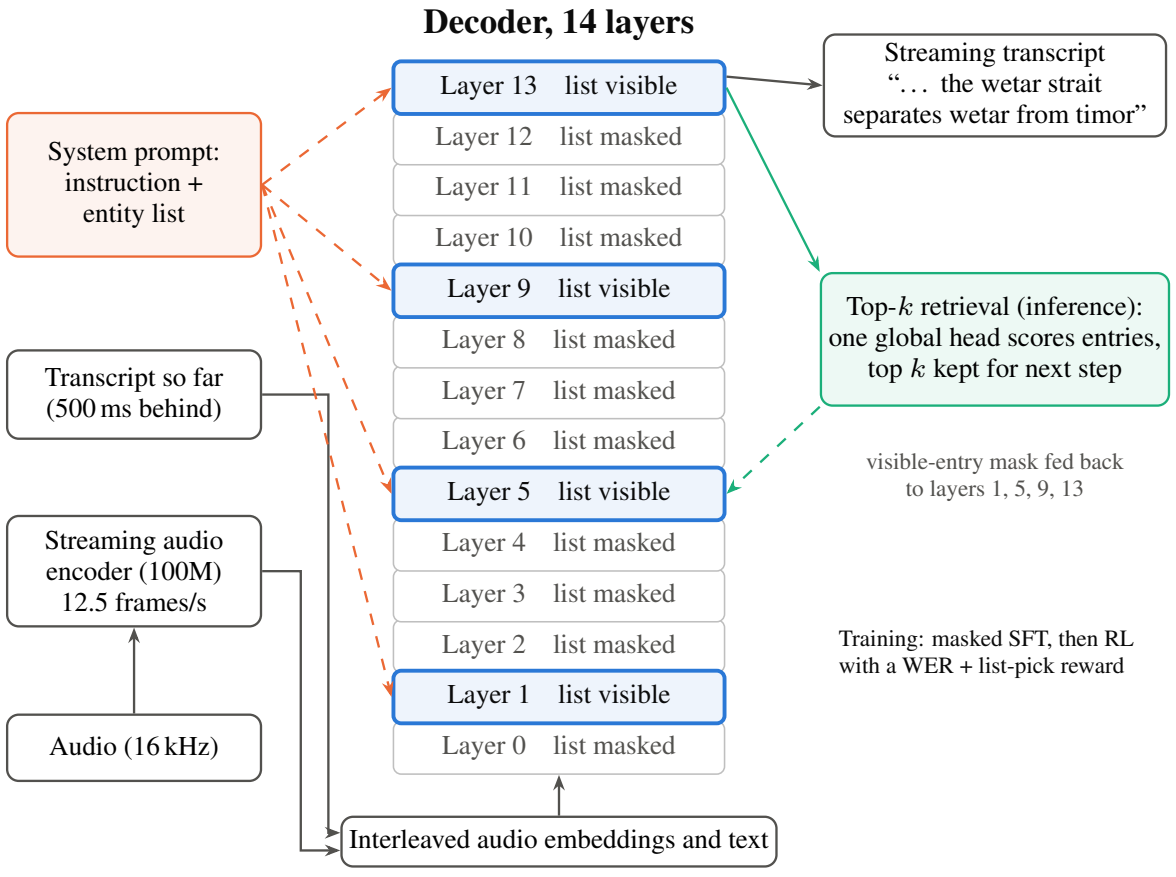

Our model (Figure~\ref{fig:f1}) is a decoder-only transformer on a streaming audio encoder. The encoder is an Emformer-style transformer \citep{shi-etal-2021-emformer} with Conformer convolution modules \citep{gulati-etal-2020-conformer}. It is causal, has no look-ahead and was pretrained on non-public data as the encoder of a recurrent neural network transducer (RNN-T) model \citep{graves-2012-sequence}. The decoder has \emph{local} layers, which attend only to a sliding window of recent tokens, and a few interleaved \emph{global} layers, which attend to the whole context. As in Speech ReaLLM \citep{seide-etal-2024-speech}, the decoder interleaves audio embeddings with the text emitted after each of them (Eq.~\eqref{eq:stream_factor}), here with a fixed commit delay. The system turn carries the instruction and, for biasing, the list (Eq.~\eqref{eq:bias_prompt}). The decoder also acts as the endpointer by emitting an end-of-turn token, so the system needs no separate endpointing model \citep{chang-etal-2019-joint}.

\begin{algorithm}[t]
\small
\caption{Biasing-aware RL (one trainer step)}
\label{alg:rl}
\begin{algorithmic}[1]
\Require policy $\pi_\theta$, sampler $\pi_{\theta_{\text{old}}}$, at most $\delta_{\max}$ steps old
\Require prompts $(\mathbf{x}, \mathbf{y}^\star, \mathcal{T})$
\State $\mathcal{P} \gets \emptyset$
\For{$p = 1$ to $P$}
  \State $\xi \sim \text{Bernoulli}(1-\pi^{\text{RL}}_{\text{drop}})$
  \State $n \sim \mathcal{U}\{n_{\min},\dots,n_{\max}\}$
  \State $d_1,\dots,d_n \sim \mathcal{U}(\mathcal{D})$
  \State $\mathcal{B} \gets \operatorname{shuffle}(\mathcal{T}^{\xi} \cup \{d_1,\dots,d_n\})$
  \Statex \hfill $\triangleright$ $\mathcal{T}^{1} = \mathcal{T}$, $\mathcal{T}^{0} = \emptyset$
  \For{$g = 1$ to $K$}
    \State $\hat{\mathbf{y}}^{(p,g)} \sim \pi_{\theta_{\text{old}}}(\cdot \mid \mathbf{x}, \mathcal{B})$ \Comment{streaming}
    \State $R^{(p,g)} \gets R(\hat{\mathbf{y}}^{(p,g)})$ \Comment{Eq.~\eqref{eq:reward}}
  \EndFor
  \If{$\operatorname{std}_g R^{(p,g)} \ge \epsilon$}
    \State $\mathcal{P} \gets \mathcal{P} \cup \{p\}$
    \State $A^{(p,g)} \gets R^{(p,g)} - \operatorname{mean}_{g'} R^{(p,g')}$ for all $g$
  \EndIf
\EndFor
\If{$\mathcal{P} = \emptyset$} \State skip the update \EndIf
\State $\rho^{(p,g)}_t \gets \pi^{(p,g)}_t(\theta) / \pi^{(p,g)}_t(\theta_{\text{old}})$ for $p \in \mathcal{P}$, all $g, t$
\Statex \hfill $\triangleright$ stop-gradient
\State $\theta \gets \theta - \eta\, \nabla_\theta \mathcal{L}_{\text{RL}}(\theta)$ \Comment{Eq.~\eqref{eq:rl_loss}}
\end{algorithmic}
\end{algorithm}

\subsection{Model Training}
\label{sec:model_training}
We pretrain the audio encoder on non-public data, initialize the decoder from a checkpoint midtrained on a large mix of non-public speech and text data, and fine-tune the whole model on several hundred thousand hours of non-public speech with biasing SFT followed by biasing-aware RL.

\subsubsection{Biasing SFT}
\label{sec:biasing_sft}
Let $\mathcal{T}$ be the true entities of an utterance, the entities that occur in its reference. We keep each $b \in \mathcal{T}$ with probability $1-\pi_{\text{drop}}$, so that the model learns not to force a list entry. We then add $n$ distractors $d_1,\dots,d_n$ drawn uniformly from a pool $\mathcal{D}$ and shuffle them into the list $\mathcal{B}$. The loss is the standard SFT objective \citep{wei-etal-2021-finetuned,ouyang-etal-2022-training}, which is the negative log-likelihood of the text tokens under Eq.~\eqref{eq:stream_factor} with the prompt $\mathbf{p}(\mathcal{B})$. To train efficiently with long lists, the utterances packed into one training sequence share a single list (Appendix~\ref{sec:batch_shared_lists}).

\subsubsection{Biasing-Aware Reinforcement Learning}
\label{sec:biasing_aware_reinforcement_learning}
\label{sec:form_rl}
After SFT, we fine-tune the model with reinforcement learning \citep{sutton-barto-2018-reinforcement}. A sampler copy of the model, $\pi_{\theta_{\text{old}}}$, transcribes each utterance $K$ times. A reward scores each transcript for accuracy and list use, and the update favors transcripts that score above their group mean (Algorithm~\ref{alg:rl}). This is a GRPO-style REINFORCE update \citep{shao-etal-2024-deepseekmath,williams-1992-simple}. Unlike PPO-based RL from human feedback \citep{schulman-etal-2017-proximal,ouyang-etal-2022-training}, it needs no value model. With a WER reward alone, it generalizes minimum WER training \citep{prabhavalkar-etal-2018-minimum,guo-etal-2020-efficient}. Like RLBR \citep{ren-etal-2026-rlbr}, we add terms for list use.

Unlike in SFT, each utterance gets its own list, as at inference. The number of distractors $n$ is drawn uniformly between $n_{\min}$ and $n_{\max}$, and a single draw $\xi$ drops all true entities of the utterance with probability $\pi^{\text{RL}}_{\text{drop}}$. Each step uses $P$ utterances (prompts). We write $\pi^{(p,g)}_t(\theta)$ for the probability of the $t$-th token of transcript $g$ of prompt $p$. A group whose $K$ rewards are all equal carries no signal, so we keep in $\mathcal{P}$ only the prompts whose rewards have a standard deviation of at least $\epsilon$. Appendix~\ref{sec:rl_details} gives the gradient and the stopping rule, and \secref{sec:models_and_training} gives the values.

\paragraph{Reward.} Let $\hat{\mathbf{y}}$ be a transcript sampled from the model and $\mathbf{y}^\star$ the reference transcript of the utterance. We reward $\hat{\mathbf{y}}$ for being accurate and for writing the list entries that the speaker said. We penalize it for writing a list entry that the speaker did not say, which is how a biased model typically hallucinates. We write $b \sqsubseteq \mathbf{u}$ if the normalized words of entry $b$ occur contiguously in a transcript $\mathbf{u}$. Over the list entries above a minimum length, we count three quantities. The count $n^\star$ is the number of entries that occur in the reference, and $c$ is the number of those that the transcript also contains (correct picks). The count $w$ is the number of entries that the transcript contains but the reference does not (wrong picks):
\begin{align}
  n^\star &= \big|\{b \in \mathcal{B} : b \sqsubseteq \mathbf{y}^\star\}\big|, \\
  c &= \big|\{b \in \mathcal{B} : b \sqsubseteq \mathbf{y}^\star \wedge b \sqsubseteq \hat{\mathbf{y}}\}\big|, \\
  w &= \big|\{b \in \mathcal{B} : b \not\sqsubseteq \mathbf{y}^\star \wedge b \sqsubseteq \hat{\mathbf{y}}\}\big| .
\end{align} The reward of $\hat{\mathbf{y}}$ is
\begin{equation}
  \begin{split}
    R(\hat{\mathbf{y}}) = 1 &- \tfrac{1}{2}\min\big(\operatorname{WER}(\hat{\mathbf{y}}, \mathbf{y}^\star),\, 2\big) \\
    &+ \beta_{\text{c}}\,\frac{c}{\max(n^\star,1)} \\
    &- \beta_{\text{w}} \min(w, 1),
  \end{split}
  \label{eq:reward}
\end{equation}
with weights $\beta_{\text{c}}$ and $\beta_{\text{w}}$. The first term is linear in WER (as a fraction) and clipped at WER $= 2$. The second term is a bonus for the share of in-reference entries that the transcript contains, and the third is a penalty when any wrong entry appears.

\paragraph{Objective.} The group-relative advantage $A^{(p,g)}$ is the reward minus the group mean. The per-token importance ratio $\rho^{(p,g)}_t = \pi^{(p,g)}_t(\theta)/\pi^{(p,g)}_t(\theta_{\text{old}})$ between trainer and sampler is treated as a constant weight. We minimize
\begin{equation}
  \begin{split}
    \mathcal{L}_{\text{RL}}(\theta) = &-\frac{1}{T_{\text{tot}}} \sum_{p \in \mathcal{P}} \sum_{g=1}^{K} \sum_{t} \\
    &\Big( \operatorname{sg}\big[\rho^{(p,g)}_t\big]\, A^{(p,g)} + \lambda \Big) \\
    &\cdot \log \pi^{(p,g)}_t(\theta),
  \end{split}
  \label{eq:rl_loss}
\end{equation}
where $t$ runs over the tokens of $\hat{\mathbf{y}}^{(p,g)}$, $\operatorname{sg}$ stops the gradient, and $T_{\text{tot}} = \sum_{p \in \mathcal{P}} \sum_{g} |\hat{\mathbf{y}}^{(p,g)}|$ is the number of generated tokens in the kept groups. The $\lambda$ term keeps the trainer close to the sampler. Unlike PPO, we use no ratio clipping and no KL penalty to a frozen reference model.

\subsection{Efficient Decoding}
\label{sec:efficient_decoding}
Even a cached list costs attention at every decoding step. Masked list attention, which we also use in training, cuts the number of layers that read the list. Top-$k$ retrieval, used only at inference, cuts the number of entries those layers attend to.

\subsubsection{Masked List Attention}
\label{sec:masked_list_attention}
Only the 4 global layers of our 14-layer decoder read the list. We mask the whole system prompt from the 10 local layers, in both training and inference. Without this mask, the local layers would attend to the list in the first decoding steps until it slides out of their window. This is unfair to the entries, because the first entries of a long list are out of reach from the start while the last ones stay visible. It also adds latency exactly when the user starts speaking. Compared with all 14 layers reading the list, masking cuts the per-step attention to the cached list and the list's key/value cache by 71\% (Appendix~\ref{sec:app_cost}). It also keeps the list from competing with audio in the local layers and lets the same weights work without a list.

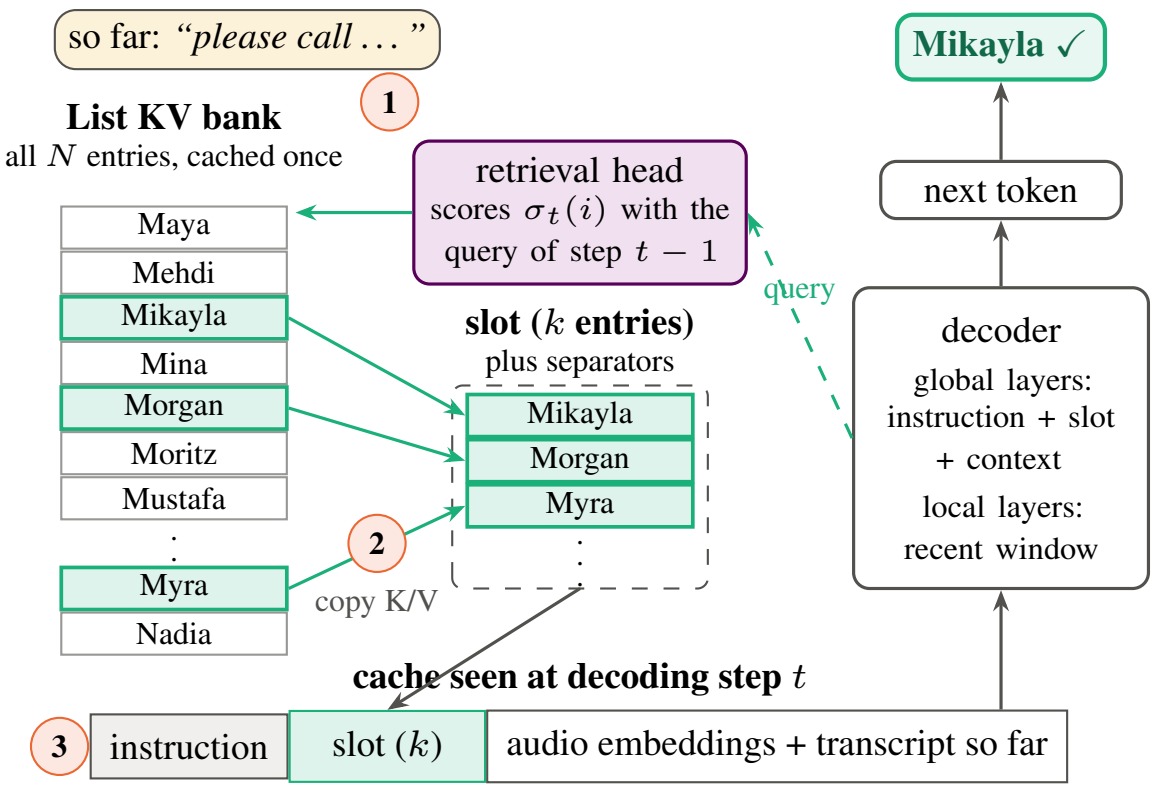
\begin{figure}[t]
\centering
\resizebox{\columnwidth}{!}{%
\begin{tikzpicture}[
    font=\scriptsize,
    entry/.style={draw=cInkTwo!60, fill=white, minimum width=1.5cm, minimum height=0.28cm, inner sep=0pt, font=\tiny},
    sel/.style={entry, draw=cGreen, fill=cGreen!15, line width=0.7pt},
    box/.style={draw=cInkTwo, rounded corners=3pt, line width=0.6pt, align=center, fill=white, inner sep=3pt},
    arr/.style={-{Stealth[length=4pt]}, line width=0.6pt, color=cInkTwo},
    stepnum/.style={circle, draw=cOrange, fill=cOrange!15, text=black, font=\tiny\bfseries, inner sep=1pt, minimum size=0.38cm},
  ]
  \node[draw=cInkTwo, rounded corners=4pt, fill=cYellow!15, inner sep=2.5pt, font=\scriptsize, anchor=west] (sofar) at (-0.05,4.6) {so far: \textit{``please call \dots''}};

  \node[font=\scriptsize\bfseries, align=center] at (0.75,3.95) {List KV bank\\[-1pt]{\tiny\normalfont all $N$ entries, cached once}};
  \foreach \i/\y/\st/\nm in {1/3.35/entry/Maya, 2/3.05/entry/Mehdi, 3/2.75/sel/Mikayla, 4/2.45/entry/Mina, 5/2.15/sel/Morgan, 6/1.85/entry/Moritz, 7/1.55/entry/Mustafa} {
    \node[\st] (b\i) at (0.75,\y) {\nm};
  }
  \node[font=\tiny] at (0.75,1.25) {$\vdots$};
  \node[sel] (b9) at (0.75,0.95) {Myra};
  \node[entry] at (0.75,0.65) {Nadia};

  \node[box, draw=violet!70!black, fill=violet!12, text width=2.0cm] (rh) at (3.45,3.45) {retrieval head\\[-1pt]{\tiny scores $\sigma_t(i)$ with the query of step $t-1$}};
  \node[stepnum] at ([xshift=-0.15cm,yshift=0.25cm]rh.north west) {1};
  \draw[arr, cGreen] (rh.west) -- ([xshift=0.05cm]b1.east |- rh.west);

  \node[font=\scriptsize\bfseries, align=center] at (3.45,2.58) {slot ($k$ entries)\\[-1pt]{\tiny\normalfont plus separators}};
  \foreach \i/\y/\nm in {1/2.10/Mikayla, 2/1.80/Morgan, 3/1.50/Myra} {
    \node[sel] (s\i) at (3.45,\y) {\nm};
  }
  \node[font=\tiny] at (3.45,1.22) {$\vdots$};
  \draw[cInkTwo, dashed, rounded corners=2pt] (2.6,0.95) rectangle (4.3,2.3);
  \draw[arr, cGreen] (b3.east) -- (s1.west);
  \draw[arr, cGreen] (b5.east) -- (s2.west);
  \draw[arr, cGreen] (b9.east) -- (s3.west);
  \node[stepnum] at (2.1,1.25) {2};
  \node[font=\tiny, text=cInkTwo, align=center] at (2.1,0.85) {copy K/V};

  \node[font=\scriptsize\bfseries] at (3.45,0.35) {cache seen at decoding step $t$};
  \node[draw=cInkTwo, fill=cGrid!60, minimum width=1.0cm, minimum height=0.42cm] (ci) at (0.85,-0.1) {instruction};
  \node[draw=cGreen, fill=cGreen!15, minimum width=1.3cm, minimum height=0.42cm, right=0pt of ci] (cs) {slot ($k$)};
  \node[draw=cInkTwo, fill=white, minimum width=3.6cm, minimum height=0.42cm, right=0pt of cs] (cc) {audio embeddings + transcript so far};
  \draw[arr] (3.45,0.95) -- (cs.north);
  \node[stepnum] at ([xshift=-0.2cm]ci.west) {3};

  \node[box, text width=1.75cm, minimum height=2.0cm] (dec) at (6.25,1.95) {decoder\\[2pt]{\tiny global layers:\\ instruction + slot\\ + context}\\[2pt]{\tiny local layers:\\ recent window}};
  \draw[arr] (cc.north -| dec.south) -- (dec.south);
  \node[box, minimum width=1.6cm] (tok) at (6.25,3.6) {next token};
  \draw[arr] (dec.north) -- (tok.south);
  \node[draw=cGreen, line width=0.8pt, rounded corners=3pt, fill=cGreen!10, inner sep=3pt, font=\scriptsize] (word) at (6.25,4.55) {\textcolor{cGreen!60!black}{\textbf{Mikayla}} \textcolor{cGreen!60!black}{\ensuremath{\checkmark}}};
  \draw[arr] (tok.north) -- (word.south);
  \draw[arr, dashed, cGreen] (dec.west) -- node[above, font=\tiny, text=cGreen] {query} (rh.east);
\end{tikzpicture}%
}%
\caption{On-device runtime for per-step top-$k$ retrieval. (1) The retrieval head scores every entry of the list's key/value bank, computed once per session, with the query of the previous step. (2) The keys and values of the $k$ best entries, together with the separators between entries, are copied into a compact slot. (3) The decoding step attends to the instruction, the slot and the streaming context in the global layers, and to a recent window in the local layers.}
\label{fig:runtime}
\end{figure}

\subsubsection{Per-Step Top-$k$ List Retrieval}
\label{sec:per_step_top_k_list_retrieval}
Each global layer still attends to all $N$ entries at every step. To make most of the per-step cost depend on a small constant $k$ instead, we reuse one attention head $(\ell^\ast, h^\ast)$ of a global layer as a retriever, at inference only. At every step, it scores each entry $i$ by its best-matching key and keeps only the $k$ best entries (their indices $\mathcal{S}_{t+1}$) visible to the global layers at the next step:
\begin{equation}
  \mathcal{S}_{t+1} = \operatorname*{TopK}_{i}\; \max_{j \in J_i}\; \mathbf{q}^{(\ell^\ast,h^\ast)}_t \cdot \mathbf{k}^{(\ell^\ast,h^\ast)}_j .
\end{equation}
The prefill and the first step see the full list, and the rest of the prompt always stays visible. At runtime, a compact slot holds the selected entries and the separators between all entries, which stay visible (Figure~\ref{fig:runtime}). Because the query of step $t-1$ chooses $\mathcal{S}_t$, an entity whose first token is due at step $t$ but is not yet in $\mathcal{S}_t$ cannot enter the kept set before step $t+1$.

\emph{Retrieval is train-free:} Each global layer has several attention heads, and any of them could serve as the retriever. We want the one whose scores best predict which list entry the model is about to write. We select it once per trained model on a small selection set of utterances with lists, where we know the true entities and the step at which the model writes the first token of each (\secref{sec:models_and_training}).

\section{Experimental Setup}
\label{sec:experimental_setup}

We use two setups that share the architecture, the initial checkpoint and the two training stages but differ in data and training settings (Table~\ref{tab:setups}). We first give the shared model configuration (\secref{sec:models_and_training}) and then the data and evaluation of both setups (\secref{sec:public_setup}).

\begin{table}[t]
\centering
\footnotesize
\setlength{\tabcolsep}{3.5pt}
\begin{tabularx}{\columnwidth}{l>{\raggedright\arraybackslash}X>{\raggedright\arraybackslash}X}
\toprule
 & Public setup & Non-public setup \\
\midrule
Training data & Public English, about 50k hours & Non-public voice-assistant-style data \\
SFT steps / batch & 20k / 192 sequences & 5k / 384 sequences \\
SpecAugment & Yes & No \\
RL correct-pick bonus & 0.3 & 0.1 \\
RL wrong-pick penalty & 0.2 & 0.2 \\
RL true-entity drop & 0.15 & 0.5 \\
RL checkpoint & Step 400 (dev) & Step 2000 \\
Retrieval head & L13H5 (100 IS21 utt.) & L13H6 (300 non-public utt.) \\
\bottomrule
\end{tabularx}
\caption{The two experimental setups. Both use the same 417M-parameter architecture, the same RL algorithm and the same reward form (\secref{sec:biasing_aware_reinforcement_learning}).}
\label{tab:setups}
\end{table}

\subsection{Model and Training Configuration}
\label{sec:models_and_training}

All models use the architecture of \secref{sec:streaming_speech_llm}: a decoder of $D = 14$ layers and width 1280 with ten local layers (window $W = 2048$) and global layers $\mathcal{G} = \{1, 5, 9, 13\}$ (0-indexed), on a 20-layer streaming encoder that emits one embedding every $\tau = 80$\,ms, with a commit delay of $\Delta = 500$\,ms. ASR uses 417M parameters. Appendix~\ref{sec:app_model} gives the parameter count by component and the full training configuration. We compare a fixed system instruction (fixed-SI) model trained without lists (SFT, and SFT followed by RL with a WER reward) with the biasing model (masked SFT after 5000 and 20000 steps, and biasing RL from the 20000-step SFT). The two share architecture and initialization but not training budgets, so the comparisons show the combined effect of list training, the list itself and RL. For top-$k$ retrieval we use $k = 32$. To select the retrieval head, we measure for every head of the global layers how often the true entity is among its top $k$ entries at the step where the model starts writing it, using the previous step's query as at inference, and keep the head with the highest rate. On 100 IS21 utterances with 1000-entry lists, head 5 of layer 13 (L13H5) has the highest rate, 0.970, and we use it unchanged on all six public test sets (Table~\ref{tab:t22}). Preliminary experiments led us to $k = 32$ as a good trade-off. This head ranks the true entity among its top 32 entries for 97\% of its occurrences, so a larger $k$ can recover at most 3\% more. A smaller $k$ misses the true entity more often, with 92\% for the top 8 and 68\% for the top 1.

\subsection{Data and Evaluation}
\label{sec:public_setup}
\label{sec:data}

\paragraph{Public data.} SFT and RL use public English data: LibriSpeech 960h \citep{panayotov-etal-2015-librispeech}, TED-LIUM 3 \citep{hernandez-etal-2018-tedlium}, VoxPopuli \citep{wang-etal-2021-voxpopuli}, CommonVoice 15.0 \citep{ardila-etal-2020-common}, FLEURS \citep{conneau-etal-2023-fleurs} and English MLS \citep{pratap-etal-2020-mls}, about 50k hours mixed in proportion to the square root of their sizes. We obtain the interleaved targets by forced alignment with a Kaldi aligner \citep{povey-etal-2011-kaldi} on spoken-form transcripts. True entities for training come from Qwen3-1.7B \citep{yang-etal-2025-qwen3} tagging of all training transcripts, plus the IS21 rare words on LibriSpeech, and we draw distractors uniformly from a pool of the 2.46M kept entities and rare words. IS21 uses the published lists of \citet{le-etal-2021-contextualized}. For the other five test sets, true entities come from GLiNER \citep{zaratiana-etal-2023-gliner}, and each utterance gets 1000 candidates, with distractors drawn from GLiNER entities of these corpora and an in-house entity pool, of which the 100-entry list is a subset that keeps every true entity (see Appendix~\ref{sec:app_data} for details). 

\paragraph{Non-public data.}
\label{sec:in_house_setup}
To check that the approach carries over to real-life traffic characteristics, we train the same architecture from the same checkpoint with the same two stages on non-public voice-assistant-style data (see Table~\ref{tab:setups}). We evaluate on four non-public test sets of English voice-assistant-style requests. Each utterance comes with the speaker's contact names as its list (up to 1000). The sets are calling commands (5.4k utterances, 90\% with a contact name), messaging commands (5.1k, 93\%), dictated message text (4.6k, 26\%) and utterances that consist of a contact name alone (2.2k; see Table~\ref{tab:inhouse_stats}). The name-only set is the hardest, because no surrounding words such as ``call'' signal a name. We report WERR and contact-name recall against a separately trained streaming speech LLM of about 400M parameters, trained without lists (SFT followed by WER-reward RL). Both models are scored on identical utterances with the same text normalizer.

\paragraph{Evaluation.}
\label{sec:evaluation}
We evaluate on the test sets of Table~\ref{tab:t4} and report WER, \textbf{B-WER} (errors on true-entity words), \textbf{U-WER} (errors on all other words), \textbf{entity recall} (the share of entity occurrences transcribed whole and correct) and \textbf{false alarms} (distractors that appear in the output but not in the reference). We focus on 1000-entry lists, which are closer to the hundreds to thousands of contacts on a real phone, and report 100-entry results in Appendix~\ref{sec:app_results}. We normalize text with the IS21 scorer, decode greedily in streaming mode, and compare models on identical utterances (for VoxPopuli, the 1,744 utterances that can be paired with the fixed-SI decode).

\begin{table}[t]
\centering
\footnotesize
\setlength{\tabcolsep}{2.5pt}
\begin{adjustbox}{max width=\columnwidth}
\begin{tabular}{llrrrrrr}
\toprule
Test set & Domain & Utt. & \begin{tabular}[c]{@{}c@{}}Utt. with\\ent. (\%)\end{tabular} & Entities & \begin{tabular}[c]{@{}c@{}}Multi-\\word\end{tabular} & \begin{tabular}[c]{@{}c@{}}Per\\utt.\end{tabular} & \begin{tabular}[c]{@{}c@{}}Entity\\words (\%)\end{tabular} \\
\midrule
IS21 & Audiobooks, read & 5,559 & 74.1 & 10,940 & 0 & 1.97 & 10.4 \\
TED-LIUM 3 & Talks, spont. & 1,139 & 20.3 & 299 & 154 & 0.26 & 1.8 \\
VoxPopuli & Parliament & 1,834 & 52.5 & 1,551 & 802 & 0.85 & 6.1 \\
FLEURS & Wikipedia, read & 647 & 61.4 & 678 & 338 & 1.05 & 8.2 \\
MLS & Audiobooks, read & 3,769 & 58.9 & 3,716 & 1,647 & 0.99 & 4.0 \\
CommonVoice 15 & Wikipedia, crowd & 2,922 & 46.0 & 1,915 & 1,021 & 0.66 & 12.4 \\
\bottomrule
\end{tabular}
\end{adjustbox}
\caption{Entity test sets. Entities are the listed true entities, counted once per utterance (Table~\ref{tab:t10} counts every occurrence). Entity words are their share of all reference words. Spont.\ means spontaneous speech, and crowd means read and crowd-sourced.}
\label{tab:t4}
\end{table}

\section{Results}
\label{sec:results}
\label{sec:public_results}

\paragraph{Biasing versus No List.}
\label{sec:biasing_versus_no_list}
We report results on the public test sets with 1000-entry lists, which are closer to real contact lists than 100-entry lists. Appendix~\ref{sec:app_results} gives the 100-entry results, which show the same trends with smaller errors. Table~\ref{tab:t5} shows the main result. Biasing RL lowers average B-WER from 17.8\% (fixed-SI RL) to 5.5\%, a 69\% relative reduction, and WER from 9.22\% to 8.26\%, a relative WER reduction (WERR) of 10.4\%. The gain holds on every test set and is largest where names are hardest (CommonVoice B-WER 30.2 $\rightarrow$ 9.8). The biasing model also stays robust when it gets no list. Its WER of 9.42\% beats fixed-SI SFT (9.59\%) and trails fixed-SI RL by only 0.2 points (2\% relative), so one model serves users with and without a list. Appendix~\ref{sec:app_results} also gives per-set results (Tables~\ref{tab:t6}, \ref{tab:t7} and~\ref{tab:nolist}), an error breakdown (Table~\ref{tab:t18}) and utterances without entities, on which biasing RL stays close to fixed-SI (Table~\ref{tab:t9}).

\begin{table}[t]
\centering
\small
\begin{tabularx}{\columnwidth}{>{\raggedright\arraybackslash}Xcccc}
\toprule
Model & WER & B-WER & U-WER & Recall \\
\midrule
\multicolumn{5}{l}{\textit{No list}} \\
Fixed-SI SFT & 9.59 & 18.44 & 8.77 & 76.2 \\
Fixed-SI RL & 9.22 & 17.83 & 8.42 & 76.6 \\
Biasing RL & 9.42 & 18.83 & 8.55 & 75.3 \\
\midrule
\multicolumn{5}{l}{\textit{1000-entry list}} \\
Biasing RL, full list & \textbf{8.26} & \textbf{5.45} & \textbf{8.50} & \textbf{94.1} \\
Biasing RL, top-32 & 8.39 & 6.83 & \textbf{8.50} & 92.6 \\
\bottomrule
\end{tabularx}
\caption{Average over the six public test sets, in \%. Bold marks the best value per group.}
\label{tab:t5}
\end{table}

\begin{figure}[t]
\centering
\begin{tikzpicture}
\begin{axis}[paperbars, width=\columnwidth, height=4.8cm, bar width=4pt, ybar=0.8pt,
    ymax=112, ytick={0,20,40,60,80,100}, ylabel={Entity recall (\%)},
    xtick={0,...,5}, xticklabels={IS21,TED,Vox,FLEURS,MLS,CV15},
    legend columns=2, legend style={at={(0.5,1.03)}, anchor=south, /tikz/every even column/.append style={column sep=4pt}}]
  \addplot[series1, barlabels0] coordinates {(0,85.7) (1,84.8) (2,89.4) (3,71.7) (4,69.3) (5,58.7)};
  \addplot[series3, barlabels0] coordinates {(0,96.9) (1,97.1) (2,95.0) (3,92.8) (4,94.6) (5,88.5)};
  \legend{Fixed-SI RL (no list), Biasing RL (1000 entries)}
\end{axis}
\end{tikzpicture}
\caption{Entity recall (whole entity transcribed correctly) with 1000-entry lists. The list lifts recall from 59--89\% to 89--97\%.}
\label{fig:f3}
\end{figure}
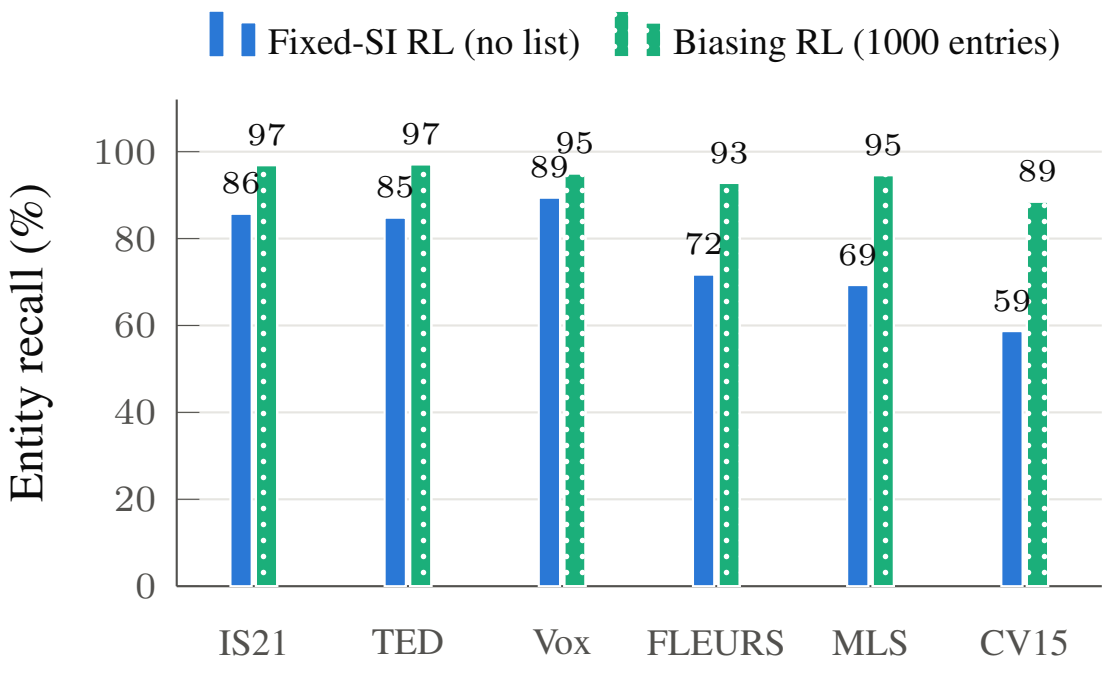

\paragraph{Entity Recall and False Alarms.}
\label{sec:entity_recall_and_false_alarms}
For a user, what matters is whether the whole name comes out right (Figure~\ref{fig:f3}). With a 1000-entry list, entity recall rises from 59\% to 89\% on CommonVoice and from 69\% to 95\% on MLS, and multi-word names gain the most. The cost is false alarms: biasing RL writes 0.8--6.5 distractors per 100 utterances (up to 7.9 with top-32), against at most 0.16 by chance without a list (Tables~\ref{tab:t10}--\ref{tab:t12}).

\paragraph{Comparison with Published Systems.}
\label{sec:comparison_with_published_systems}
IS21 is the only one of our test sets with a standard biasing list shared across papers. Other work evaluates entity biasing or correction on other corpora, for example TED-LIUM and VoxPopuli \citep{ghosh-etal-2025-failing}, but with its own entity lists or databases \citep{ghosh-etal-2025-failing,huber-etal-2026-recognize}, so those numbers are not comparable to ours. We therefore compare on IS21 (Table~\ref{tab:t13b}, with Table~\ref{tab:t13a} for 100-entry lists). Our B-WER is the lowest of every streaming and LibriSpeech-only system and below every speech LLM except RLBR, a much larger offline model. Our weakness is non-entity words, where our U-WER trails the strongest LibriSpeech-only and speech-LLM systems. Without a list, our fixed-SI RL model is level with Whisper small on CommonVoice, but on its entity utterances Whisper large-v2 has 22.5\% B-WER against 9.8\% for our model with a 1000-entry list (Appendix~\ref{sec:app_results}).

\begin{table}[t]
\centering
\scriptsize
\setlength{\tabcolsep}{1.6pt}
\begin{adjustbox}{max width=\columnwidth}
\begin{tabular}{lccccccc}
\toprule
\multirow{2}{*}{System} & \multirow{2}{*}{Params} & \multicolumn{3}{c}{test-clean} & \multicolumn{3}{c}{test-other} \\
\cmidrule(lr){3-5}\cmidrule(lr){6-8}
 &  & WER & U-WER & B-WER & WER & U-WER & B-WER \\
\midrule
\multicolumn{8}{l}{\textit{Offline}} \\
CPPN & - & 3.81 & 2.9 & 11.4 & 8.75 & 6.9 & 25.3 \\
DynVoc CTC & 41M & 2.01 & 1.9 & 3.3 & 4.97 & 4.6 & 8.5 \\
CTC-LLM & $\sim$7B & 1.33 & 1.00 & 4.16 & 2.99 & \textbf{2.31} & 9.33 \\
BR-ASR & $\sim$8B & 1.2 & - & 2.6 & 2.7 & - & 6.6 \\
SAP2-TPI & 7B & 1.22 & \textbf{0.96} & 3.50 & 2.94 & 2.33 & 8.62 \\
RLBR & 5.6B & \textbf{1.07} & 1.03 & \textbf{1.36} & \textbf{2.65} & 2.49 & \textbf{4.04} \\
\midrule
\multicolumn{8}{l}{\textit{Streaming not reported}} \\
GA-CE & - & 2.4 & 1.9 & 6.4 & 6.0 & 5.0 & 15.3 \\
Zipformer+NB & 72M & 1.74 & 1.33 & 5.10 & 4.24 & 3.49 & 10.84 \\
\midrule
\multicolumn{8}{l}{\textit{Streaming}} \\
Le-WFST & 83M & 3.00 & 2.3 & 8.5 & 8.45 & 7.1 & 20.5 \\
Le-NNLM & 83M+LM & 2.14 & 1.6 & 6.7 & 6.35 & 5.1 & 17.2 \\
Qiu-FST & - & 2.16 & 2.1 & 2.5 & 5.75 & 5.7 & 6.3 \\
DynVoc RNN-T & 31M & 2.66 & - & 3.5 & - & - & - \\
\midrule
\rowcolor{cBlue!8}Ours, RL & 0.42B & \underline{1.56} & \underline{1.52} & \underline{1.91} & \underline{4.47} & 4.43 & \underline{4.82} \\
\rowcolor{cBlue!8}Ours, RL top-32 & 0.42B & 1.65 & 1.55 & 2.45 & 4.57 & \underline{4.40} & 6.04 \\
\rowcolor{cBlue!8}Ours, SFT 20k & 0.42B & 1.57 & \underline{1.52} & 2.01 & 4.50 & 4.42 & 5.16 \\
\rowcolor{cBlue!8}Ours, fixed-SI & 0.42B & 2.42 & 1.64 & 8.73 & 6.16 & 4.50 & 20.79 \\
\bottomrule
\end{tabular}
\end{adjustbox}
\caption{IS21 results with 1000-entry lists (N = 1000), in \%. Systems: CPPN \citep{huang-etal-2023-contextualized}, DynVoc CTC and RNN-T \citep{sudo-etal-2024-contextualized}, CTC-LLM \citep{yang-etal-2024-ctc}, BR-ASR \citep{gong-etal-2025-brasr}, SAP2-TPI \citep{rong-etal-2026-speech}, RLBR \citep{ren-etal-2026-rlbr}, GA-CE \citep{tang-etal-2024-improving}, Zipformer with neural biasing \citep{huang-etal-2024-improving}, deep biasing with WFST fusion and with a biased NNLM \citep[Le-WFST and Le-NNLM,][]{le-etal-2021-contextualized} and phoneme biasing with FST fusion \citep[Qiu-FST,][]{qiu-etal-2023-improving}. Our systems are shaded. Bold marks the best value in each column, and underlining marks the best streaming system.}
\label{tab:t13b}
\end{table}
\paragraph{SFT versus RL.}
\label{sec:sft_versus_rl}
Longer SFT gives most of the biasing gain: average B-WER falls from 6.80 to 5.83 between 5000 and 20000 SFT steps, and biasing RL lowers it further to 5.45, with the best B-WER on five of six sets (error types in Figure~\ref{fig:f5}). Appendix~\ref{sec:app_sftrl} details entity-word transitions, output changes and the effect of list size (Tables~\ref{tab:t18}--\ref{tab:t21}).
\paragraph{Top-$k$ Retrieval.}
\label{sec:top_k_retrieval}
Table~\ref{tab:t5} compares top-32 retrieval with attending to every entry. With 1000-entry lists, top-32 keeps 3.2\% of the list and costs 1.4 B-WER (5.45 $\rightarrow$ 6.83), most on FLEURS, MLS and CommonVoice (1.5--2.4 points). With 100-entry lists, it costs only 0.3 B-WER (4.21 $\rightarrow$ 4.50). The losses concentrate on the first word of multi-word names, where 3.67\% of first words break against 1.66\% of later words (Figure~\ref{fig:f7}). The reason is that the previous step's query selects the kept set, so an entity enters it only after its first token is due. With the current step's query, the selected head's recall would be 0.994 instead of 0.970 (Table~\ref{tab:t22}). Appendix~\ref{sec:app_topk} gives per-set numbers, and Appendix~\ref{sec:qualitative_analysis} shows example outputs and hard entities that only the biasing model gets right.

\paragraph{Cost on Device.}
\label{sec:discussion_cost_on_device}
Compared with all 14 layers reading the list, masked list attention cuts list key/value memory and per-step list attention by 71\% (4 of 14 layers), and top-32 cuts the list keys each global layer attends to from about 4,640 (1000 entries) to about 1,100: the 32 selected entries and the separators between all entries, which stay visible. Only the retrieval head's scoring still touches every entry. We implement the compact slot of Figure~\ref{fig:runtime} in our in-house C++ runtime and measure it on one CPU thread with 4-bit weights, using a related masked model with the same size, vocabulary and list-reading layers, and lists of about 1000 names prefilled once. The median decoding step takes 10.0 ms without a list, 28.3 ms when attending to the whole cached list and 14.9 ms with top-32, retrieval included. Top-32 thus makes each step 1.9 times faster than attending to the whole list (speed only; see Limitations).

\paragraph{Non-Public Test Sets.}
\label{sec:in_house_wearable_data}
\label{sec:in_house_results}
\begin{table}[t]
\centering
\footnotesize
\setlength{\tabcolsep}{3.5pt}
\begin{adjustbox}{max width=\columnwidth}
\begin{tabular}{lccccc}
\toprule
\multirow{2}{*}{Test set} & \multicolumn{2}{c}{WERR (\%)} & \multicolumn{3}{c}{Entity recall (\%)} \\
\cmidrule(lr){2-3}
\cmidrule(lr){4-6}
 & Full & Top-32 & No list & Full & Top-32 \\
\midrule
Calling & \textbf{65.5} & 62.0 & 59.7 & \textbf{92.9} & 91.7 \\
Messaging & \textbf{65.9} & 62.7 & 61.2 & \textbf{92.2} & 90.9 \\
Dictation & $-$2.8 & $-$4.6 & 82.6 & \textbf{91.7} & 91.0 \\
Name-only & \textbf{55.3} & 51.2 & 42.8 & \textbf{85.2} & 83.0 \\
\bottomrule
\end{tabular}
\end{adjustbox}
\caption{Non-public test sets with contact lists. WERR is relative to the no-list baseline (higher is better). Top-32 uses a retrieval head chosen by the same train-free sweep. Full means all list entries are visible, and Name-only covers utterances that are just a contact name.}
\label{tab:t27}
\end{table}

Table~\ref{tab:t27} gives the non-public results (\secref{sec:in_house_setup}). Averaged over the four sets, WERR is 46.0\%: the list cuts WER by about two thirds on calling and messaging and by more than half on name-only utterances, and raises name recall from 43--61\% to 85--93\%. Dictation is the exception, because its lists are mostly distractors: only 26\% of dictated utterances contain a contact name, and names make up 6\% of their words. Name recall still rises from 83\% to 92\%, but WER rises by 2.8\% relative, which reflects the false-alarm cost of a list that rarely contains the spoken text. In a split of the set (\secref{sec:app_dictation}), WER falls by 7.4\% relative on dictated utterances with a contact name. Where all entries are distractors, the model writes a wrong list name in fewer than 1 in 100 utterances, while WER rises by 10.9\% relative. Top-32 retrieval stays within 4.1 WERR points of attending to every entry. With each user's full contact list (median 1,603 names), name-only WERR is 48.3\% (40.1\% with top-32; Table~\ref{tab:inhouse_stats}).

\section{Related Work}
\label{sec:related_work}

\paragraph{Biasing in ASR-only models.} Decoding-time methods boost list words through class-based language models, WFST rescoring and shallow fusion \citep{aleksic-etal-2015-bringing,hall-etal-2015-composition,williams-etal-2018-contextual,zhao-etal-2019-shallow,le-etal-2021-contextualized,le-etal-2021-deep}, or through language models fused into factorized transducers \citep{levit-etal-2023-external,guo-etal-2024-effective}, sometimes with TTS pronunciation variants or learned list filters \citep{liu-etal-2025-zero,huang-etal-2025-neural}. Neural biasing attends to an encoded list \citep{pundak-etal-2018-deep,jain-etal-2020-contextual} or a prefix tree \citep[TCPGen,][]{sun-etal-2021-tree,sun-etal-2022-tree,sun-etal-2024-graph,sun-etal-2023-minimising,futami-etal-2024-phoneme}, with pronunciation \citep{fu-etal-2023-robust,qiu-etal-2023-improving,he-etal-2025-parco}, auxiliary losses and guided attention \citep{huang-etal-2023-contextualized,tang-etal-2024-improving,shakeel-etal-2024-contextualized}, dynamic vocabularies \citep{sudo-etal-2024-contextualized,lin-etal-2025-contextualized,sudo-etal-2024-attention}, list gating or early injection \citep{xu-etal-2023-adaptive,huang-etal-2024-improving}, foundation models \citep{sun-etal-2023-contextual,sudo-etal-2025-owsm}, text injection \citep{sainath-etal-2023-improving}, string matching \citep{wang-etal-2024-contextual} or rare-word detection \citep{bhattacharjee-etal-2024-contextual}. Second-pass rescoring \citep{mikolov-etal-2010-recurrent,salazar-etal-2020-masked,rasooli-parthasarathy-2018-entity} and LLM error correction \citep{yang-etal-2023-generative,ma-etal-2023-can,chen-etal-2023-hyporadise,ghosh-etal-2025-failing} run offline and mostly recover entities that the first pass already proposes. All of these need beam search, an acoustic model or a second pass, as well as a separate NLU model.

\paragraph{Prompted speech LLMs.} Large speech LLMs read the list in their prompt \citep{gong-etal-2024-contextual,yang-etal-2024-ctc}, often after retrieving or pruning it \citep{gong-etal-2025-brasr,rong-etal-2026-speech,huang-etal-2026-clar,kong-etal-2025-contextual}, with logit-space weights or phrase dictionaries \citep{wang-etal-2026-logic,wang-etal-2026-phrased}, pronunciation cues \citep{novitasari-etal-2026-contextual,poncelet-etal-2026-phoneme} or noisy-context training \citep{guo-etal-2026-oracle}, and are sensitive to distractor count and order \citep{huber-etal-2026-recognize}. RLBR adds a biasing reward to RL and holds the best IS21 result \citep{ren-etal-2026-rlbr}. They are large and offline, and none tests streaming speech LLMs \citep{seide-etal-2024-speech,jia-etal-2025-efficient} with long lists. We share RLBR's reward but target a small streaming model with a bounded per-step list cost.

\paragraph{Train-free top-$k$ attention.} Long-context methods select keys with the model's own attention scores \citep{gupta-etal-2021-memory,bertsch-etal-2023-unlimiformer,zhang-etal-2023-h2o,li-etal-2024-snapkv,tang-etal-2024-quest}, some heads specialize in retrieval \citep{wu-etal-2024-retrieval}, and decoder queries can score pre-encoded evidence chunks for reuse as context \citep{hoffer-etal-2026-retrieval}. Unlike these token-, page- or chunk-level methods and the per-utterance retrievers of speech LLMs, our retrieval selects whole list entries with one head for all list-reading layers and refreshes the selection at every streaming step.

\section{Conclusion}
\label{sec:conclusion}

We show that a small streaming speech LLM can use a long personal list on device by reading it in a few attention layers through a retrieval head. Future work will close the top-$k$ gap on multi-word names, measure on-device speed and memory, cover other languages and personal lists such as apps and songs, and embed the model in an agentic speech LLM.

\FloatBarrier
\section*{Limitations}

The decoder starts from a checkpoint midtrained on non-public data, and we pretrain the audio encoder on non-public data. In the public setup, only the SFT and RL stages use public data (the non-public setup uses non-public data throughout). Our roughly 50k hours of training audio exceed the 960 hours that the LibriSpeech-only baselines use. We measure per-step latency only on related models (\secref{sec:discussion_cost_on_device}). For the model in this paper, the savings from masking and top-k retrieval are analytic, and on-device measurements are pending. We report runtime speed with 4-bit weights but accuracy only for unquantized models. Each model is a single training run, so we report no variance across seeds. The distractor lists of five public test sets draw on an in-house entity pool, so reproducing them exactly requires the released lists. Finally, all experiments are in English.

\section*{Ethical Considerations}

Contextual biasing uses personal context such as contact names. In deployment, systems should build and keep lists on device and never log them. Biasing can also insert a listed name that the user did not say (\secref{sec:entity_recall_and_false_alarms}), which matters for applications such as messaging, where a wrong recipient name can cause harm. We use the public evaluation data, which are research corpora, under their licenses. We handle non-public data under the company's privacy and data-use policies, and we report only aggregate relative numbers on the non-public test sets.

\makeatletter
\ifacl@finalcopy\else
\paragraph{Use of AI assistants.} 
We use AI assistants to draft and edit parts of the text, to generate \LaTeX{} code for tables and figures, and to help write analysis scripts. The authors proofread all text, correct it manually where needed, check every reported number against the experiment outputs, and take full responsibility for the content of the paper.

\fi
\makeatother

\makeatletter
\ifacl@finalcopy
\section*{Acknowledgments}
We thank Fadi Biadsy, Rylan Conway, Shefali Garg, Kapil Krishnakumar, Guitang Lan, Prashant Rawat, Sangeeta Srivastava, Peng Su and Ming Sun for discussions and feedback, and Florian Metze and Ahmed Aly for their support and feedback on the paper.

\paragraph{Use of AI assistants.} 
We use AI assistants to draft and edit parts of the text, to generate \LaTeX{} code for tables and figures, and to help write analysis scripts. The authors proofread all text, correct it manually where needed, check every reported number against the experiment outputs, and take full responsibility for the content of the paper.

\fi
\makeatother

\bibliography{custom}

@inproceedings{le-etal-2021-contextualized,
    title = {Contextualized Streaming End-to-End Speech Recognition with Trie-Based Deep Biasing and Shallow Fusion},
    author = {Le, Duc and Jain, Mahaveer and Keren, Gil and Kim, Suyoun and Shi, Yangyang and Mahadeokar, Jay and Chan, Julian and Shangguan, Yuan and Fuegen, Christian and Kalinli, Ozlem and Saraf, Yatharth and Seltzer, Michael L.},
    booktitle = {Proceedings of Interspeech 2021},
    year = {2021},
    pages = {1772--1776},
    publisher = {ISCA},
    doi = {10.21437/interspeech.2021-1566},
    url = {https://doi.org/10.21437/interspeech.2021-1566},
}

@inproceedings{huang-etal-2023-contextualized,
    title = {Contextualized End-to-End Speech Recognition with Contextual Phrase Prediction Network},
    author = {Huang, Kaixun and Zhang, Ao and Yang, Zhanheng and Guo, Pengcheng and Mu, Bingshen and Xu, Tianyi and Xie, Lei},
    booktitle = {Proceedings of Interspeech 2023},
    year = {2023},
    pages = {4933--4937},
    publisher = {ISCA},
    doi = {10.21437/interspeech.2023-767},
    url = {https://doi.org/10.21437/interspeech.2023-767},
}

@inproceedings{tang-etal-2024-improving,
    title = {Improving {ASR} Contextual Biasing with Guided Attention},
    author = {Tang, Jiyang and Kim, Kwangyoun and Shon, Suwon and Wu, Felix and Sridhar, Prashant},
    booktitle = {ICASSP 2024 - 2024 IEEE International Conference on Acoustics, Speech and Signal Processing (ICASSP)},
    year = {2024},
    pages = {12096--12100},
    publisher = {IEEE},
    doi = {10.1109/icassp48485.2024.10447438},
    url = {https://doi.org/10.1109/icassp48485.2024.10447438},
}

@inproceedings{qiu-etal-2023-improving,
    title = {Improving Large-Scale Deep Biasing With Phoneme Features and Text-Only Data in Streaming Transducer},
    author = {Qiu, Jin and Huang, Lu and Li, Boyu and Zhang, Jun and Lu, Lu and Ma, Zejun},
    booktitle = {2023 IEEE Automatic Speech Recognition and Understanding Workshop (ASRU)},
    year = {2023},
    pages = {1--8},
    publisher = {IEEE},
    doi = {10.1109/asru57964.2023.10389716},
    url = {https://doi.org/10.1109/asru57964.2023.10389716},
}

@inproceedings{sudo-etal-2024-contextualized,
    title = {Contextualized Automatic Speech Recognition With Dynamic Vocabulary},
    author = {Sudo, Yui and Fukumoto, Yosuke and Shakeel, Muhammad and Peng, Yifan and Watanabe, Shinji},
    booktitle = {2024 IEEE Spoken Language Technology Workshop (SLT)},
    year = {2024},
    pages = {78--85},
    publisher = {IEEE},
    doi = {10.1109/slt61566.2024.10832281},
    url = {https://doi.org/10.1109/slt61566.2024.10832281},
}

@inproceedings{huang-etal-2024-improving,
    title = {Improving Neural Biasing for Contextual Speech Recognition by Early Context Injection and Text Perturbation},
    author = {Huang, Ruizhe and Yarmohammadi, Mahsa and Khudanpur, Sanjeev and Povey, Daniel},
    booktitle = {Proceedings of Interspeech 2024},
    year = {2024},
    pages = {752--756},
    publisher = {ISCA},
    doi = {10.21437/interspeech.2024-749},
    url = {https://doi.org/10.21437/interspeech.2024-749},
}

@inproceedings{yang-etal-2024-ctc,
    title = {{CTC}-Assisted {LLM}-Based Contextual {ASR}},
    author = {Yang, Guanrou and Ma, Ziyang and Gao, Zhifu and Zhang, Shiliang and Chen, Xie},
    booktitle = {2024 IEEE Spoken Language Technology Workshop (SLT)},
    year = {2024},
    pages = {126--131},
    publisher = {IEEE},
    doi = {10.1109/slt61566.2024.10832154},
    url = {https://doi.org/10.1109/slt61566.2024.10832154},
}

@inproceedings{gong-etal-2025-brasr,
    title = {{BR-ASR}: Efficient and Scalable Bias Retrieval Framework for Contextual Biasing {ASR} in Speech {LLM}},
    author = {Gong, Xun and Lv, Anqi and Zhang, Wangyou and Wang, Zhiming and Zhu, Huijia and Qian, Yanmin},
    booktitle = {Proceedings of Interspeech 2025},
    year = {2025},
    pages = {4043--4047},
    publisher = {ISCA},
    doi = {10.21437/interspeech.2025-326},
    url = {https://doi.org/10.21437/interspeech.2025-326},
}

@article{rong-etal-2026-speech,
    title = {Speech-Aware Long Context Pruning and Integration for Contextualized Automatic Speech Recognition},
    author = {Rong, Yiming and Zhang, Yixin and Wang, Ziyi and Jiang, Deyang and Zhao, Yunlong and Wu, Haoran and Zhou, Shiyu and Xu, Bo},
    journal = {Proceedings of the AAAI Conference on Artificial Intelligence},
    volume = {40},
    number = {39},
    pages = {32835--32842},
    year = {2026},
    doi = {10.1609/aaai.v40i39.40563},
    url = {https://doi.org/10.1609/aaai.v40i39.40563},
}

@inproceedings{ren-etal-2026-rlbr,
    title = {{RLBR}: Reinforcement Learning with Biasing Rewards for Contextual Speech {Large Language Models}},
    author = {Ren, Bo and Fan, Ruchao and Shen, Yelong and Chen, Weizhu and Li, Jinyu},
    booktitle = {ICASSP 2026 - 2026 IEEE International Conference on Acoustics, Speech and Signal Processing (ICASSP)},
    year = {2026},
    pages = {17637--17641},
    publisher = {IEEE},
    doi = {10.1109/icassp55912.2026.11464286},
    url = {https://doi.org/10.1109/icassp55912.2026.11464286},
}

@article{kong-etal-2025-contextual,
    title = {Contextual Biasing for {LLM}-Based {ASR} with Hotword Retrieval and Reinforcement Learning},
    author = {Kong, YuXiang and Hou, JunFeng and Tang, Jian and Zhu, Bingqing and Zhang, Jicheng and Xue, Shaofei},
    journal = {Computing Research Repository},
    volume = {arXiv:2512.21828},
    year = {2025},
    url = {https://arxiv.org/abs/2512.21828},
}

@article{radford-etal-2022-robust,
    title = {Robust Speech Recognition via Large-Scale Weak Supervision},
    author = {Radford, Alec and Kim, Jong Wook and Xu, Tao and Brockman, Greg and McLeavey, Christine and Sutskever, Ilya},
    journal = {Computing Research Repository},
    volume = {arXiv:2212.04356},
    year = {2022},
    url = {https://arxiv.org/abs/2212.04356},
}

@article{yang-etal-2025-qwen3,
    title = {{Qwen3} Technical Report},
    author = {Yang, An and Li, Anfeng and Yang, Baosong and Zhang, Beichen and Hui, Binyuan and Zheng, Bo and Yu, Bowen and Gao, Chang and Huang, Chengen and Lv, Chenxu and Zheng, Chujie and Liu, Dayiheng and Zhou, Fan and Huang, Fei and Hu, Feng and Ge, Hao and Wei, Haoran and Lin, Huan and Tang, Jialong and Yang, Jian and Tu, Jianhong and Zhang, Jianwei and Yang, Jianxin and Yang, Jiaxi and Zhou, Jing and Zhou, Jingren and Lin, Junyang and Dang, Kai and Bao, Keqin and Yang, Kexin and Yu, Le and Deng, Lianghao and Li, Mei and Xue, Mingfeng and Li, Mingze and Zhang, Pei and Wang, Peng and Zhu, Qin and Men, Rui and Gao, Ruize and Liu, Shixuan and Luo, Shuang and Li, Tianhao and Tang, Tianyi and Yin, Wenbiao and Ren, Xingzhang and Wang, Xinyu and Zhang, Xinyu and Ren, Xuancheng and Fan, Yang and Su, Yang and Zhang, Yichang and Zhang, Yinger and Wan, Yu and Liu, Yuqiong and Wang, Zekun and Cui, Zeyu and Zhang, Zhenru and Zhou, Zhipeng and Qiu, Zihan},
    journal = {Computing Research Repository},
    volume = {arXiv:2505.09388},
    year = {2025},
    url = {https://arxiv.org/abs/2505.09388},
}

@inproceedings{park-etal-2019-specaugment,
    title = {{SpecAugment}: A Simple Data Augmentation Method for Automatic Speech Recognition},
    author = {Park, Daniel S. and Chan, William and Zhang, Yu and Chiu, Chung-Cheng and Zoph, Barret and Cubuk, Ekin D. and Le, Quoc V.},
    booktitle = {Proceedings of Interspeech 2019},
    year = {2019},
    pages = {2613--2617},
    publisher = {ISCA},
    doi = {10.21437/interspeech.2019-2680},
    url = {https://doi.org/10.21437/interspeech.2019-2680},
}

@inproceedings{panayotov-etal-2015-librispeech,
    title = {{LibriSpeech}: An {ASR} Corpus Based on Public Domain Audio Books},
    author = {Panayotov, Vassil and Chen, Guoguo and Povey, Daniel and Khudanpur, Sanjeev},
    booktitle = {2015 IEEE International Conference on Acoustics, Speech and Signal Processing (ICASSP)},
    year = {2015},
    pages = {5206--5210},
    publisher = {IEEE},
    doi = {10.1109/icassp.2015.7178964},
    url = {https://doi.org/10.1109/icassp.2015.7178964},
}

@inproceedings{hernandez-etal-2018-tedlium,
    title = {{TED-LIUM} 3: Twice as Much Data and Corpus Repartition for Experiments on Speaker Adaptation},
    author = {Hernandez, Fran{\c{c}}ois and Nguyen, Vincent and Ghannay, Sahar and Tomashenko, Natalia and Est{\`e}ve, Yannick},
    booktitle = {Speech and Computer},
    series = {Lecture Notes in Computer Science},
    volume = {11096},
    pages = {198--208},
    year = {2018},
    publisher = {Springer International Publishing},
    doi = {10.1007/978-3-319-99579-3_21},
    url = {https://doi.org/10.1007/978-3-319-99579-3_21},
}

@inproceedings{wang-etal-2021-voxpopuli,
    title = {{VoxPopuli}: A Large-Scale Multilingual Speech Corpus for Representation Learning, Semi-Supervised Learning and Interpretation},
    author = {Wang, Changhan and Rivi{\`e}re, Morgane and Lee, Ann and Wu, Anne and Talnikar, Chaitanya and Haziza, Daniel and Williamson, Mary and Pino, Juan and Dupoux, Emmanuel},
    booktitle = {Proceedings of the 59th Annual Meeting of the Association for Computational Linguistics and the 11th International Joint Conference on Natural Language Processing (Volume 1: Long Papers)},
    year = {2021},
    pages = {993--1003},
    publisher = {Association for Computational Linguistics},
    doi = {10.18653/v1/2021.acl-long.80},
    url = {https://aclanthology.org/2021.acl-long.80},
}

@article{ardila-etal-2020-common,
    title = {{Common Voice}: A Massively-Multilingual Speech Corpus},
    author = {Ardila, Rosana and Branson, Megan and Davis, Kelly and Henretty, Michael and Kohler, Michael and Meyer, Josh and Morais, Reuben and Saunders, Lindsay and Tyers, Francis M. and Weber, Gregor},
    journal = {Computing Research Repository},
    volume = {arXiv:1912.06670},
    year = {2019},
    url = {https://arxiv.org/abs/1912.06670},
    note = {Published at LREC 2020: https://aclanthology.org/2020.lrec-1.520},
}

@inproceedings{conneau-etal-2023-fleurs,
    title = {{FLEURS}: Few-Shot Learning Evaluation of Universal Representations of Speech},
    author = {Conneau, Alexis and Ma, Min and Khanuja, Simran and Zhang, Yu and Axelrod, Vera and Dalmia, Siddharth and Riesa, Jason and Rivera, Clara and Bapna, Ankur},
    booktitle = {2022 IEEE Spoken Language Technology Workshop (SLT)},
    year = {2023},
    pages = {798--805},
    publisher = {IEEE},
    doi = {10.1109/slt54892.2023.10023141},
    url = {https://doi.org/10.1109/slt54892.2023.10023141},
}

@inproceedings{pratap-etal-2020-mls,
    title = {{MLS}: A Large-Scale Multilingual Dataset for Speech Research},
    author = {Pratap, Vineel and Xu, Qiantong and Sriram, Anuroop and Synnaeve, Gabriel and Collobert, Ronan},
    booktitle = {Proceedings of Interspeech 2020},
    year = {2020},
    pages = {2757--2761},
    publisher = {ISCA},
    doi = {10.21437/interspeech.2020-2826},
    url = {https://doi.org/10.21437/interspeech.2020-2826},
}

@article{shao-etal-2024-deepseekmath,
    title = {{DeepSeekMath}: Pushing the Limits of Mathematical Reasoning in Open Language Models},
    author = {Shao, Zhihong and Wang, Peiyi and Zhu, Qihao and Xu, Runxin and Song, Junxiao and Bi, Xiao and Zhang, Haowei and Zhang, Mingchuan and Li, Y. K. and Wu, Y. and Guo, Daya},
    journal = {Computing Research Repository},
    volume = {arXiv:2402.03300},
    year = {2024},
    url = {https://arxiv.org/abs/2402.03300},
}

@article{zaratiana-etal-2023-gliner,
    title = {{GLiNER}: Generalist Model for Named Entity Recognition using Bidirectional Transformer},
    author = {Zaratiana, Urchade and Tomeh, Nadi and Holat, Pierre and Charnois, Thierry},
    journal = {Computing Research Repository},
    volume = {arXiv:2311.08526},
    year = {2023},
    url = {https://arxiv.org/abs/2311.08526},
}

@inproceedings{aleksic-etal-2015-bringing,
    title = {Bringing Contextual Information to {Google} Speech Recognition},
    author = {Aleksic, Petar and Ghodsi, Mohammadreza and Michaely, Assaf and Allauzen, Cyril and Hall, Keith and Roark, Brian and Rybach, David and Moreno, Pedro},
    booktitle = {Proceedings of Interspeech 2015},
    year = {2015},
    pages = {468--472},
    publisher = {ISCA},
    doi = {10.21437/interspeech.2015-177},
    url = {https://doi.org/10.21437/interspeech.2015-177},
}

@inproceedings{hall-etal-2015-composition,
    title = {Composition-Based On-the-Fly Rescoring for Salient n-gram Biasing},
    author = {Hall, Keith and Cho, Eunjoon and Allauzen, Cyril and Beaufays, Fran{\c{c}}oise and Coccaro, Noah and Nakajima, Kaisuke and Riley, Michael and Roark, Brian},
    booktitle = {Proceedings of Interspeech 2015},
    year = {2015},
    pages = {1418--1422},
    publisher = {ISCA},
    doi = {10.21437/interspeech.2015-340},
    url = {https://doi.org/10.21437/interspeech.2015-340},
}

@inproceedings{williams-etal-2018-contextual,
    title = {Contextual Speech Recognition in End-to-End Neural Network Systems Using Beam Search},
    author = {Williams, Ian and Kannan, Anjuli and Aleksic, Petar and Rybach, David and Sainath, Tara},
    booktitle = {Proceedings of Interspeech 2018},
    year = {2018},
    pages = {2227--2231},
    publisher = {ISCA},
    doi = {10.21437/interspeech.2018-2416},
    url = {https://doi.org/10.21437/interspeech.2018-2416},
}

@inproceedings{zhao-etal-2019-shallow,
    title = {Shallow-Fusion End-to-End Contextual Biasing},
    author = {Zhao, Ding and Sainath, Tara N. and Rybach, David and Rondon, Pat and Bhatia, Deepti and Li, Bo and Pang, Ruoming},
    booktitle = {Proceedings of Interspeech 2019},
    year = {2019},
    pages = {1418--1422},
    publisher = {ISCA},
    doi = {10.21437/interspeech.2019-1209},
    url = {https://doi.org/10.21437/interspeech.2019-1209},
}

@inproceedings{pundak-etal-2018-deep,
    title = {Deep Context: End-to-End Contextual Speech Recognition},
    author = {Pundak, Golan and Sainath, Tara N. and Prabhavalkar, Rohit and Kannan, Anjuli and Zhao, Ding},
    booktitle = {2018 IEEE Spoken Language Technology Workshop (SLT)},
    year = {2018},
    pages = {418--425},
    publisher = {IEEE},
    doi = {10.1109/slt.2018.8639034},
    url = {https://doi.org/10.1109/slt.2018.8639034},
}

@inproceedings{jain-etal-2020-contextual,
    title = {Contextual {RNN-T} for Open Domain {ASR}},
    author = {Jain, Mahaveer and Keren, Gil and Mahadeokar, Jay and Zweig, Geoffrey and Metze, Florian and Saraf, Yatharth},
    booktitle = {Proceedings of Interspeech 2020},
    year = {2020},
    pages = {11--15},
    publisher = {ISCA},
    doi = {10.21437/interspeech.2020-2986},
    url = {https://doi.org/10.21437/interspeech.2020-2986},
}

@inproceedings{ghosh-etal-2025-failing,
    title = {Failing Forward: Improving Generative Error Correction for {ASR} with Synthetic Data and Retrieval Augmentation},
    author = {Ghosh, Sreyan and Rasooli, Mohammad Sadegh and Levit, Michael and Wang, Peidong and Xue, Jian and Manocha, Dinesh and Li, Jinyu},
    booktitle = {Findings of the Association for Computational Linguistics: ACL 2025},
    year = {2025},
    pages = {2466--2482},
    publisher = {Association for Computational Linguistics},
    doi = {10.18653/v1/2025.findings-acl.125},
    url = {https://doi.org/10.18653/v1/2025.findings-acl.125},
}

@inproceedings{rasooli-parthasarathy-2018-entity,
    title = {Entity-Aware Language Model as an Unsupervised Reranker},
    author = {Rasooli, Mohammad Sadegh and Parthasarathy, Sarangarajan},
    booktitle = {Proceedings of Interspeech 2018},
    year = {2018},
    pages = {406--410},
    publisher = {ISCA},
    doi = {10.21437/interspeech.2018-62},
    url = {https://doi.org/10.21437/interspeech.2018-62},
}

@inproceedings{futami-etal-2024-phoneme,
    title = {Phoneme-Aware Encoding for Prefix-Tree-Based Contextual {ASR}},
    author = {Futami, Hayato and Tsunoo, Emiru and Kashiwagi, Yosuke and Ogawa, Hiroaki and Arora, Siddhant and Watanabe, Shinji},
    booktitle = {ICASSP 2024 - 2024 IEEE International Conference on Acoustics, Speech and Signal Processing (ICASSP)},
    year = {2024},
    pages = {10641--10645},
    publisher = {IEEE},
    doi = {10.1109/icassp48485.2024.10447652},
    url = {https://doi.org/10.1109/icassp48485.2024.10447652},
}

@inproceedings{fu-etal-2023-robust,
    title = {Robust Acoustic And Semantic Contextual Biasing In Neural Transducers For Speech Recognition},
    author = {Fu, Xuandi and Sathyendra, Kanthashree Mysore and Gandhe, Ankur and Liu, Jing and Strimel, Grant P. and McGowan, Ross and Mouchtaris, Athanasios},
    booktitle = {ICASSP 2023 - 2023 IEEE International Conference on Acoustics, Speech and Signal Processing (ICASSP)},
    year = {2023},
    pages = {1--5},
    publisher = {IEEE},
    doi = {10.1109/icassp49357.2023.10094808},
    url = {https://doi.org/10.1109/icassp49357.2023.10094808},
}

@article{tang-etal-2023-salmonn,
    title = {{SALMONN}: Towards Generic Hearing Abilities for Large Language Models},
    author = {Tang, Changli and Yu, Wenyi and Sun, Guangzhi and Chen, Xianzhao and Tan, Tian and Li, Wei and Lu, Lu and Ma, Zejun and Zhang, Chao},
    journal = {arXiv preprint arXiv:2310.13289},
    year = {2023},
    url = {https://arxiv.org/abs/2310.13289},
}

@article{vaswani-etal-2017-attention,
    title = {Attention Is All You Need},
    author = {Vaswani, Ashish and Shazeer, Noam and Parmar, Niki and Uszkoreit, Jakob and Jones, Llion and Gomez, Aidan N. and Kaiser, Lukasz and Polosukhin, Illia},
    journal = {arXiv preprint arXiv:1706.03762},
    year = {2017},
    url = {https://arxiv.org/abs/1706.03762},
}

@article{wei-etal-2021-finetuned,
    title = {Finetuned Language Models Are Zero-Shot Learners},
    author = {Wei, Jason and Bosma, Maarten and Zhao, Vincent Y. and Guu, Kelvin and Yu, Adams Wei and Lester, Brian and Du, Nan and Dai, Andrew M. and Le, Quoc V.},
    journal = {arXiv preprint arXiv:2109.01652},
    year = {2021},
    url = {https://arxiv.org/abs/2109.01652},
}

@inproceedings{sun-etal-2023-contextual,
    title = {Can Contextual Biasing Remain Effective with {Whisper} and {GPT-2}?},
    author = {Sun, Guangzhi and Zheng, Xianrui and Zhang, Chao and Woodland, Philip C.},
    booktitle = {INTERSPEECH 2023},
    year = {2023},
    pages = {1289--1293},
    publisher = {ISCA},
    doi = {10.21437/interspeech.2023-1440},
    url = {https://doi.org/10.21437/interspeech.2023-1440},
}

@inproceedings{xu-etal-2023-adaptive,
    title = {Adaptive Contextual Biasing for Transducer Based Streaming Speech Recognition},
    author = {Xu, Tianyi and Yang, Zhanheng and Huang, Kaixun and Guo, Pengcheng and Zhang, Ao and Li, Biao and Chen, Changru and Li, Chao and Xie, Lei},
    booktitle = {INTERSPEECH 2023},
    year = {2023},
    pages = {1668--1672},
    publisher = {ISCA},
    doi = {10.21437/interspeech.2023-884},
    url = {https://doi.org/10.21437/interspeech.2023-884},
}

@inproceedings{sun-etal-2022-tree,
    title = {Tree-constrained Pointer Generator with Graph Neural Network Encodings for Contextual Speech Recognition},
    author = {Sun, Guangzhi and Zhang, Chao and Woodland, Phil},
    booktitle = {Interspeech 2022},
    year = {2022},
    pages = {2043--2047},
    publisher = {ISCA},
    doi = {10.21437/interspeech.2022-461},
    url = {https://doi.org/10.21437/interspeech.2022-461},
}

@inproceedings{novitasari-etal-2026-contextual,
    title = {Contextual Biasing for {ASR} in Speech {LLM} with Common Word Cues and Bias Word Position Prediction},
    author = {Novitasari, Sashi and Fukuda, Takashi and Kurata, Gakuto and Saon, George},
    booktitle = {ICASSP 2026 - 2026 IEEE International Conference on Acoustics, Speech and Signal Processing (ICASSP)},
    year = {2026},
    pages = {17652--17656},
    publisher = {IEEE},
    doi = {10.1109/icassp55912.2026.11464559},
    url = {https://doi.org/10.1109/icassp55912.2026.11464559},
}

@article{lin-etal-2025-contextualized,
    title = {Contextualized Automatic Speech Recognition with Dynamic Vocabulary Prediction and Activation},
    author = {Lin, Zhennan and Huang, Kaixun and Ren, Wei and Yang, Linju and Xie, Lei},
    journal = {arXiv preprint arXiv:2505.23077},
    year = {2025},
    url = {https://arxiv.org/abs/2505.23077},
}

@article{huber-etal-2026-recognize,
    title = {How to Recognize New Words: A Comparison Between Context Biasing Methods and Speech {LLMs}},
    author = {Huber, Christian and Waibel, Alexander},
    journal = {arXiv preprint arXiv:2608.05759},
    year = {2026},
    url = {https://arxiv.org/abs/2608.05759},
}

@inproceedings{sun-etal-2021-tree,
    title = {Tree-Constrained Pointer Generator for End-to-End Contextual Speech Recognition},
    author = {Sun, Guangzhi and Zhang, Chao and Woodland, Philip C.},
    booktitle = {2021 IEEE Automatic Speech Recognition and Understanding Workshop (ASRU)},
    year = {2021},
    pages = {780--787},
    publisher = {IEEE},
    doi = {10.1109/asru51503.2021.9687915},
    url = {https://doi.org/10.1109/asru51503.2021.9687915},
}

@article{schulman-etal-2017-proximal,
    title = {Proximal Policy Optimization Algorithms},
    author = {Schulman, John and Wolski, Filip and Dhariwal, Prafulla and Radford, Alec and Klimov, Oleg},
    journal = {arXiv preprint arXiv:1707.06347},
    year = {2017},
    url = {https://arxiv.org/abs/1707.06347},
}

@article{chu-etal-2023-qwen,
    title = {{Qwen}-Audio: Advancing Universal Audio Understanding via Unified Large-Scale Audio-Language Models},
    author = {Chu, Yunfei and Xu, Jin and Zhou, Xiaohuan and Yang, Qian and Zhang, Shiliang and Yan, Zhijie and Zhou, Chang and Zhou, Jingren},
    journal = {arXiv preprint arXiv:2311.07919},
    year = {2023},
    url = {https://arxiv.org/abs/2311.07919},
}

@inproceedings{sudo-etal-2024-attention,
    title = {Contextualized Automatic Speech Recognition With Attention-Based Bias Phrase Boosted Beam Search},
    author = {Sudo, Yui and Shakeel, Muhammad and Fukumoto, Yosuke and Peng, Yifan and Watanabe, Shinji},
    booktitle = {ICASSP 2024 - 2024 IEEE International Conference on Acoustics, Speech and Signal Processing (ICASSP)},
    year = {2024},
    pages = {10896--10900},
    publisher = {IEEE},
    doi = {10.1109/icassp48485.2024.10447782},
    url = {https://doi.org/10.1109/icassp48485.2024.10447782},
}

@article{sun-etal-2023-minimising,
    title = {Minimising Biasing Word Errors for Contextual {ASR} With the Tree-Constrained Pointer Generator},
    author = {Sun, Guangzhi and Zhang, Chao and Woodland, Philip C.},
    journal = {IEEE/ACM Transactions on Audio, Speech, and Language Processing},
    year = {2023},
    volume = {31},
    pages = {345--354},
    publisher = {Institute of Electrical and Electronics Engineers (IEEE)},
    doi = {10.1109/taslp.2022.3224286},
    url = {https://doi.org/10.1109/taslp.2022.3224286},
}

@inproceedings{he-etal-2025-parco,
    title = {{PARCO}: Phoneme-Augmented Robust Contextual {ASR} via Contrastive Entity Disambiguation},
    author = {He, Jiajun and Sawada, Naoki and Miyazaki, Koichi and Toda, Tomoki},
    booktitle = {2025 IEEE Automatic Speech Recognition and Understanding Workshop (ASRU)},
    year = {2025},
    pages = {1--7},
    publisher = {IEEE},
    doi = {10.1109/asru65441.2025.11434772},
    url = {https://doi.org/10.1109/asru65441.2025.11434772},
}

@article{wang-etal-2026-logic,
    title = {{LOGIC}: Efficient and Robust Contextual Biasing for Speech {LLMs} via Logit-Space Integration},
    author = {Wang, Peidong and Xue, Jian and Li, Jinyu},
    journal = {arXiv preprint arXiv:2601.15397},
    year = {2026},
    url = {https://arxiv.org/abs/2601.15397},
}

@article{graves-2012-sequence,
    title = {Sequence Transduction with Recurrent Neural Networks},
    author = {Graves, Alex},
    journal = {arXiv preprint arXiv:1211.3711},
    year = {2012},
    url = {https://arxiv.org/abs/1211.3711},
}

@article{sun-etal-2024-graph,
    title = {Graph Neural Networks for Contextual {ASR} With the Tree-Constrained Pointer Generator},
    author = {Sun, Guangzhi and Zhang, Chao and Woodland, Philip C.},
    journal = {IEEE/ACM Transactions on Audio, Speech, and Language Processing},
    year = {2024},
    volume = {32},
    pages = {2407--2417},
    publisher = {Institute of Electrical and Electronics Engineers (IEEE)},
    doi = {10.1109/taslp.2024.3389645},
    url = {https://doi.org/10.1109/taslp.2024.3389645},
}

@inproceedings{sudo-etal-2025-owsm,
    title = {{OWSM}-Biasing: Contextualizing Open {Whisper}-Style Speech Models for Automatic Speech Recognition with Dynamic Vocabulary},
    author = {Sudo, Yui and Fujita, Yusuke and Kojima, Atsushi and Mizumoto, Tomoya and Liu, Lianbo},
    booktitle = {Interspeech 2025},
    year = {2025},
    pages = {5188--5192},
    publisher = {ISCA},
    doi = {10.21437/interspeech.2025-2621},
    url = {https://doi.org/10.21437/interspeech.2025-2621},
}

@inproceedings{huang-etal-2025-neural,
    title = {A Neural Model for Contextual Biasing Score Learning and Filtering},
    author = {Huang, Wanting and Wang, Weiran},
    booktitle = {2025 IEEE Automatic Speech Recognition and Understanding Workshop (ASRU)},
    year = {2025},
    pages = {1--7},
    publisher = {IEEE},
    doi = {10.1109/asru65441.2025.11433843},
    url = {https://doi.org/10.1109/asru65441.2025.11433843},
}

@inproceedings{liu-etal-2025-zero,
    title = {Zero-shot Context Biasing with Trie-based Decoding using Synthetic Multi-Pronunciation},
    author = {Liu, Changsong and Peng, Yizhou and Chng, Eng Siong},
    booktitle = {2025 Asia Pacific Signal and Information Processing Association Annual Summit and Conference (APSIPA ASC)},
    year = {2025},
    pages = {873--878},
    publisher = {IEEE},
    doi = {10.1109/apsipaasc65261.2025.11249064},
    url = {https://doi.org/10.1109/apsipaasc65261.2025.11249064},
}

@inproceedings{ouyang-etal-2022-training,
    title = {Training Language Models to Follow Instructions with Human Feedback},
    author = {Ouyang, Long and Wu, Jeffrey and Jiang, Xu and Almeida, Diogo and Wainwright, Carroll and Mishkin, Pamela and Zhang, Chong and Agarwal, Sandhini and Slama, Katarina and Ray, Alex and Schulman, John and Hilton, Jacob and Kelton, Fraser and Miller, Luke and Simens, Maddie and Askell, Amanda and Welinder, Peter and Christiano, Paul and Leike, Jan and Lowe, Ryan},
    booktitle = {Advances in Neural Information Processing Systems 35},
    year = {2022},
    pages = {27730--27744},
    publisher = {Neural Information Processing Systems Foundation, Inc. (NeurIPS)},
    doi = {10.52202/068431-2011},
    url = {https://doi.org/10.52202/068431-2011},
}

@article{poncelet-etal-2026-phoneme,
    title = {Phoneme-First Prediction for {LLM}-Based Speech Recognition},
    author = {Poncelet, Jakob and Van hamme, Hugo},
    journal = {arXiv preprint arXiv:2606.10864},
    year = {2026},
    url = {https://arxiv.org/abs/2606.10864},
}

@article{guo-etal-2026-oracle,
    title = {From Oracle to Noisy Context: Mitigating Contextual Exposure Bias in Speech-{LLMs}},
    author = {Guo, Xiaoyong and Li, Nanjie and Zeng, Zijie and Wang, Kai and Huang, Hao and Xu, Haihua and Shi, Wei},
    journal = {arXiv preprint arXiv:2603.24034},
    year = {2026},
    url = {https://arxiv.org/abs/2603.24034},
}

@article{huang-etal-2026-clar,
    title = {{CLAR}: {CIF}-Localized Alignment for Retrieval-Augmented Speech {LLM}-Based Contextual {ASR}},
    author = {Huang, Shangkun and Shen, Huan and Zou, Wei and Chen, Yunzhang},
    journal = {arXiv preprint arXiv:2603.25460},
    year = {2026},
    url = {https://arxiv.org/abs/2603.25460},
}

@inproceedings{graves-etal-2006-connectionist,
    title = {Connectionist Temporal Classification: Labelling Unsegmented Sequence Data with Recurrent Neural Networks},
    author = {Graves, Alex and Fern{\'a}ndez, Santiago and Gomez, Faustino and Schmidhuber, J{\"u}rgen},
    booktitle = {Proceedings of the 23rd international conference on Machine learning  - ICML '06},
    year = {2006},
    pages = {369--376},
    publisher = {ACM Press},
    doi = {10.1145/1143844.1143891},
    url = {https://doi.org/10.1145/1143844.1143891},
}

@inproceedings{chan-etal-2016-listen,
    title = {Listen, attend and spell: A neural network for large vocabulary conversational speech recognition},
    author = {Chan, William and Jaitly, Navdeep and Le, Quoc and Vinyals, Oriol},
    booktitle = {2016 IEEE International Conference on Acoustics, Speech and Signal Processing (ICASSP)},
    year = {2016},
    pages = {4960--4964},
    publisher = {IEEE},
    doi = {10.1109/icassp.2016.7472621},
    url = {https://doi.org/10.1109/icassp.2016.7472621},
}

@inproceedings{chang-etal-2019-joint,
    title = {Joint Endpointing and Decoding with End-to-end Models},
    author = {Chang, Shuo-Yiin and Prabhavalkar, Rohit and He, Yanzhang and Sainath, Tara N. and Simko, Gabor},
    booktitle = {ICASSP 2019 - 2019 IEEE International Conference on Acoustics, Speech and Signal Processing (ICASSP)},
    year = {2019},
    pages = {5626--5630},
    publisher = {IEEE},
    doi = {10.1109/icassp.2019.8683109},
    url = {https://doi.org/10.1109/icassp.2019.8683109},
}

@article{williams-1992-simple,
    title = {Simple statistical gradient-following algorithms for connectionist reinforcement learning},
    author = {Williams, Ronald J.},
    journal = {Machine Learning},
    year = {1992},
    volume = {8},
    pages = {229--256},
    publisher = {Springer Science and Business Media LLC},
    doi = {10.1007/bf00992696},
    url = {https://doi.org/10.1007/bf00992696},
}

@inproceedings{prabhavalkar-etal-2018-minimum,
    title = {Minimum Word Error Rate Training for Attention-Based Sequence-to-Sequence Models},
    author = {Prabhavalkar, Rohit and Sainath, Tara N. and Wu, Yonghui and Nguyen, Patrick and Chen, Zhifeng and Chiu, Chung-Cheng and Kannan, Anjuli},
    booktitle = {2018 IEEE International Conference on Acoustics, Speech and Signal Processing (ICASSP)},
    year = {2018},
    pages = {4839--4843},
    publisher = {IEEE},
    doi = {10.1109/icassp.2018.8461809},
    url = {https://doi.org/10.1109/icassp.2018.8461809},
}

@inproceedings{shakeel-etal-2024-contextualized,
    title = {Contextualized End-to-end Automatic Speech Recognition with Intermediate Biasing Loss},
    author = {Shakeel, Muhammad and Sudo, Yui and Peng, Yifan and Watanabe, Shinji},
    booktitle = {Interspeech 2024},
    year = {2024},
    pages = {3909--3913},
    publisher = {ISCA},
    doi = {10.21437/interspeech.2024-1257},
    url = {https://doi.org/10.21437/interspeech.2024-1257},
}

@book{sutton-barto-2018-reinforcement,
    title = {Reinforcement Learning: An Introduction},
    author = {Sutton, Richard S. and Barto, Andrew G.},
    edition = {Second},
    year = {2018},
    publisher = {MIT Press},
}

@inproceedings{he-etal-2019-streaming,
    title = {Streaming End-to-end Speech Recognition for Mobile Devices},
    author = {He, Yanzhang and Sainath, Tara N. and Prabhavalkar, Rohit and McGraw, Ian and Alvarez, Raziel and Zhao, Ding and Rybach, David and Kannan, Anjuli and Wu, Yonghui and Pang, Ruoming and Liang, Qiao and Bhatia, Deepti and Shangguan, Yuan and Li, Bo and Pundak, Golan and Sim, Khe Chai and Bagby, Tom and Chang, Shuo-yiin and Rao, Kanishka and Gruenstein, Alexander},
    booktitle = {ICASSP 2019 - 2019 IEEE International Conference on Acoustics, Speech and Signal Processing (ICASSP)},
    year = {2019},
    pages = {6381--6385},
    publisher = {IEEE},
    doi = {10.1109/icassp.2019.8682336},
    url = {https://doi.org/10.1109/icassp.2019.8682336},
}

@inproceedings{seide-etal-2024-speech,
    title = {Speech {ReaLLM} -- Real-time Speech Recognition with Multimodal Language Models by Teaching the Flow of Time},
    author = {Seide, Frank and Shi, Yangyang and Doulaty, Morrie and Gaur, Yashesh and Jia, Junteng and Wu, Chunyang},
    booktitle = {Proceedings of Interspeech 2024},
    year = {2024},
    pages = {1900--1904},
    publisher = {ISCA},
    doi = {10.21437/interspeech.2024-571},
    url = {https://doi.org/10.21437/interspeech.2024-571},
}

@article{hinton-etal-2012-deep,
    title = {Deep Neural Networks for Acoustic Modeling in Speech Recognition: The Shared Views of Four Research Groups},
    author = {Hinton, Geoffrey and Deng, Li and Yu, Dong and Dahl, George and Mohamed, Abdel-rahman and Jaitly, Navdeep and Senior, Andrew and Vanhoucke, Vincent and Nguyen, Patrick and Sainath, Tara and Kingsbury, Brian},
    journal = {IEEE Signal Processing Magazine},
    year = {2012},
    volume = {29},
    number = {6},
    pages = {82--97},
    publisher = {Institute of Electrical and Electronics Engineers (IEEE)},
    doi = {10.1109/msp.2012.2205597},
    url = {https://doi.org/10.1109/msp.2012.2205597},
}

@article{xiong-etal-2017-toward,
    title = {Toward Human Parity in Conversational Speech Recognition},
    author = {Xiong, Wayne and Droppo, Jasha and Huang, Xuedong and Seide, Frank and Seltzer, Michael L. and Stolcke, Andreas and Yu, Dong and Zweig, Geoffrey},
    journal = {IEEE/ACM Transactions on Audio, Speech, and Language Processing},
    year = {2017},
    volume = {25},
    number = {12},
    pages = {2410--2423},
    publisher = {Institute of Electrical and Electronics Engineers (IEEE)},
    doi = {10.1109/taslp.2017.2756440},
    url = {https://doi.org/10.1109/taslp.2017.2756440},
}

@inproceedings{gulati-etal-2020-conformer,
    title = {{Conformer}: Convolution-augmented Transformer for Speech Recognition},
    author = {Gulati, Anmol and Qin, James and Chiu, Chung-Cheng and Parmar, Niki and Zhang, Yu and Yu, Jiahui and Han, Wei and Wang, Shibo and Zhang, Zhengdong and Wu, Yonghui and Pang, Ruoming},
    booktitle = {Interspeech 2020},
    year = {2020},
    pages = {5036--5040},
    publisher = {ISCA},
    doi = {10.21437/interspeech.2020-3015},
    url = {https://doi.org/10.21437/interspeech.2020-3015},
}

@inproceedings{baevski-etal-2020-wav2vec,
    title = {wav2vec 2.0: A Framework for Self-Supervised Learning of Speech Representations},
    author = {Baevski, Alexei and Zhou, Henry and Mohamed, Abdelrahman and Auli, Michael},
    booktitle = {Advances in Neural Information Processing Systems 33},
    year = {2020},
    url = {https://arxiv.org/abs/2006.11477},
}

@inproceedings{mikolov-etal-2010-recurrent,
    title = {Recurrent neural network based language model},
    author = {Mikolov, Tom{\'a}{\v{s}} and Karafi{\'a}t, Martin and Burget, Luk{\'a}{\v{s}} and {\v{C}}ernock{\'y}, Jan and Khudanpur, Sanjeev},
    booktitle = {Interspeech 2010},
    year = {2010},
    pages = {1045--1048},
    publisher = {ISCA},
    doi = {10.21437/interspeech.2010-343},
    url = {https://doi.org/10.21437/interspeech.2010-343},
}

@inproceedings{salazar-etal-2020-masked,
    title = {Masked Language Model Scoring},
    author = {Salazar, Julian and Liang, Davis and Nguyen, Toan Q. and Kirchhoff, Katrin},
    booktitle = {Proceedings of the 58th Annual Meeting of the Association for Computational Linguistics},
    year = {2020},
    pages = {2699--2712},
    publisher = {Association for Computational Linguistics},
    doi = {10.18653/v1/2020.acl-main.240},
    url = {https://doi.org/10.18653/v1/2020.acl-main.240},
}

@inproceedings{yang-etal-2023-generative,
    title = {Generative Speech Recognition Error Correction With Large Language Models and Task-Activating Prompting},
    author = {Yang, Chao-Han Huck and Gu, Yile and Liu, Yi-Chieh and Ghosh, Shalini and Bulyko, Ivan and Stolcke, Andreas},
    booktitle = {2023 IEEE Automatic Speech Recognition and Understanding Workshop (ASRU)},
    year = {2023},
    pages = {1--8},
    publisher = {IEEE},
    doi = {10.1109/asru57964.2023.10389673},
    url = {https://doi.org/10.1109/asru57964.2023.10389673},
}

@inproceedings{chen-etal-2023-hyporadise,
    title = {{HyPoradise}: An Open Baseline for Generative Speech Recognition with Large Language Models},
    author = {Chen, Chen and Hu, Yuchen and Yang, Chao-Han Huck and Siniscalchi, Sabato Marco and Chen, Pin-Yu and Chng, Eng-Siong},
    booktitle = {Advances in Neural Information Processing Systems 36},
    year = {2023},
    pages = {31665--31688},
    publisher = {Neural Information Processing Systems Foundation, Inc. (NeurIPS)},
    doi = {10.52202/075280-1375},
    url = {https://doi.org/10.52202/075280-1375},
}

@inproceedings{povey-etal-2011-kaldi,
    title = {The {Kaldi} Speech Recognition Toolkit},
    author = {Povey, Daniel and Ghoshal, Arnab and Boulianne, Gilles and Burget, Luk{\'a}{\v{s}} and Glembek, Ond{\v{r}}ej and Goel, Nagendra and Hannemann, Mirko and Motl{\'i}{\v{c}}ek, Petr and Qian, Yanmin and Schwarz, Petr and Silovsk{\'y}, Jan and Stemmer, Georg and Vesel{\'y}, Karel},
    booktitle = {IEEE 2011 Workshop on Automatic Speech Recognition and Understanding (ASRU)},
    year = {2011},
    publisher = {IEEE Signal Processing Society},
    note = {IEEE Catalog No.: CFP11SRW-USB},
}

@inproceedings{zhang-etal-2023-h2o,
    title = {{H$_2$O}: Heavy-Hitter Oracle for Efficient Generative Inference of Large Language Models},
    author = {Zhang, Zhenyu and Sheng, Ying and Zhou, Tianyi and Chen, Tianlong and Zheng, Lianmin and Cai, Ruisi and Song, Zhao and Tian, Yuandong and Ré, Christopher and Barrett, Clark and Wang, Zhangyang and Chen, Beidi},
    booktitle = {Advances in Neural Information Processing Systems 36},
    year = {2023},
    pages = {34661--34710},
    publisher = {Neural Information Processing Systems Foundation, Inc. (NeurIPS)},
    doi = {10.52202/075280-1506},
    url = {https://doi.org/10.52202/075280-1506},
}

@article{tang-etal-2024-quest,
    title = {{Quest}: Query-Aware Sparsity for Efficient Long-Context {LLM} Inference},
    author = {Tang, Jiaming and Zhao, Yilong and Zhu, Kan and Xiao, Guangxuan and Kasikci, Baris and Han, Song},
    journal = {arXiv preprint arXiv:2406.10774},
    year = {2024},
    url = {https://arxiv.org/abs/2406.10774},
}

@inproceedings{bertsch-etal-2023-unlimiformer,
    title = {{Unlimiformer}: Long-Range Transformers with Unlimited Length Input},
    author = {Bertsch, Amanda and Alon, Uri and Neubig, Graham and Gormley, Matthew R.},
    booktitle = {Advances in Neural Information Processing Systems 36},
    year = {2023},
    pages = {35522--35543},
    publisher = {Neural Information Processing Systems Foundation, Inc. (NeurIPS)},
    doi = {10.52202/075280-1543},
    url = {https://doi.org/10.52202/075280-1543},
}

@article{wu-etal-2024-retrieval,
    title = {Retrieval Head Mechanistically Explains Long-Context Factuality},
    author = {Wu, Wenhao and Wang, Yizhong and Xiao, Guangxuan and Peng, Hao and Fu, Yao},
    journal = {arXiv preprint arXiv:2404.15574},
    year = {2024},
    url = {https://arxiv.org/abs/2404.15574},
}

@inproceedings{gupta-etal-2021-memory,
    title = {Memory-efficient Transformers via Top-$k$ Attention},
    author = {Gupta, Ankit and Dar, Guy and Goodman, Shaya and Ciprut, David and Berant, Jonathan},
    booktitle = {Proceedings of the Second Workshop on Simple and Efficient Natural Language Processing},
    year = {2021},
    pages = {39--52},
    publisher = {Association for Computational Linguistics},
    doi = {10.18653/v1/2021.sustainlp-1.5},
    url = {https://doi.org/10.18653/v1/2021.sustainlp-1.5},
}

@inproceedings{li-etal-2024-snapkv,
    title = {{SnapKV}: {LLM} Knows What You are Looking for Before Generation},
    author = {Li, Yuhong and Huang, Yingbing and Yang, Bowen and Venkitesh, Bharat and Locatelli, Acyr and Ye, Hanchen and Cai, Tianle and Lewis, Patrick and Chen, Deming},
    booktitle = {Advances in Neural Information Processing Systems 37},
    year = {2024},
    pages = {22947--22970},
    publisher = {Neural Information Processing Systems Foundation, Inc. (NeurIPS)},
    doi = {10.52202/079017-0722},
    url = {https://doi.org/10.52202/079017-0722},
}

@inproceedings{shi-etal-2021-emformer,
    title = {{Emformer}: Efficient Memory Transformer Based Acoustic Model for Low Latency Streaming Speech Recognition},
    author = {Shi, Yangyang and Wang, Yongqiang and Wu, Chunyang and Yeh, Ching-Feng and Chan, Julian and Zhang, Frank and Le, Duc and Seltzer, Mike},
    booktitle = {ICASSP 2021 - 2021 IEEE International Conference on Acoustics, Speech and Signal Processing (ICASSP)},
    year = {2021},
    pages = {6783--6787},
    publisher = {IEEE},
    doi = {10.1109/icassp39728.2021.9414560},
    url = {https://doi.org/10.1109/icassp39728.2021.9414560},
}

@inproceedings{espeholt-etal-2018-impala,
    title = {{IMPALA}: Scalable Distributed Deep-{RL} with Importance Weighted Actor-Learner Architectures},
    author = {Espeholt, Lasse and Soyer, Hubert and Munos, Remi and Simonyan, Karen and Mnih, Volodymir and Ward, Tom and Doron, Yotam and Firoiu, Vlad and Harley, Tim and Dunning, Iain and Legg, Shane and Kavukcuoglu, Koray},
    booktitle = {Proceedings of the 35th International Conference on Machine Learning (ICML)},
    year = {2018},
    url = {https://arxiv.org/abs/1802.01561},
}

@article{levit-etal-2023-external,
    title = {External Language Model Integration for Factorized Neural Transducers},
    author = {Levit, Michael and Parthasarathy, Sarangarajan and Aksoylar, Cem and Rasooli, Mohammad Sadegh and Chang, Shuangyu},
    journal = {arXiv preprint arXiv:2305.17304},
    year = {2023},
    url = {https://arxiv.org/abs/2305.17304},
}

@inproceedings{le-etal-2021-deep,
    title = {Deep Shallow Fusion for {RNN-T} Personalization},
    author = {Le, Duc and Keren, Gil and Chan, Julian and Mahadeokar, Jay and Fuegen, Christian and Seltzer, Michael L.},
    booktitle = {2021 IEEE Spoken Language Technology Workshop (SLT)},
    year = {2021},
    pages = {251--257},
    publisher = {IEEE},
    doi = {10.1109/slt48900.2021.9383560},
    url = {https://doi.org/10.1109/slt48900.2021.9383560},
}

@inproceedings{guo-etal-2024-effective,
    title = {Effective Internal Language Model Training and Fusion for Factorized Transducer Model},
    author = {Guo, Jinxi and Moritz, Niko and Ma, Yingyi and Seide, Frank and Wu, Chunyang and Mahadeokar, Jay and Kalinli, Ozlem and Fuegen, Christian and Seltzer, Mike},
    booktitle = {ICASSP 2024 - 2024 IEEE International Conference on Acoustics, Speech and Signal Processing (ICASSP)},
    year = {2024},
    pages = {12687--12691},
    publisher = {IEEE},
    doi = {10.1109/icassp48485.2024.10446240},
    url = {https://doi.org/10.1109/icassp48485.2024.10446240},
}

@inproceedings{jia-etal-2025-efficient,
    title = {Efficient Streaming {LLM} for Speech Recognition},
    author = {Jia, Junteng and Keren, Gil and Zhou, Wei and Lakomkin, Egor and Zhang, Xiaohui and Wu, Chunyang and Seide, Frank and Mahadeokar, Jay and Kalinli, Ozlem},
    booktitle = {ICASSP 2025 - 2025 IEEE International Conference on Acoustics, Speech and Signal Processing (ICASSP)},
    year = {2025},
    pages = {1--5},
    publisher = {IEEE},
    doi = {10.1109/icassp49660.2025.10890853},
    url = {https://doi.org/10.1109/icassp49660.2025.10890853},
}

@inproceedings{guo-etal-2020-efficient,
    title = {Efficient Minimum Word Error Rate Training of {RNN-Transducer} for End-to-End Speech Recognition},
    author = {Guo, Jinxi and Tiwari, Gautam and Droppo, Jasha and Van Segbroeck, Maarten and Huang, Che-Wei and Stolcke, Andreas and Maas, Roland},
    booktitle = {Proceedings of Interspeech 2020},
    year = {2020},
    pages = {2807--2811},
    publisher = {ISCA},
    doi = {10.21437/interspeech.2020-1557},
    url = {https://doi.org/10.21437/interspeech.2020-1557},
}

@inproceedings{wang-etal-2026-phrased,
    title = {Phrased: Phrase Dictionary Biasing for Speech Translation},
    author = {Wang, Peidong and Xue, Jian and Zhao, Rui and Chen, Junkun and Subramanian, Aswin Shanmugam and Li, Jinyu},
    booktitle = {ICASSP 2026 - 2026 IEEE International Conference on Acoustics, Speech and Signal Processing (ICASSP)},
    year = {2026},
    pages = {17632--17636},
    publisher = {IEEE},
    doi = {10.1109/icassp55912.2026.11462714},
    url = {https://doi.org/10.1109/icassp55912.2026.11462714},
}

@inproceedings{gong-etal-2024-contextual,
    title = {Contextual Biasing Speech Recognition in Speech-enhanced Large Language Model},
    author = {Gong, Xun and Lv, Anqi and Wang, Zhiming and Qian, Yanmin},
    booktitle = {Interspeech 2024},
    year = {2024},
    pages = {257--261},
    publisher = {ISCA},
    doi = {10.21437/interspeech.2024-965},
    url = {https://doi.org/10.21437/interspeech.2024-965},
}

@inproceedings{fathullah-etal-2024-prompting,
    title = {Prompting Large Language Models with Speech Recognition Abilities},
    author = {Fathullah, Yassir and Wu, Chunyang and Lakomkin, Egor and Jia, Junteng and Shangguan, Yuan and Li, Ke and Guo, Jinxi and Xiong, Wenhan and Mahadeokar, Jay and Kalinli, Ozlem and Fuegen, Christian and Seltzer, Mike},
    booktitle = {ICASSP 2024 - 2024 IEEE International Conference on Acoustics, Speech and Signal Processing (ICASSP)},
    year = {2024},
    pages = {13351--13355},
    publisher = {IEEE},
    doi = {10.1109/icassp48485.2024.10447605},
    url = {https://doi.org/10.1109/icassp48485.2024.10447605},
}

@inproceedings{sainath-etal-2023-improving,
    title = {Improving Contextual Biasing with Text Injection},
    author = {Sainath, Tara N. and Prabhavalkar, Rohit and Caseiro, Diamantino and Rondon, Pat and Allauzen, Cyril},
    booktitle = {ICASSP 2023 - 2023 IEEE International Conference on Acoustics, Speech and Signal Processing (ICASSP)},
    year = {2023},
    pages = {1--5},
    publisher = {IEEE},
    doi = {10.1109/icassp49357.2023.10096287},
    url = {https://doi.org/10.1109/icassp49357.2023.10096287},
}

@inproceedings{wang-etal-2024-contextual,
    title = {Contextual Biasing with the {Knuth}-{Morris}-{Pratt} Matching Algorithm},
    author = {Wang, Weiran and Wu, Zelin and Caseiro, Diamantino and Munkhdalai, Tsendsuren and Sim, Khe Chai and Rondon, Pat and Pundak, Golan and Song, Gan and Prabhavalkar, Rohit and Meng, Zhong and Zhao, Ding and Sainath, Tara and He, Yanzhang and Moreno Mengibar, Pedro},
    booktitle = {Interspeech 2024},
    year = {2024},
    pages = {282--286},
    publisher = {ISCA},
    doi = {10.21437/interspeech.2024-1349},
    url = {https://doi.org/10.21437/interspeech.2024-1349},
}

@inproceedings{bhattacharjee-etal-2024-contextual,
    title = {Contextual Biasing Methods for Improving Rare Word Detection in Automatic Speech Recognition},
    author = {Bhattacharjee, Mrinmoy and Nigmatulina, Iuliia and Prasad, Amrutha and Rangappa, Pradeep and Madikeri, Srikanth and Motlicek, Petr and Helmke, Hartmut and Kleinert, Matthias},
    booktitle = {ICASSP 2024 - 2024 IEEE International Conference on Acoustics, Speech and Signal Processing (ICASSP)},
    year = {2024},
    pages = {12652--12656},
    publisher = {IEEE},
    doi = {10.1109/icassp48485.2024.10447465},
    url = {https://doi.org/10.1109/icassp48485.2024.10447465},
}

@article{ma-etal-2023-can,
    title = {Can Generative Large Language Models Perform {ASR} Error Correction?},
    author = {Ma, Rao and Qian, Mengjie and Manakul, Potsawee and Gales, Mark and Knill, Kate},
    journal = {arXiv preprint arXiv:2307.04172},
    year = {2023},
    url = {https://arxiv.org/abs/2307.04172},
}

@article{hoffer-etal-2026-retrieval,
    title = {Retrieval from Within: An Intrinsic Capability of Attention-Based Models},
    author = {Hoffer, Elad and Blau, Yochai and Kinderman, Edan and Banner, Ron and Soudry, Daniel and Ginsburg, Boris},
    journal = {arXiv preprint arXiv:2605.05806},
    note = {Accepted to NeurIPS 2026},
    year = {2026},
    url = {https://arxiv.org/abs/2605.05806},
}

\FloatBarrier
\appendix
\counterwithin{table}{section}
\counterwithin{figure}{section}
\renewcommand{\thetable}{\thesection\arabic{table}}
\renewcommand{\thefigure}{\thesection\arabic{figure}}
\section{Batch-Shared Lists in SFT}
\label{sec:batch_shared_lists}
\begin{figure}[!htbp]
\centering
\resizebox{\columnwidth}{!}{%
\begin{tikzpicture}[font=\scriptsize,
    lst/.style={draw=cOrange, fill=cOrange!16, line width=0.6pt, rounded corners=1.5pt, minimum height=0.36cm, inner sep=0pt},
    utt/.style={draw=cBlue, fill=cBlue!14, line width=0.6pt, rounded corners=1.5pt, minimum height=0.36cm, inner sep=0pt},
    chip/.style={rounded corners=1.5pt, minimum width=0.3cm, minimum height=0.22cm, inner sep=0pt, font=\tiny},
    ttl/.style={font=\scriptsize\bfseries, text=cInk, anchor=west},
    note/.style={font=\scriptsize, text=cInkTwo}]

  \node[ttl] at (-0.05,0.68) {(a) One list per utterance};
  \foreach \i/\y in {1/0, 2/-0.45, 3/-0.9, 4/-1.35} {
    \node[lst, minimum width=2.1cm, anchor=south west] at (0,\y) {list $\mathcal{B}_\i$};
    \node[utt, minimum width=0.6cm, anchor=south west] at (2.1,\y) {$u_\i$};
  }
  \node[note] at (1.35,-1.62) {$G$ sequences: $G(L+U)$ tokens};

  \node[ttl] at (3.55,0.68) {(c) Attention mask in (b)};
  \def\s{0.4}
  \begin{scope}[shift={(4.25,0.36)}]
    \foreach \n/\c in {0/$\mathcal{B}$, 1/$u_1$, 2/$u_2$, 3/$u_3$, 4/$u_4$} {
      \node[font=\tiny] at (\n*\s+\s/2, 0.12) {\c};
      \node[font=\tiny, anchor=east] at (-0.03, -\n*\s-\s/2) {\c};
    }
    \fill[cOrange!45] (0,0) -- (0,-\s) -- (\s,-\s) -- cycle;
    \foreach \r in {1,...,4} {
      \fill[cOrange!30] (0,-\r*\s) rectangle (\s,-\r*\s-\s);
      \fill[cBlue!40] (\r*\s,-\r*\s) -- (\r*\s,-\r*\s-\s) -- (\r*\s+\s,-\r*\s-\s) -- cycle;
    }
    \draw[cInkTwo!50, line width=0.3pt, step=\s] (0,0) grid (5*\s,-5*\s);
    \draw[cInkTwo, line width=0.5pt] (0,0) rectangle (5*\s,-5*\s);
  \end{scope}

  \node[ttl] at (-0.05,-2.15) {(b) One shared list per packed sequence ($G = 4$)};
  \node[lst, minimum width=2.75cm, anchor=south west] (sl) at (0,-2.85) {};
  \foreach \x/\lab in {0.08/{$t_1$}, 0.82/{$t_2$}, 1.93/{$t_4$}}
    \node[chip, draw=cGreen, fill=cGreen!25, anchor=west] at (\x,-2.67) {\lab};
  \foreach \x in {0.45, 1.56, 2.30}
    \node[chip, draw=cInkTwo!50, fill=white, anchor=west, text=cInkTwo] at (\x,-2.67) {d};
  \node[chip, draw=cInkTwo!40, fill=cGrid, anchor=west, text=cInkTwo!70] (drop) at (1.19,-2.67) {$t_3$};
  \draw[red!70!black, line width=0.6pt] (drop.south west) -- (drop.north east);
  \foreach \i in {1,...,4} {
    \node[utt, minimum width=0.6cm, anchor=south west] at (2.75+0.6*\i-0.6,-2.85) {$u_\i$};
  }
  \node[note, align=left, anchor=north west] at (0,-2.95)
    {list $\mathcal{B}$: true entities $t_g$ of $u_1,\dots,u_4$ (each dropped with prob.\ $\pi_{\text{drop}}$)\\
     plus distractors d, shuffled \quad $\Rightarrow$ \quad one sequence: $L + GU$ tokens};
\end{tikzpicture}%
}
\caption{Batch-shared lists in SFT. (a) With one list per utterance, $G$ utterances take $G(L+U)$ tokens. (b) With one list shared by the $G$ utterances of a packed sequence, they take $L+GU$ tokens. The shared list holds the union of the group's true entities, each dropped with probability $\pi_{\text{drop}}$, and shuffled distractors. (c) Each utterance attends only to the shared list and to itself, and positions restart for each utterance. Block lengths are illustrative, not to scale.}
\label{fig:shared_lists}
\end{figure}
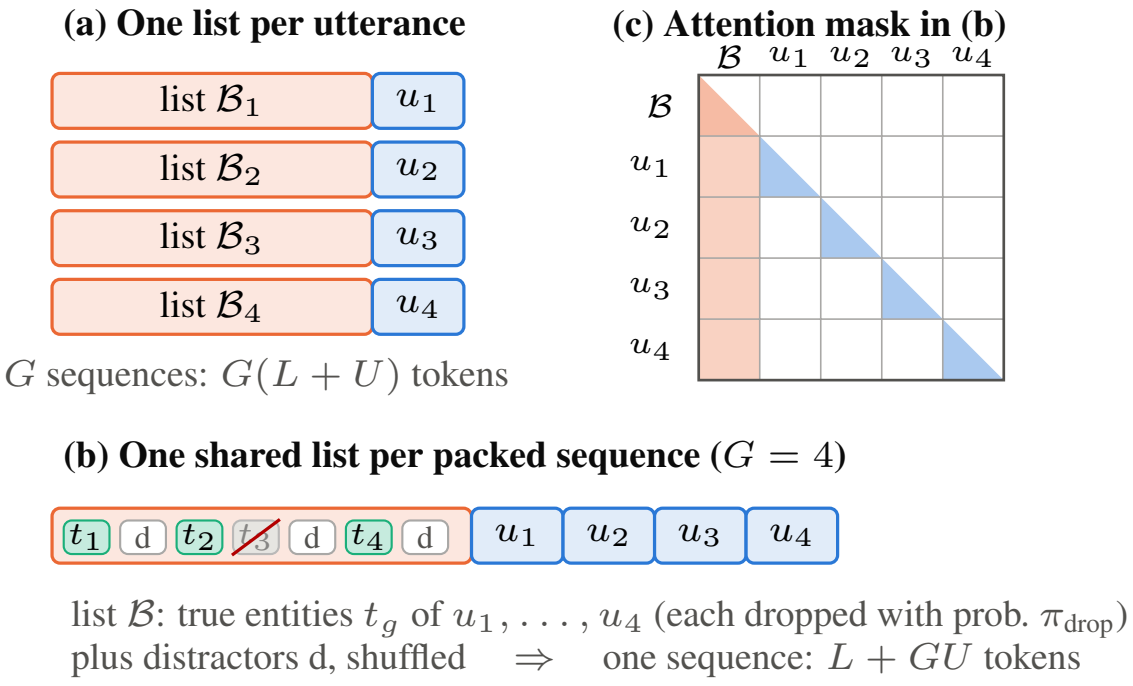

Training with realistic lists is expensive: a list of hundreds or thousands of entries takes thousands of tokens, often more than the utterance itself. Giving every training utterance its own list would multiply the sequence length and cut the number of utterances per batch. We instead share one list among a group of $G$ utterances, as many as fit into one packed training sequence. We place the list once at the front of the sequence (Figure~\ref{fig:shared_lists}). It holds the union of the group's true entities, each dropped independently with probability $\pi_{\text{drop}}$, plus randomly chosen distractors, shuffled together. Attention masks let each utterance attend only to the shared list and to itself, and positions restart for each utterance, so each utterance sees the list at the same relative distance as at inference. As a side effect, each utterance also sees the other $G-1$ utterances' true entities as distractors. These are real entities spoken in similar data, so they are plausibly harder to reject than random pool entries.

\paragraph{Savings.} Let $L$ be the length of a list in tokens and $U$ the average length of an utterance (audio embeddings and text). With one list per utterance, $G$ utterances take $G(L+U)$ tokens, and with a shared list they take $L+GU$. The number of tokens per utterance therefore falls by
\begin{equation}
  S = \frac{L+U}{L/G+U},
  \label{eq:share_speedup}
\end{equation}
which approaches $G$ when the list is much longer than the utterance. The model computes the list's own self-attention, which grows with $L^2$, once per group instead of $G$ times. Data loading benefits in the same way: we draw distractors from the pool, tokenize them and move them to the accelerator once per group instead of once per utterance, so the work of building and fetching lists is divided by $G$. The shared list is slightly longer than a single utterance's list, because it holds the union of the group's true entities, but true entities are a small fraction of a list of hundreds of distractors.

\paragraph{In our setup.} SFT uses this layout with $G = 4$ utterances per list and $\pi_{\text{drop}} = 0.2$. Each list has a uniformly chosen number of 100--1600 distractors. At the average entry length of our lists (about 4.6 tokens), a list with the mean of 850 entries takes about $L = 3{,}900$ tokens, while a 10-second utterance takes about $U = 280$ tokens (125 audio embeddings, 125 $\langle\text{next}\rangle$ tokens and about 30 text tokens). Eq.~\eqref{eq:share_speedup} then gives $S = (3{,}900 + 280)/(975 + 280) \approx 3.3$: sharing processes about 70\% fewer tokens per utterance, computes the list's self-attention a quarter as often, and samples, tokenizes and loads a quarter as many lists. With per-utterance lists of this size, the lists of four utterances alone would fill most of a 16k-token training sequence.

\section{Details of Biasing-Aware RL}
\label{sec:rl_details}

\paragraph{Trajectories and rollouts.} A trajectory is the full streaming output $\hat{\mathbf{y}} = (\hat{y}_1,\dots,\hat{y}_{T})$ for one utterance and list, with probability
\begin{equation}
  \pi_\theta(\hat{\mathbf{y}} \mid \mathbf{x},\mathcal{B}) = \prod_{t=1}^{T} \pi_\theta(\hat{y}_t \mid h_t) .
\end{equation}
The sampler runs the streaming decoder of \secref{sec:form_asr} with sampling: it reads the audio embeddings one by one, samples text tokens until it emits $\langle\text{next}\rangle$, and stops at $\langle\text{eos}\rangle$. Each trainer step uses $P$ utterances, that is $PK$ transcripts. Sampling runs asynchronously, as in actor-learner architectures such as IMPALA \citep{espeholt-etal-2018-impala}: the sampler's weights $\theta_{\text{old}}$ may lag the trainer's weights $\theta$ by up to $\delta_{\max}$ steps, and we discard older transcripts. For the $t$-th token of the $g$-th transcript of prompt $p$, $\hat{y}^{(p,g)}_t$, with decoder state $h^{(p,g)}_t$, $\pi^{(p,g)}_t(\theta) = \pi_\theta(\hat{y}^{(p,g)}_t \mid h^{(p,g)}_t)$, and the sampler returns $\pi^{(p,g)}_t(\theta_{\text{old}})$ for every sampled token. The per-token importance ratio $\rho^{(p,g)}_t$ approximately corrects for the sampler being a few steps behind \citep{espeholt-etal-2018-impala}.

\paragraph{Objective and gradient.} With $R^{(p,g)} = R(\hat{\mathbf{y}}^{(p,g)})$, the baseline is the group mean, without division by the standard deviation:
\begin{equation}
  A^{(p,g)} = R^{(p,g)} - \frac{1}{K}\sum_{g'=1}^{K} R^{(p,g')} .
  \label{eq:advantage}
\end{equation}
We drop prompt $p$ from the kept set $\mathcal{P}$ when $\operatorname{std}_{g'}(R^{(p,g')}) < \epsilon$. The gradient of Eq.~\eqref{eq:rl_loss} is the importance-weighted REINFORCE estimator \citep{williams-1992-simple} with the group-mean baseline of GRPO \citep{shao-etal-2024-deepseekmath}:
\begin{equation}
  \begin{split}
    \nabla_\theta \mathcal{L}_{\text{RL}} = &-\frac{1}{T_{\text{tot}}} \sum_{p \in \mathcal{P}} \sum_{g,t} \\
    &\big(\rho^{(p,g)}_t A^{(p,g)} + \lambda\big) \\
    &\cdot \nabla_\theta \log \pi^{(p,g)}_t(\theta) .
  \end{split}
\end{equation}
With $\theta_{\text{old}} = \theta$ ($\rho = 1$) and $\lambda = 0$, it is a token-level REINFORCE update with a group-mean baseline. The $\lambda$ term is the gradient of the cross-entropy of $\pi_\theta$ on the sampler's tokens, a sample estimate of
\begin{equation}
  \begin{split}
    &\nabla_\theta \mathrm{KL}\big(\pi_{\theta_{\text{old}}} \,\Vert\, \pi_\theta\big) \\
    &\quad\approx -\frac{1}{T_{\text{tot}}} \sum_{p \in \mathcal{P}} \sum_{g,t} \\
    &\qquad \nabla_\theta \log \pi^{(p,g)}_t(\theta),
  \end{split}
\end{equation}
which keeps the trainer close to the policy that produced the data.

\paragraph{Optimization and stopping.} We take one optimizer step per batch with learning rate $\eta$, stop when the median sampler--trainer log-probability gap over recent steps exceeds a threshold, and choose the checkpoint on a held-out list dev set. \secref{sec:models_and_training} gives the values of all hyperparameters.

\section{Cost of List Attention}
\label{sec:app_cost}
In a local layer, the query at position $i$ attends causally to the last $W$ tokens but never to the positions of the system prompt. In a global layer, it attends causally to all positions. With the prompt's keys and values cached once per session, each decoding step still attends to the cached list in every list-reading layer and query head ($H$ query heads and $H_{\text{kv}}$ key/value heads of size $d$):
\begin{equation}
  \text{cost}_{\text{list}}(t) \;\propto\; |\mathcal{G}|\, H d \sum_{i=1}^{N} |b_i| ,
\end{equation}
which grows linearly with the list: $\sum_i |b_i| \approx 520$ keys for $N=100$ and $\approx 4{,}640$ for $N=1000$. The cached keys and values of the list take
\begin{equation}
  \text{mem}_{\text{list}} \;\propto\; 2\, |\mathcal{G}|\, H_{\text{kv}} d \sum_{i=1}^{N} |b_i|
\end{equation}
numbers ($H_{\text{kv}} = 4$ in our model). If all $D$ layers read the list, both would grow by a factor $D/|\mathcal{G}|$. For attention,
\begin{equation}
  \text{cost}_{\text{all}}(t) \;\propto\; D\, H d \sum_{i=1}^{N} |b_i| ,
\end{equation}
so masking saves a factor $D/|\mathcal{G}|$ (3.5 for our model) in per-step list attention and in list key/value memory. With top-$k$ retrieval, the list-reading layers attend to the keys of the $k$ selected entries and to the separator after each entry, which stays visible,
\begin{equation}
  \text{cost}_{\text{top-}k}(t) \;\propto\; |\mathcal{G}|\, H d \Big( \sum_{i \in \mathcal{S}_t} |b_i| + N \Big) ,
\end{equation}
so it still grows with $N$, but by one key per entry instead of $|b_i|$ (about 1,100 keys instead of about 4,640 for $N=1000$). Only the scoring in the single retrieval head still touches all $\sum_i |b_i|$ keys.

\section{Model and Training Details}
\label{sec:app_model}
This appendix gives the parameter count of the model by component (Table~\ref{tab:params}) and its full model, training and decoding configuration (Table~\ref{tab:t3} and \secref{sec:models_and_training}). The 16K vocabulary is small and both ends of the decoder are low-rank (a 256-dimensional input embedding projected up to the decoder width, and an output head that works at width 640 after a down-projection), so all text-vocabulary weights together take only 17M parameters. The encoder has 20 layers with attention to the current and 10 previous embeddings and no look-ahead, and turns 16\,kHz audio into 12.5 embeddings per second. The decoder has 20 query heads and 4 key/value heads of size 64. All public SFT runs use batch 192 sequences of 16k tokens, learning rate $10^{-4}$ with cosine decay, residual dropout 0.1 and SpecAugment \citep{park-etal-2019-specaugment}, on 16 H100 GPUs. With 32 selected entries, top-$k$ retrieval lets the list-reading layers attend to about 1,100 list keys per step (the selected entries and the separators between all entries) instead of about 4,640 for a 1000-entry list.

\begin{table}[!htbp]
\centering
\footnotesize
\setlength{\tabcolsep}{3.5pt}
\begin{tabularx}{\columnwidth}{l>{\raggedright\arraybackslash}Xr}
\toprule
Component & Configuration & Params \\
\midrule
Audio encoder & Streaming Emformer-style encoder, 12.5 embeddings/s & 100.7M \\
Adapter & Linear projection to width 1280 & 1.0M \\
Text embedding & 18,048 $\times$ 256, projected up to 1280 & 4.9M \\
Decoder layers & 14 $\times$ 21.3M (attention with output gate 5.6M, FFN 15.7M) & 298.3M \\
Output head & Down-projection to 640, 18,048 $\times$ 640 text rows & 12.4M \\
\midrule
\textbf{Total} & & \textbf{417.3M} \\
\bottomrule
\end{tabularx}
\caption{Parameter count by component, counted from the checkpoint. The vocabulary has 16,000 text and 2,048 special tokens. Text-vocabulary weights (embedding, up- and down-projections, text output rows) total 17.3M.}
\label{tab:params}
\end{table}

\begin{table}[!htbp]
\centering
\footnotesize
\setlength{\tabcolsep}{3.5pt}
\begin{tabularx}{\columnwidth}{l>{\raggedright\arraybackslash}X}
\toprule
Setting & Value \\
\midrule
\multicolumn{2}{l}{\textbf{Architecture}} \\
Parameters for ASR & 417.3M (Table~\ref{tab:params}) \\
Decoder layers / width & 14 / 1280 \\
Attention heads & 20 query, 4 key-value, size 64, gated output \\
FFN hidden size & 4096 \\
Sliding-window layers & 10 (window 2048) \\
Full-attention layers & 1, 5, 9, 13 (0-indexed) \\
Positions & RoPE ($\theta = 5\cdot10^5$), none in every 4th layer \\
QK-norm & yes \\
Vocabulary & 16K SentencePiece (18,048 rows) \\
Embedding rank & 256 input, 640 output \\
Audio encoder & streaming Emformer-style, 100.7M, 12.5 Hz, no look-ahead \\
Commit delay & 500 ms \\
List visible to & layers 1, 5, 9, 13 (train and test) \\
Initialization & decoder midtrained and encoder pretrained on non-public data; encoder fine-tuned \\
\midrule
\multicolumn{2}{l}{\textbf{SFT (both models)}} \\
Batch & 192 sequences $\times$ 16k tokens \\
Learning rate & $10^{-4}$, cosine to $0.1\times$ over 20k steps \\
Residual dropout & 0.1 \\
SpecAugment & 2 freq.\ masks ($\le$27 bins), 2 time masks ($\le$100 frames), $p = 0.2$ \\
Hardware & 16 H100 GPUs \\
Fixed-SI checkpoint & step 5000 \\
Biasing SFT & from fixed-SI step 1500, 20k steps \\
List size & true entities + 100--1600 distractors \\
True-entity drop & 0.2 per entity \\
\midrule
\multicolumn{2}{l}{\textbf{Biasing RL}} \\
Initialization & biasing SFT step 20000 \\
Algorithm & REINFORCE, group-mean baseline (\secref{sec:biasing_aware_reinforcement_learning}) \\
Samples & $K = 16$ per prompt, $P = 64$ prompts per step \\
Reward & $\beta_{\text{c}} = 0.3$, $\beta_{\text{w}} = 0.2$, entries of $\ge 4$ characters \\
List size & $n_{\min} = 100$, $n_{\max} = 1000$ distractors \\
True-entity drop & $\pi^{\text{RL}}_{\text{drop}} = 0.15$ per utterance (all at once) \\
Learning rate & $\eta = 10^{-6}$ \\
Sampler-trainer KL & $\lambda = 0.01$ \\
Off-policy lag & $\delta_{\max} = 4$ steps \\
Group filter & drop groups with reward std $< \epsilon = 10^{-3}$ \\
Utterances & LS 259k, CV 345k, Vox 44k, TED 91k (long utterances upsampled), MLS 372k, no FLEURS \\
Steps & stopped at 522 (median log-prob gap over 10 steps $> 5\cdot10^{-3}$), step 400 selected on dev \\
\midrule
\multicolumn{2}{l}{\textbf{Fixed-SI RL}} \\
Reward / batch & WER / 4096 \\
Learning rate & $10^{-6}$ \\
Steps & step 100 selected on dev \\
\midrule
\multicolumn{2}{l}{\textbf{Decoding}} \\
Search & greedy, streaming, KV cache \\
Top-k retrieval & head L13H5, $k = 32$, refreshed every step \\
\bottomrule
\end{tabularx}
\caption{Model, training and decoding settings (public setup). LS is LibriSpeech, CV is CommonVoice, Vox is VoxPopuli and TED is TED-LIUM.}
\label{tab:t3}
\end{table}

\section{Data and List Construction}
\label{sec:app_data}
This appendix summarizes how we build biasing lists and how many training utterances contain true entities (\secref{sec:data}).

\paragraph{Licenses.} We use LibriSpeech (CC BY 4.0), TED-LIUM 3 (CC BY-NC-ND 3.0), VoxPopuli (CC0), CommonVoice 15.0 (CC0), FLEURS (CC BY 4.0) and English MLS (CC BY 4.0) for research only, as their licenses permit, and the Qwen3-1.7B tagger under Apache 2.0.

\paragraph{Interleaved training targets.} The streaming targets of \secref{sec:form_asr} need a word end time $e_u$ for every word. We obtain them by forced alignment of each training utterance with a Kaldi aligner \citep{povey-etal-2011-kaldi} against its spoken-form transcript. For CommonVoice, VoxPopuli and FLEURS, whose references are in written form, a text normalizer first converts numbers and other written forms to words. For TED-LIUM, we remove \texttt{<unk>} tokens and rejoin split contractions. We then group the aligned words into segments with the commit delay $\Delta$, which yields the interleaved audio-text sequences used in SFT.

\paragraph{True entities for training.} We tag every training transcript with Qwen3-1.7B \citep{yang-etal-2025-qwen3}, with thinking disabled, greedy decoding and a fixed prompt with ten worked examples, run on the 12.5M unique training transcripts. We keep a tagged entity only if, after the same normalization as the spoken-form transcript (lowercase, with punctuation other than apostrophes replaced by spaces), it occurs in the transcript on word boundaries, it has at least two characters including a letter, and it is not on a stoplist of common words. For LibriSpeech we follow the IS21 definition and also add every transcript word that belongs to the IS21 rare-word set of \citet{le-etal-2021-contextualized}, 209,091 words, recovered from the benchmark's 2000-entry lists. On 3,000 lowercased CommonVoice sentences, Qwen3-1.7B finds 64\% of the entities that GLiNER \citep{zaratiana-etal-2023-gliner} finds on the cased originals, against 54\% for GLiNER itself on lowercase text. We choose Qwen3-1.7B because several training corpora have no casing. Table~\ref{tab:t1} gives the resulting coverage.

\paragraph{Distractors for training.} The training distractor pool is the union of the IS21 rare-word set and every entity kept from the training transcripts (we exclude entries containing a comma, because commas separate list entries), 2,459,113 entries in total. We draw distractors uniformly at random with replacement. We do not filter them against the reference, because with a pool of this size a distractor rarely occurs in the transcript.

\paragraph{Lists in RL.} RL uses one list per utterance, as at inference: the utterance's true entities plus 100--1000 distractors from the same pool, shuffled, with all of the utterance's true entities removed together with probability 0.15 so that the model learns not to force a list entry. We use only utterances with at least one true entity.

\paragraph{Lists for evaluation.} IS21 uses the published lists of \citet{le-etal-2021-contextualized} verbatim, so its numbers are comparable to other papers. For the other five test sets, the true entities are the entities GLiNER finds in the cased test reference (threshold 0.65) that survive into the normalized reference. We draw distractors from a pool of 405,886 unique entities (after de-duplication): the 8,242 GLiNER entities found in these public corpora and 400,000 entities from an in-house GLiNER entity cache built with the same tagger. We reject a candidate that occurs in the utterance's reference, so the scorer can never count a distractor as a hit. Each utterance gets 1000 candidates, and the 100-entry list keeps every true entity and a seeded random sample of the distractors. We lowercase and de-duplicate all lists. At scoring time, the true entities are the list entries that occur in the casefolded reference. The training tagger (Qwen3-1.7B) and the test tagger (GLiNER) differ, so the model cannot learn the test tagger's habits.

\paragraph{Evaluation details.} We evaluate on the following test sets: IS21 (LibriSpeech test-clean 2,620 and test-other 2,939 utterances with the rare-word lists of \citet{le-etal-2021-contextualized}), TED-LIUM 3 (1,139), VoxPopuli (1,834), FLEURS (647), MLS English (3,769) and CommonVoice 15.0 (2,922 utterances in the entity set, 1,344 of them containing an entity, and all 16,386 for plain ASR). Each utterance gets a list of 100 or 1000 entries (true entities plus distractors, with per-set statistics in Table~\ref{tab:t4}). We report WER, \textbf{B-WER} (errors on true-entity words), \textbf{U-WER} (errors on all other words), \textbf{entity recall} (the share of entity occurrences transcribed whole and correct) and \textbf{false alarms} (distractor phrases that appear in the output but not in the reference). We normalize text with the IS21 scorer. Comparisons with the fixed-SI model on VoxPopuli use the 1,744 utterances whose reference text is unique, because 90 utterances share a reference with another speaker, so we cannot pair them with the full-set decode. All numbers use greedy streaming decoding, and every comparison uses identical utterances. Table~\ref{tab:t4} summarizes the entity test sets. They differ widely in how often entities occur (from 20\% of utterances in TED-LIUM to 74\% in IS21), in entity length (IS21 entities are single rare words, while about half of the entities in the other sets have several words) and in domain.

\begin{table}[!htbp]
\centering
\footnotesize
\setlength{\tabcolsep}{3.5pt}
\begin{adjustbox}{max width=\columnwidth}
\begin{tabular}{lrrrrr}
\toprule
Corpus & \begin{tabular}[c]{@{}c@{}}Train\\utts.\end{tabular} & \begin{tabular}[c]{@{}c@{}}Tagged\\entity\end{tabular} & \begin{tabular}[c]{@{}c@{}}Any true\\entity\end{tabular} & \% & \begin{tabular}[c]{@{}c@{}}Kept\\entities\end{tabular} \\
\midrule
LibriSpeech & 281.2k & 99.7k & 258.5k & 91.9 & 246.7k \\
TED-LIUM 3 & 268.2k & 53.7k & 53.7k & 20.0 & 104.5k \\
VoxPopuli & 181.9k & 44.2k & 44.2k & 24.3 & 80.3k \\
CommonVoice 15 & 1.07M & 344.8k & 344.8k & 32.2 & 429.6k \\
FLEURS & 2.6k & 1.1k & 1.1k & 41.4 & 1.7k \\
MLS & 10.80M & 4.44M & 4.44M & 41.1 & 11.92M \\
\bottomrule
\end{tabular}
\end{adjustbox}
\caption{Training utterances with true entities (k: thousands, M: millions). \%: share of utterances with any true entity. LibriSpeech (960h) rows with any entity include those that have only IS21 rare words. MLS is the English part.}
\label{tab:t1}
\end{table}

\section{Per-Set and Supplementary Public Results}
\label{sec:app_results}
This appendix gives per-test-set numbers and supplementary comparisons for the public setup (\secref{sec:public_results}).

\paragraph{Results with 100-entry lists.} The main text uses 1000-entry lists. With 100-entry lists, biasing RL lowers average B-WER from 17.8\% (fixed-SI RL) to 4.2\%, a 76\% relative reduction, and WER from 9.22\% to 8.04\%, a WERR of 12.8\% (Table~\ref{tab:t5full}). Entity recall rises to 92\% on CommonVoice and 96\% on MLS (Table~\ref{tab:t10}), and false alarms are 0.4--1.9 per 100 utterances. On IS21 test-other, our B-WER is 2.97 (Table~\ref{tab:t13a}), and the list removes 89\% of near-miss spellings (Table~\ref{tab:t18}).

\begin{table}[!htbp]
\centering
\small
\begin{tabularx}{\columnwidth}{>{\raggedright\arraybackslash}Xcccc}
\toprule
Model & WER & B-WER & U-WER & Recall \\
\midrule
\multicolumn{5}{l}{\textit{No list}} \\
Fixed-SI SFT & 9.59 & 18.44 & 8.77 & 76.2 \\
Fixed-SI RL & 9.22 & 17.83 & 8.42 & 76.6 \\
Biasing RL & 9.42 & 18.83 & 8.55 & 75.3 \\
\midrule
\multicolumn{5}{l}{\textit{100-entry list}} \\
Biasing RL, full list & \textbf{8.04} & \textbf{4.21} & \textbf{8.37} & \textbf{95.7} \\
Biasing RL, top-32 & 8.09 & 4.50 & 8.41 & 95.4 \\
\midrule
\multicolumn{5}{l}{\textit{1000-entry list}} \\
Biasing RL, full list & \textbf{8.26} & \textbf{5.45} & \textbf{8.50} & \textbf{94.1} \\
Biasing RL, top-32 & 8.39 & 6.83 & \textbf{8.50} & 92.6 \\
\bottomrule
\end{tabularx}
\caption{Unweighted average over six entity test sets (identical utterances), grouped by list condition, with both list sizes. WER, B-WER and U-WER in \%, entity recall in \%. Bold marks the best value within each list-size group.}
\label{tab:t5full}
\end{table}

\paragraph{Per-set results and error sources.} Table~\ref{tab:t6} gives WER and B-WER per test set for every model. With a 100-entry list, the WERR of biasing RL is 16.2\% over fixed-SI SFT (9.59\%) and 12.8\% over fixed-SI RL (9.22\%). The gain holds on every test set and is largest where names are hardest: CommonVoice (30.2 $\rightarrow$ 7.4), FLEURS (23.3 $\rightarrow$ 5.6) and MLS (21.6 $\rightarrow$ 3.7). U-WER is unchanged (8.4 vs. 8.4 for fixed-SI RL), so the list helps entity words without hurting the rest. Without a list, the biasing RL model performs on par with fixed-SI (WER 9.4 vs.\ 9.2--9.6, Table~\ref{tab:nolist}). 

Table~\ref{tab:t7} repeats the per-set comparison with 1000-entry lists. Every biasing model still far outperforms the fixed-SI model on entity words, and biasing RL is best on every set except TED-LIUM B-WER, where the masked SFT model is ahead by 0.33 (two entity words).

Comparing the fixed-SI SFT model (no list) with the biasing RL model (100-entry list), nearly all of the WER gain is on entity words: U-WER improves by only 0.05--1.0 points, mostly through fewer deletions. Wrong list picks (a substituted or inserted word that is a list word, not in the reference, not a true entity and not among the 2000 most frequent words) occur 0.4--2.9 times per 100 utterances, far fewer than the entity words the list fixes.

\paragraph{Utterances without entities.} On utterances that contain no true entity, the list holds only distractors, so any change in WER is a cost of biasing. Table~\ref{tab:t9} shows that in the reported conditions biasing RL is never more than 0.21 WER worse than the fixed-SI model, and it is better in five of the nine conditions. The 5000-step masked SFT model does not: with 1000-entry lists on CommonVoice its WER rises to 24.3, through inserted list words and truncated outputs. Longer SFT and RL remove this failure.

\paragraph{Recall details.} Tables~\ref{tab:t10} and~\ref{tab:t12} give the per-set numbers behind Figure~\ref{fig:f3}. We count recall per entity occurrence: all words of the entity must appear consecutively as whole words in the output. Multi-word entities gain the most from the list (100-entry lists: CommonVoice 57\% $\rightarrow$ 90\%, FLEURS 63\% $\rightarrow$ 91\%, MLS 67\% $\rightarrow$ 96\%), and they account for a large share of the recall that top-32 loses with 1000-entry lists. We count false alarms, distractors from the list that appear in the output but not in the reference, against the same list the model received. For the no-list models, we use the 100-entry list, so their rate is the chance rate of a list phrase appearing. Per 100 utterances, the biasing RL model writes 0.40--1.91 such distractors with 100-entry lists and 0.80--6.53 with 1000-entry lists (up to 7.91 with top-32), against at most 0.16 by chance without a list (Table~\ref{tab:t12}).

\begin{figure}[!htbp]
\centering
\begin{tikzpicture}
\begin{axis}[paperaxis, width=\columnwidth, height=5.4cm,
    xmode=log, ymode=log, xmin=25, xmax=16000, ymin=3.5, ymax=26,
    xtick={30,100,300,1000,3000,10000}, xticklabels={30M,100M,300M,1B,3B,10B},
    ytick={4,5,7,10,15,20}, yticklabels={4,5,7,10,15,20}, minor tick num=0,
    xmajorgrids, ymajorgrids, grid style={cGrid},
    xlabel={Model parameters (log scale)}, ylabel={B-WER (\%), test-other, $N{=}1000$},
    legend columns=2, legend style={at={(0.5,1.03)}, anchor=south, /tikz/every even column/.append style={column sep=4pt}}]
  \addlegendimage{only marks, mark=*, mark options={fill=cBlue, draw=cBlue}} \addlegendentry{Ours}
  \addlegendimage{only marks, mark=square*, mark options={fill=cOrange, draw=cOrange}} \addlegendentry{LibriSpeech-960h only}
  \addlegendimage{only marks, mark=triangle*, mark options={fill=cGreen, draw=cGreen}} \addlegendentry{Speech LLM}
  \addlegendimage{only marks, mark=o, mark options={draw=cInkTwo, fill=white}} \addlegendentry{hollow = offline or not reported}
  \addplot[only marks, mark=*, mark size=2.2pt, mark options={fill=cBlue, draw=cBlue}, forget plot] coordinates {(420,4.82) (420,6.04)};
  \addplot[only marks, mark=square*, mark size=2.2pt, mark options={fill=cOrange, draw=cOrange}, forget plot] coordinates {(83,20.5)};
  \addplot[only marks, mark=square*, mark size=2.2pt, mark options={fill=white, draw=cOrange, line width=1pt}, forget plot] coordinates {(41,8.5) (71.5,10.84)};
  \addplot[only marks, mark=triangle*, mark size=2.2pt, mark options={fill=white, draw=cGreen, line width=1pt}, forget plot]
     coordinates {(7300,9.33) (8000,6.6) (7000,8.62) (5600,4.04)};
  \node[font=\tiny, anchor=west] at (axis cs:470,4.6) {Ours (biasing RL)};
  \node[font=\tiny, anchor=west] at (axis cs:470,6.3) {Ours, top-32};
  \node[font=\tiny, anchor=west] at (axis cs:92,20.5) {Le et al.};
  \node[font=\tiny, anchor=west] at (axis cs:45,8.0) {DynVoc CTC/att.};
  \node[font=\tiny, anchor=west] at (axis cs:78,11.6) {Zipformer + NB};
  \node[font=\tiny, anchor=east] at (axis cs:6600,9.9) {CTC-assisted LLM};
  \node[font=\tiny, anchor=east] at (axis cs:7200,6.2) {BR-ASR};
  \node[font=\tiny, anchor=south east] at (axis cs:15000,7.6) {SAP2-TPI};
  \node[font=\tiny, anchor=west] at (axis cs:6200,4.04) {RLBR};
\end{axis}
\end{tikzpicture}
\caption{IS21 test-other B-WER (N = 1000) against model size. Filled markers stream, and hollow markers are offline or do not report streaming. Speech-LLM sizes are approximate, and systems without a reported size are omitted.}
\label{fig:f4}
\end{figure}
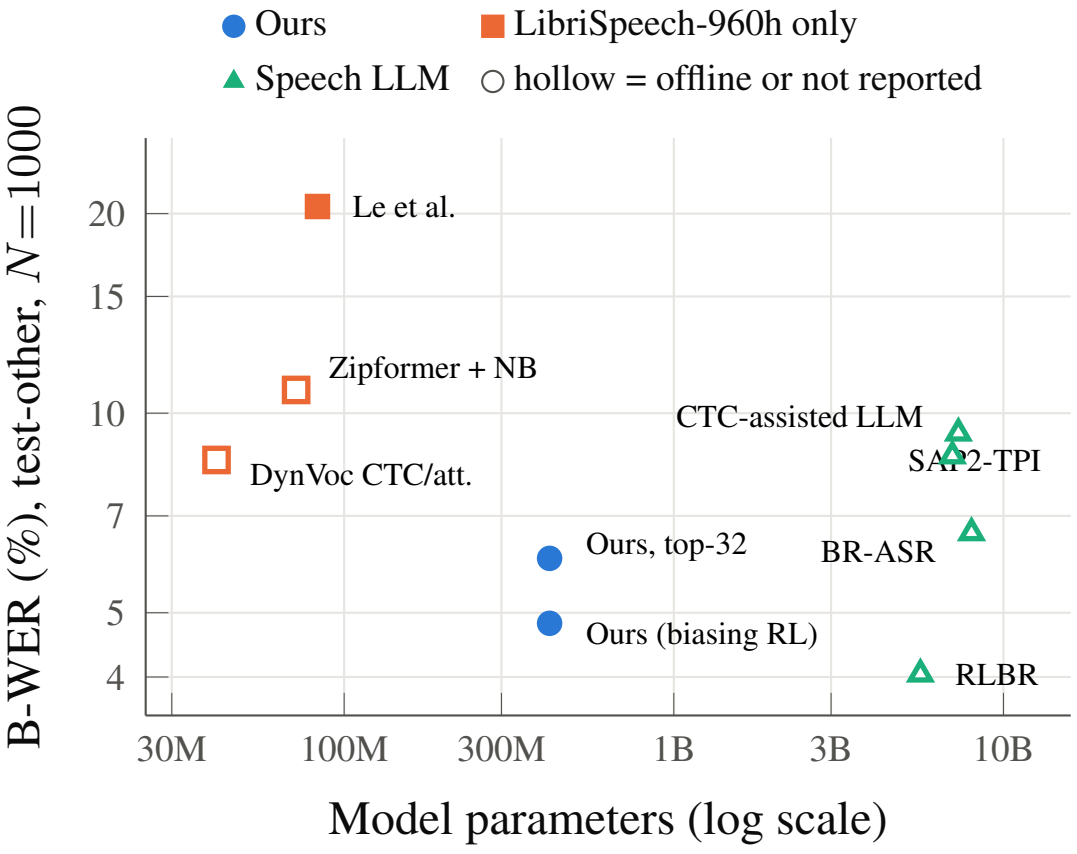

\paragraph{Published systems and plain ASR.} IS21 is the only one of our test sets with a standard biasing list shared across papers. Tables~\ref{tab:t13a} and \ref{tab:t13b} and Figure~\ref{fig:f4} compare against systems trained only on LibriSpeech and against large speech LLMs. Our B-WER is the lowest of every LibriSpeech-only and every streaming system, 23--50\% lower than the strongest of them, and below every speech LLM except RLBR, a much larger offline model. Our weakness is non-entity words: with 100-entry lists, our U-WER of 1.41 / 4.15 trails the Zipformer (1.11 / 3.08) and the speech LLMs (about 1.0 / 2.3), so total WER trails them as well. Our training data is larger than LibriSpeech, but far smaller than the speech LLMs' pretraining. On the complete test sets without any list, RL with a WER reward (fixed-SI RL) improves WER on six of the seven sets. The 5000-step masked SFT model, run without a list, is worse than the fixed-SI model on all sets except TED-LIUM, because it never sees a training example without a list. Longer SFT and RL close most of this gap (Table~\ref{tab:t5full}). Table~\ref{tab:t17} compares against Whisper \citep{radford-etal-2022-robust}, which we decode on the same CommonVoice 15 audio (greedy, English forced) and score with the IS21 normalizer, on the entity set and on the full test set. Without a list, our fixed-SI RL model is level with Whisper small on CommonVoice 15 (17.16 vs. 17.14 WER in our decodes) and behind Whisper large-v2 (11.45). On the CommonVoice entity utterances, however, Whisper large-v2 without a list has 22.5\% B-WER, against 7.4\% for our model with a list: for names, the list matters more than model size.

\begin{table*}[!tbp]
\centering
\small
\begin{adjustbox}{max width=\textwidth}
\begin{tabular}{lcccccccccc}
\toprule
\multirow{2}{*}{Test set} & \multicolumn{2}{c}{Fixed-SI SFT (no list)} & \multicolumn{2}{c}{Masked SFT 5000} & \multicolumn{2}{c}{Masked SFT 20000} & \multicolumn{2}{c}{Biasing RL} & \multicolumn{2}{c}{Biasing RL, top-32} \\
\cmidrule(lr){2-3}
\cmidrule(lr){4-5}
\cmidrule(lr){6-7}
\cmidrule(lr){8-9}
\cmidrule(lr){10-11}
 & WER & B-WER & WER & B-WER & WER & B-WER & WER & B-WER & WER & B-WER \\
\midrule
IS21 & 4.29 & 14.54 & 2.93 & 3.04 & 2.70 & 2.24 & \textbf{2.70} & \textbf{2.02} & 2.72 & 2.21 \\
TED-LIUM 3 & 5.66 & 12.07 & 5.42 & 3.64 & 5.50 & 2.31 & \textbf{5.33} & \textbf{1.82} & 5.38 & 2.48 \\
VoxPopuli & 9.26 & 8.88 & 9.38 & 5.17 & 9.23 & 4.96 & \textbf{8.89} & \textbf{4.72} & 8.91 & 4.86 \\
FLEURS & 11.96 & 23.33 & 10.77 & 6.67 & 9.82 & 5.81 & \textbf{9.59} & \textbf{5.58} & 9.72 & 5.81 \\
MLS & 9.05 & 21.62 & 9.05 & 5.06 & 8.39 & 4.32 & \textbf{8.15} & \textbf{3.74} & 8.17 & 4.00 \\
CommonVoice 15 & 17.33 & 30.19 & 15.20 & 9.03 & 14.11 & 8.54 & \textbf{13.58} & \textbf{7.38} & 13.65 & 7.61 \\
\bottomrule
\end{tabular}
\end{adjustbox}
\caption{Per test set, 100-entry list (\%).}
\label{tab:t6}
\end{table*}

\begin{table}[!htbp]
\centering
\footnotesize
\setlength{\tabcolsep}{3.5pt}
\begin{adjustbox}{max width=\columnwidth}
\begin{tabular}{lcccccc}
\toprule
\multirow{2}{*}{Test set} & \multicolumn{2}{c}{Fixed-SI SFT} & \multicolumn{2}{c}{Fixed-SI RL} & \multicolumn{2}{c}{Biasing RL} \\
\cmidrule(lr){2-3}\cmidrule(lr){4-5}\cmidrule(lr){6-7}
 & WER & B-WER & WER & B-WER & WER & B-WER \\
\midrule
IS21 & 4.29 & 14.54 & 4.25 & 14.53 & 4.36 & 15.99 \\
TED-LIUM 3 & 5.66 & 12.07 & 5.43 & 11.74 & 5.66 & 12.73 \\
VoxPopuli & 9.26 & 8.88 & 9.00 & 8.70 & 9.07 & 9.09 \\
FLEURS & 11.96 & 23.33 & 11.42 & 21.78 & 11.40 & 22.33 \\
MLS & 9.05 & 21.62 & 8.81 & 21.28 & 9.17 & 22.76 \\
CommonVoice 15 & 17.33 & 30.19 & 16.39 & 28.97 & 16.87 & 30.07 \\
\midrule
\textbf{Average} & 9.59 & 18.44 & 9.22 & 17.83 & 9.42 & 18.83 \\
\bottomrule
\end{tabular}
\end{adjustbox}
\caption{Per test set without a list (\%), on the utterances of Tables~\ref{tab:t6} and~\ref{tab:t7}. Biasing RL is the same model given no list.}
\label{tab:nolist}
\end{table}

\begin{table*}[!tbp]
\centering
\small
\begin{adjustbox}{max width=\textwidth}
\begin{tabular}{lcccccccccc}
\toprule
\multirow{2}{*}{Test set} & \multicolumn{2}{c}{Fixed-SI SFT (no list)} & \multicolumn{2}{c}{Masked SFT 5000} & \multicolumn{2}{c}{Masked SFT 20000} & \multicolumn{2}{c}{Biasing RL} & \multicolumn{2}{c}{Biasing RL, top-32} \\
\cmidrule(lr){2-3}
\cmidrule(lr){4-5}
\cmidrule(lr){6-7}
\cmidrule(lr){8-9}
\cmidrule(lr){10-11}
 & WER & B-WER & WER & B-WER & WER & B-WER & WER & B-WER & WER & B-WER \\
\midrule
IS21 & 4.29 & 14.54 & 3.26 & 4.80 & 3.03 & 3.53 & \textbf{3.01} & \textbf{3.31} & 3.10 & 4.18 \\
TED-LIUM 3 & 5.66 & 12.07 & 5.46 & 3.97 & 5.51 & \textbf{2.98} & \textbf{5.41} & 3.31 & 5.43 & 4.13 \\
VoxPopuli & 9.26 & 8.88 & 9.46 & 5.66 & 8.97 & 5.28 & \textbf{8.90} & \textbf{5.21} & 8.93 & 5.49 \\
FLEURS & 11.96 & 23.33 & 10.89 & 7.36 & 9.99 & 6.67 & \textbf{9.76} & \textbf{6.12} & 9.98 & 8.53 \\
MLS & 9.05 & 21.62 & 9.11 & 6.59 & 8.49 & 5.72 & \textbf{8.36} & \textbf{4.94} & 8.47 & 6.40 \\
CommonVoice 15 & 17.33 & 30.19 & 19.26 & 12.39 & 14.56 & 10.82 & \textbf{14.12} & \textbf{9.81} & 14.40 & 12.24 \\
\textbf{Average} & 9.59 & 18.44 & 9.57 & 6.80 & 8.43 & 5.83 & \textbf{8.26} & \textbf{5.45} & 8.39 & 6.83 \\
\bottomrule
\end{tabular}
\end{adjustbox}
\caption{Per test set, 1000-entry lists (\%). The fixed-SI model takes no list, so its numbers repeat Table~\ref{tab:t6}.}
\label{tab:t7}
\end{table*}

\begin{table*}[!tbp]
\centering
\small
\begin{adjustbox}{max width=\textwidth}
\begin{tabular}{lccccccc}
\toprule
Test set & List & Utt. & Fixed-SI SFT (no list) & Masked SFT 5000 & Masked SFT 20000 & Biasing RL & Biasing RL, top-32 \\
\midrule
IS21 & 100 & 1,438 & 3.20 & 3.26 & 3.07 & 3.09 & 3.11 \\
IS21 & 1000 & 1,438 & 3.20 & 3.41 & 3.32 & 3.41 & 3.31 \\
TED-LIUM 3 & 100 & 908 & 5.57 & 5.51 & 5.66 & 5.48 & 5.50 \\
VoxPopuli & 100 & 832 & 9.26 & 10.00 & 9.34 & 9.21 & 9.19 \\
FLEURS & 100 & 250 & 10.23 & 11.44 & 10.30 & 9.88 & 10.12 \\
MLS & 100 & 1,550 & 8.46 & 9.60 & 8.67 & 8.51 & 8.50 \\
MLS & 1000 & 1,550 & 8.46 & 9.44 & 8.70 & 8.62 & 8.70 \\
CommonVoice 15 & 100 & 1,578 & 15.79 & 17.20 & 16.00 & 15.36 & 15.45 \\
CommonVoice 15 & 1000 & 1,578 & 15.79 & 24.29 & 16.22 & 15.82 & 15.65 \\
\bottomrule
\end{tabular}
\end{adjustbox}
\caption{WER (\%) on utterances with no true entity, for selected sets and list sizes.}
\label{tab:t9}
\end{table*}

\begin{table*}[!tbp]
\centering
\small
\begin{adjustbox}{max width=\textwidth}
\begin{tabular}{lcccccccc}
\toprule
\multirow{2}{*}{Test set} & \multirow{2}{*}{Entities} & \multicolumn{3}{c}{No list} & \multicolumn{2}{c}{100-entry list} & \multicolumn{2}{c}{1000-entry list} \\
\cmidrule(lr){3-5}
\cmidrule(lr){6-7}
\cmidrule(lr){8-9}
 &  & Fixed-SI SFT & Fixed-SI RL & Biasing RL & Full & Top-32 & Full & Top-32 \\
\midrule
IS21 & 11,053 / 0 & 85.7 & 85.7 & 84.3 & 98.1 & 97.9 & 96.9 & 96.0 \\
TED-LIUM 3 & 173 / 170 & 85.1 & 84.8 & 84.5 & 98.8 & 98.5 & 97.1 & 96.8 \\
VoxPopuli & 741 / 765 & 89.1 & 89.4 & 88.8 & 95.4 & 95.2 & 95.0 & 94.4 \\
FLEURS & 340 / 339 & 70.1 & 71.7 & 70.4 & 93.5 & 93.1 & 92.8 & 90.0 \\
MLS & 2,281 / 1,667 & 69.3 & 69.3 & 67.2 & 96.5 & 96.2 & 94.6 & 92.7 \\
CommonVoice 15 & 850 / 1,000 & 57.8 & 58.7 & 56.8 & 91.6 & 91.3 & 88.5 & 85.6 \\
\textbf{Average} &  & 76.2 & 76.6 & 75.3 & \textbf{95.7} & 95.4 & \textbf{94.1} & 92.6 \\
\bottomrule
\end{tabular}
\end{adjustbox}
\caption{Entity recall (\%) per test set. Entities: single-word / multi-word occurrences in the references. Biasing RL without a list is the same model given no list.}
\label{tab:t10}
\end{table*}

\begin{table}[!htbp]
\centering
\footnotesize
\setlength{\tabcolsep}{2.5pt}
\begin{adjustbox}{max width=\columnwidth}
\begin{tabular}{lccccccc}
\toprule
\multirow{3}{*}{Test set} & \multicolumn{2}{c}{Fixed-SI} & \multicolumn{5}{c}{Biasing RL} \\
\cmidrule(lr){2-3}\cmidrule(lr){4-8}
 & \multirow{2}{*}{SFT} & \multirow{2}{*}{RL} & \multirow{2}{*}{No list} & \multicolumn{2}{c}{100 entries} & \multicolumn{2}{c}{1000 entries} \\
\cmidrule(lr){5-6}\cmidrule(lr){7-8}
 & & & & Full & Top-32 & Full & Top-32 \\
\midrule
IS21 & 0.02 & 0.02 & 0.02 & 1.85 & 1.82 & 4.19 & 4.28 \\
TED-LIUM 3 & 0.00 & 0.00 & 0.00 & 0.44 & 0.35 & 1.23 & 1.58 \\
VoxPopuli & 0.06 & 0.06 & 0.06 & 0.40 & 0.29 & 0.80 & 0.92 \\
FLEURS & 0.00 & 0.00 & 0.00 & 0.77 & 0.93 & 2.78 & 3.09 \\
MLS & 0.13 & 0.13 & 0.16 & 1.91 & 1.99 & 6.53 & 7.91 \\
CommonVoice 15 & 0.07 & 0.07 & 0.07 & 1.27 & 1.44 & 5.10 & 5.54 \\
\bottomrule
\end{tabular}
\end{adjustbox}
\caption{False alarms: distractor phrases from the list that appear in the output but not in the reference, per 100 utterances. Fixed-SI models take no list.}
\label{tab:t12}
\end{table}

\begin{table*}[!tbp]
\centering
\small
\begin{tabularx}{\textwidth}{>{\raggedright\arraybackslash}Xcccccccc}
\toprule
\multirow{2}{*}{System} & \multirow{2}{*}{Params} & \multirow{2}{*}{Stream} & \multicolumn{3}{c}{test-clean} & \multicolumn{3}{c}{test-other} \\
\cmidrule(lr){4-6}
\cmidrule(lr){7-9}
 &  &  & WER & U-WER & B-WER & WER & U-WER & B-WER \\
\midrule
\textbf{Ours, biasing RL} & 0.42B & yes & \textbf{1.38} & \textbf{1.41} & \textbf{1.13} & \textbf{4.03} & \textbf{4.15} & \textbf{2.97} \\
Ours, biasing RL, top-32 & 0.42B & yes & 1.38 & 1.41 & 1.22 & 4.06 & 4.15 & 3.29 \\
Ours, masked SFT 20000 & 0.42B & yes & 1.41 & 1.43 & 1.23 & 3.99 & 4.06 & 3.33 \\
Ours, fixed-SI SFT (no list) & 0.42B & yes & 2.42 & 1.64 & 8.73 & 6.16 & 4.50 & 20.79 \\
\citet{le-etal-2021-contextualized}, deep biasing + WFST & 83M & yes & 2.81 & 2.2 & 7.4 & 8.10 & 7.0 & 17.7 \\
\citet{le-etal-2021-contextualized}, + biased NNLM & 83M + LM & yes & 1.98 & 1.5 & 5.7 & 5.86 & 4.9 & 14.1 \\
CPPN \citep{huang-etal-2023-contextualized} & - & no & 3.40 & 2.6 & 10.4 & 7.77 & 6.0 & 23.0 \\
GA-CE \citep{tang-etal-2024-improving} & - & - & 2.2 & 1.8 & 5.1 & 5.4 & 4.7 & 12.2 \\
\citet{qiu-etal-2023-improving} & - & yes & 2.06 & 2.1 & 2.0 & 5.38 & 5.5 & 4.4 \\
DynVoc RNN-T \citep{sudo-etal-2024-contextualized} & 31M & yes & 2.43 & - & 3.1 & - & - & - \\
DynVoc CTC/att. \citep{sudo-etal-2024-contextualized} & 41M & no & 1.80 & 1.7 & 2.8 & 4.63 & 4.3 & 7.1 \\
Zipformer + NB \citep{huang-etal-2024-improving} & 72M & - & 1.24 & 1.11 & 2.29 & 3.32 & 3.08 & 5.46 \\
CTC-assisted LLM \citep{yang-etal-2024-ctc} & \textasciitilde{}7B & no & 1.27 & 1.00 & 3.67 & 2.72 & 2.16 & 8.02 \\
BR-ASR \citep{gong-etal-2025-brasr} & \textasciitilde{}8B & no & 1.2 & - & 2.3 & 2.7 & - & 6.1 \\
SAP2-TPI \citep{rong-etal-2026-speech} & 7B & no & 1.12 & 0.89 & 3.03 & 2.60 & 2.18 & 6.55 \\
RLBR \citep{ren-etal-2026-rlbr} & 5.6B & no & 0.82 & 0.85 & 0.59 & 2.25 & 2.26 & 2.11 \\
\bottomrule
\end{tabularx}
\caption{IS21 results with 100-entry lists (N = 100), in \%. Published numbers are copied from each paper, and ``-'' means not reported.}
\label{tab:t13a}
\end{table*}

\begin{table}[!htbp]
\centering
\small
\begin{tabularx}{\columnwidth}{>{\raggedright\arraybackslash}Xccc}
\toprule
\multirow{2}{*}{System} & \multicolumn{2}{c}{Entity set} & Full set \\
 & WER & B-WER & WER \\
\midrule
Whisper small (no list) & 17.90 & 28.80 & 17.14 \\
Whisper medium (no list) & 12.32 & 23.85 & 12.81 \\
Whisper large-v2 (no list) & \textbf{11.19} & 22.49 & \textbf{11.45} \\
Ours, fixed-SI SFT (no list) & 17.33 & 30.19 & 18.43 \\
Ours, fixed-SI RL (no list) & 16.39 & 28.97 & 17.16 \\
\textbf{Ours, biasing RL, 100-entry list} & 13.58 & \textbf{7.38} & - \\
Ours, biasing RL, 1000-entry list & 14.12 & 9.81 & - \\
\bottomrule
\end{tabularx}
\caption{CommonVoice 15: Whisper without a list against our models (\%, IS21 normalizer), on the entity set (2,922 utterances) and on the full test set (16,386 utterances, no list). Bold: best per column.}
\label{tab:t17}
\end{table}

\paragraph{Non-public test sets.} Table~\ref{tab:inhouse_stats} describes the four non-public test sets and gives the name-only results with each user's full contact list. We count a contact name as present when a list entry occurs in the normalized reference on word boundaries. References include the wake phrase.

\begin{table}[!htbp]
\centering
\footnotesize
\setlength{\tabcolsep}{3pt}
\begin{adjustbox}{max width=\columnwidth}
\begin{tabular}{lrrrc}
\toprule
Test set & Utt. & \begin{tabular}[c]{@{}c@{}}Utt. with\\name (\%)\end{tabular} & \begin{tabular}[c]{@{}c@{}}Name\\words (\%)\end{tabular} & List \\
\midrule
Calling & 5,417 & 89.7 & 26.2 & $\le$1000 \\
Messaging & 5,106 & 93.4 & 24.5 & $\le$1000 \\
Dictation & 4,626 & 26.2 & 6.0 & $\le$1000 \\
Name only & 2,196 & -- & -- & $\le$1000 \\
\midrule
\multicolumn{5}{l}{\textit{Name only, full contact list (median 1,603, max 8,139 names)}} \\
\multicolumn{5}{l}{\quad Full list: WERR 48.3\%, recall 81.1\%. Top-32: WERR 40.1\%, recall 77.0\%} \\
\bottomrule
\end{tabular}
\end{adjustbox}
\caption{Non-public test sets. Utt.\ is the number of scored utterances, and name shares are computed on all decoded utterances. WERR is relative to the no-list baseline of Table~\ref{tab:t27}. Nearly every name-only utterance is a contact name.}
\label{tab:inhouse_stats}
\end{table}

\paragraph{Dictation: lists without the spoken name.}
\label{sec:app_dictation}
Contact names are rare in dictated messages, so most dictation lists hold only distractors. Table~\ref{tab:dictation_split} splits the dictation set by whether the reference contains one of the speaker's contact names (the annotated true entities), over all 4,637 decoded utterances. On the 1,225 utterances (26\%) that contain one, the list lowers WER by 7.4\% relative. On the other 3,412, every entry of a list of up to 1000 contacts is a distractor, the hardest robustness condition: the model writes a wrong list name in only 0.9 of 100 utterances, against 0.03 by chance for the no-list baseline, and WER rises by 10.9\% relative. Wrong list names account for roughly a third of that increase. The rest includes differences between the two separately trained models, because the baseline is a different model trained without lists. The overall dictation WERR of $-$2.8\% is the balance of the two subsets. We count a wrong list name when a list entry of at least four characters occurs in the output on word boundaries but not in the reference. Scoring uses the same scorer as Table~\ref{tab:t27}.

\begin{table}[!htbp]
\centering
\footnotesize
\setlength{\tabcolsep}{3pt}
\begin{adjustbox}{max width=\columnwidth}
\begin{tabular}{lrcccc}
\toprule
 & & \multicolumn{2}{c}{WERR (\%)} & \multicolumn{2}{c}{Wrong list names / 100 utt.} \\
\cmidrule(lr){3-4}\cmidrule(lr){5-6}
Dictation subset & Utt. & Full & Top-32 & Full / top-32 & No list \\
\midrule
All & 4,637 & $-$2.8 & $-$4.5 & 1.64 / 1.77 & 0.26 \\
With a contact name & 1,225 & \textbf{+7.4} & +5.3 & 3.67 / 4.08 & 0.90 \\
No contact name (all distractors) & 3,412 & $-$10.9 & $-$12.1 & 0.91 / 0.94 & 0.03 \\
\bottomrule
\end{tabular}
\end{adjustbox}
\caption{Non-public dictation set split by whether the utterance contains one of the speaker's contact names. WERR is relative to the no-list baseline of Table~\ref{tab:t27} (higher is better). For the no-list baseline, wrong list names are the chance rate of a list entry appearing in its output.}
\label{tab:dictation_split}
\end{table}

\section{SFT versus RL Details}
\label{sec:app_sftrl}
This appendix gives entity-word error types and the changes between training stages (\secref{sec:sft_versus_rl}).

Longer SFT gives the larger part of the biasing gain: average B-WER drops from 5.43 to 4.70 between 5000 and 20000 SFT steps with 100-entry lists, and from 6.80 to 5.83 with 1000-entry lists. Biasing RL then lowers it further to 4.21 and 5.45, improving 11 of 12 test conditions (the exception is TED-LIUM with 1000 entries, a difference of two entity words). The gain comes mainly from recovered deletions: on CommonVoice, deletions fall from 4.5\% to 3.2\%, and RL completes utterances that SFT truncates after a misrecognized start (``the world war two'' $\rightarrow$ ``the world war two wooden \textbf{kremlin} was put out''). The price is more confident list use: wrong list picks rise up to 1.7x. RL without a list (fixed-SI RL) improves WER on six of seven full test sets but leaves B-WER almost unchanged, because without a list the model has no candidate spellings for rare names at inference.

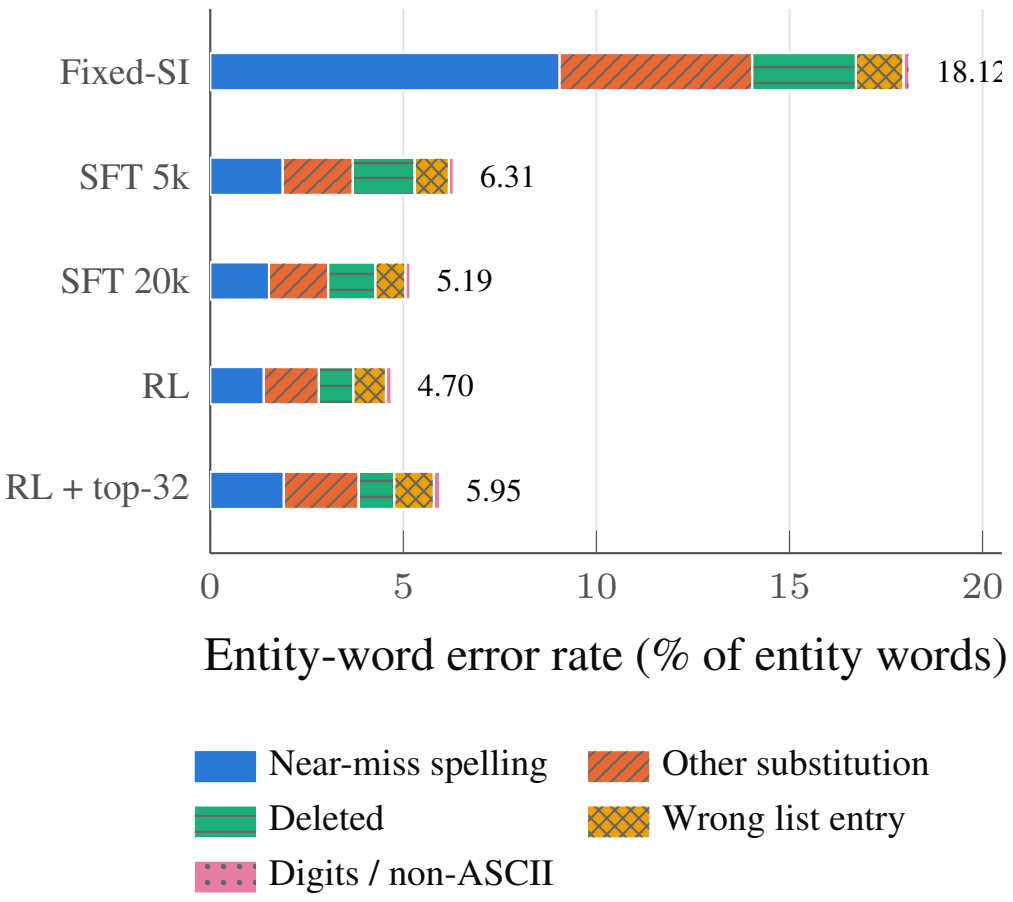
\begin{figure}[!htbp]
\centering
\begin{adjustbox}{max width=\columnwidth}
\begin{tikzpicture}
\begin{axis}[paperaxis, xbar stacked, scale only axis, width=0.68\columnwidth, height=3.6cm, bar width=7pt,
    xmin=0, xmax=20.5, xmajorgrids, grid style={cGrid},
    ytick={0,...,4}, yticklabels={Fixed-SI,SFT 5k,SFT 20k,RL,RL + top-32}, yticklabel style={font=\scriptsize},
    y dir=reverse, enlarge y limits=0.15, ytick style={draw=none},
    xlabel={Entity-word error rate (\% of entity words)},
    legend columns=2, legend style={font=\scriptsize, at={(0.45,-0.32)}, anchor=north, /tikz/every even column/.append style={column sep=4pt}},
    reverse legend=false, area legend,
    legend image code/.code={\draw[#1] (0cm,-0.11cm) rectangle (0.42cm,0.11cm);}]
  \addplot[fill=cBlue, draw=white] coordinates {(9.04,0) (1.87,1) (1.52,2) (1.38,3) (1.90,4)};
  \addplot[fill=cOrange, draw=white, postaction={pattern=north east lines, pattern color=black!60}] coordinates {(4.99,0) (1.82,1) (1.53,2) (1.43,3) (1.94,4)};
  \addplot[fill=cGreen, draw=white, postaction={pattern=horizontal lines, pattern color=black!60}] coordinates {(2.69,0) (1.60,1) (1.22,2) (0.89,3) (0.92,4)};
  \addplot[fill=cYellow, draw=white, postaction={pattern=crosshatch, pattern color=black!60}] coordinates {(1.23,0) (0.89,1) (0.78,2) (0.85,3) (1.03,4)};
  \addplot[fill=cPink, draw=white, postaction={pattern=dots, pattern color=black!60}] coordinates {(0.16,0) (0.13,1) (0.14,2) (0.15,3) (0.16,4)};
  \legend{Near-miss spelling, Other substitution, Deleted, Wrong list entry, Digits / non-ASCII}
  \node[font=\tiny, anchor=west] at (axis cs:18.27,0) {18.12};
  \node[font=\tiny, anchor=west] at (axis cs:6.46,1) {6.31};
  \node[font=\tiny, anchor=west] at (axis cs:5.34,2) {5.19};
  \node[font=\tiny, anchor=west] at (axis cs:4.85,3) {4.70};
  \node[font=\tiny, anchor=west] at (axis cs:6.10,4) {5.95};
\end{axis}
\end{tikzpicture}%
\end{adjustbox}
\caption{Entity-word errors by type, 1000-entry lists, all sets pooled. Fixed-SI is fixed-SI SFT without a list, SFT 5k and 20k are masked biasing SFT after 5000 and 20000 steps, and RL is biasing RL. The list removes 85\% of near-miss spellings, and RL mainly removes deletions.}
\label{fig:f5}
\end{figure}

Table~\ref{tab:t18} gives the entity-word error rate and its parts (Figure~\ref{fig:f5} shows the same breakdown with 1000-entry lists), pooled over all six sets with 100-entry lists. Without a list, half of all entity errors are near-miss spellings (``carpinito'' for Carpanedo), and the list removes 89\% of them. Longer SFT and RL then mainly reduce deletions.

Counting entity words that each training step fixes or breaks on identical utterances, RL from the 20000-step SFT model gains 3--56 entity words per set and is positive on every set. At the utterance level it is close to even on IS21 and VoxPopuli, because RL also rewrites some correct non-entity words, and positive elsewhere. The fixed-SI RL model's entity ``fixes'' are mostly recovered truncations rather than better spelling.

Table~\ref{tab:t20} shows what RL changes in the output. RL learns to keep transcribing instead of stopping: deletions fall by 5--28\% (most on VoxPopuli, MLS and CommonVoice) and empty outputs on CommonVoice fall from 27 to 18, while insertions rise slightly and wrong list picks rise up to 1.7x, because the pick reward pushes the model to use the list. The same holds without a list: fixed-SI RL lowers deletions from 5.39\% to 4.12\% on CommonVoice and from 2.32\% to 1.70\% on FLEURS.

\paragraph{List size.} Table~\ref{tab:t21} compares 100- and 1000-entry lists on the same utterances. On the sets in Table~\ref{tab:t21}, the larger list costs 0.2--0.6 WER for the 20000-step SFT and RL models (4.1 for the 5000-step SFT model on CommonVoice) and 27--64\% more B-WER. The cause is wrong picks, which rise 2.3--4.2x. MLS is the extreme case (2.9 $\rightarrow$ 12.2 per 100 utterances), because its lists contain many similar-sounding book character names.

\begin{table}[!htbp]
\centering
\footnotesize
\setlength{\tabcolsep}{3pt}
\begin{adjustbox}{max width=\columnwidth}
\begin{tabular}{lccccc}
\toprule
Error type & \begin{tabular}[c]{@{}c@{}}Fixed-SI\\SFT\end{tabular} & \begin{tabular}[c]{@{}c@{}}Masked\\SFT 5000\end{tabular} & \begin{tabular}[c]{@{}c@{}}Masked\\SFT 20000\end{tabular} & \begin{tabular}[c]{@{}c@{}}Biasing\\RL\end{tabular} & \begin{tabular}[c]{@{}c@{}}Biasing RL,\\top-32\end{tabular} \\
\midrule
All entity-word errors & 18.12 & 4.62 & 3.86 & \textbf{3.38} & 3.60 \\
\midrule
Near-miss spelling & 9.45 & 1.31 & 1.16 & \textbf{1.05} & 1.09 \\
Deleted & 2.69 & 1.45 & 1.04 & \textbf{0.74} & 0.74 \\
Other substitution & 5.46 & 1.50 & 1.30 & \textbf{1.22} & 1.35 \\
Wrong list entry & 0.35 & 0.22 & 0.22 & 0.22 & 0.28 \\
Digits/non-ASCII & 0.16 & 0.14 & 0.14 & 0.14 & 0.14 \\
\bottomrule
\end{tabular}
\end{adjustbox}
\caption{Entity-word errors by type (\% of reference entity words), 100-entry lists, all sets pooled. The rows below the line add up to the first row. Wrong list entry means the entity word was replaced by another list entry. Digits/non-ASCII counts entity words containing digits or non-ASCII letters separately. The fixed-SI model has no list, so its ``wrong list entry'' value is chance overlap with the list.}
\label{tab:t18}
\end{table}

\begin{table}[!htbp]
\centering
\footnotesize
\setlength{\tabcolsep}{2.5pt}
\begin{adjustbox}{max width=\columnwidth}
\begin{tabular}{lcccccccc}
\toprule
\multirow{2}{*}{Test set} & \multicolumn{2}{c}{Deletions} & \multicolumn{2}{c}{Insertions} & \multicolumn{2}{c}{Wrong picks} & \multicolumn{2}{c}{Empty outputs} \\
\cmidrule(lr){2-3}
\cmidrule(lr){4-5}
\cmidrule(lr){6-7}
\cmidrule(lr){8-9}
 & SFT & RL & SFT & RL & SFT & RL & SFT & RL \\
\midrule
IS21 & 0.38 & 0.36 & 0.24 & 0.23 & 1.39 & 1.83 & 0 & 0 \\
VoxPopuli & 3.08 & 2.42 & 1.84 & 2.02 & 0.23 & 0.40 & 1 & 0 \\
FLEURS & 1.77 & 1.50 & 1.90 & 1.87 & 1.39 & 1.39 & 1 & 1 \\
MLS & 1.51 & 1.08 & 0.72 & 0.78 & 2.31 & 2.89 & 0 & 0 \\
CommonVoice 15 & 4.50 & 3.22 & 0.99 & 1.18 & 1.68 & 2.05 & 27 & 18 \\
\bottomrule
\end{tabular}
\end{adjustbox}
\caption{Output changes from masked SFT 20000 (SFT) to biasing RL (RL), 100-entry lists. Deletion and insertion rates in \%, wrong list picks per 100 utterances, and number of empty outputs.}
\label{tab:t20}
\end{table}

\begin{table}[!htbp]
\centering
\footnotesize
\setlength{\tabcolsep}{2.5pt}
\begin{adjustbox}{max width=\columnwidth}
\begin{tabular}{lccccccc}
\toprule
\multirow{2}{*}{Test set} & \multirow{2}{*}{Model} & \multicolumn{2}{c}{WER} & \multicolumn{2}{c}{B-WER} & \multicolumn{2}{c}{Wrong picks} \\
\cmidrule(lr){3-4}
\cmidrule(lr){5-6}
\cmidrule(lr){7-8}
 &  & 100 & 1000 & 100 & 1000 & 100 & 1000 \\
\midrule
IS21 & SFT 5000 & 2.93 & 3.26 & 3.04 & 4.80 & 0.88 & 2.03 \\
IS21 & SFT 20000 & 2.70 & 3.03 & 2.24 & 3.53 & 1.39 & 3.69 \\
IS21 & RL & 2.70 & 3.01 & 2.02 & 3.31 & 1.83 & 4.41 \\
MLS & RL & 8.15 & 8.36 & 3.74 & 4.94 & 2.89 & 12.15 \\
CommonVoice 15 & SFT 5000 & 15.20 & 19.26 & 9.03 & 12.39 & 1.37 & 4.89 \\
CommonVoice 15 & SFT 20000 & 14.11 & 14.56 & 8.54 & 10.82 & 1.68 & 5.10 \\
CommonVoice 15 & RL & 13.58 & 14.12 & 7.38 & 9.81 & 2.05 & 7.63 \\
\bottomrule
\end{tabular}
\end{adjustbox}
\caption{100- versus 1000-entry lists on the same utterances: WER and B-WER in \%, wrong list picks per 100 utterances. SFT 5000 and 20000 are masked SFT after 5000 and 20000 steps, and RL is biasing RL.}
\label{tab:t21}
\end{table}

\section{Top-$k$ Retrieval Details}
\label{sec:app_topk}
This appendix gives the retrieval-head sweep and per-set numbers for top-32 retrieval (\secref{sec:per_step_top_k_list_retrieval} and~\secref{sec:top_k_retrieval}).

\begin{figure}[!htbp]
\centering
\begin{tikzpicture}
\begin{axis}[name=top, paperbars, width=\linewidth, height=4.2cm, bar width=5pt, ybar=1pt,
    ymax=13.5, xtick={0,...,5}, xticklabels={IS21,TED,Vox,FLEURS,MLS,CV15},
    title={100-entry list}, ylabel={B-WER (\%)}, legend style={at={(0.02,0.99)}, anchor=north west}]
  \addplot[series1] coordinates {(0,2.02) (1,1.82) (2,4.72) (3,5.58) (4,3.74) (5,7.38)};
  \addplot[series2, barlabels1] coordinates {(0,2.21) (1,2.48) (2,4.86) (3,5.81) (4,4.00) (5,7.61)};
  \legend{No pruning, Top-32 retrieval}
\end{axis}
\begin{axis}[at={($(top.below south west)+(0,-0.35cm)$)}, anchor=above north west,
    paperbars, width=\linewidth, height=4.2cm, bar width=5pt, ybar=1pt,
    ymax=13.5, xtick={0,...,5}, xticklabels={IS21,TED,Vox,FLEURS,MLS,CV15},
    title={1000-entry list}, ylabel={B-WER (\%)}]
  \addplot[series1] coordinates {(0,3.31) (1,3.31) (2,5.21) (3,6.12) (4,4.94) (5,9.81)};
  \addplot[series2, barlabels1] coordinates {(0,4.18) (1,4.13) (2,5.49) (3,8.53) (4,6.40) (5,12.24)};
\end{axis}
\end{tikzpicture}%
\caption{B-WER with all entries visible and with top-32 retrieval, for 100- and 1000-entry lists.}
\label{fig:f6both}
\end{figure}
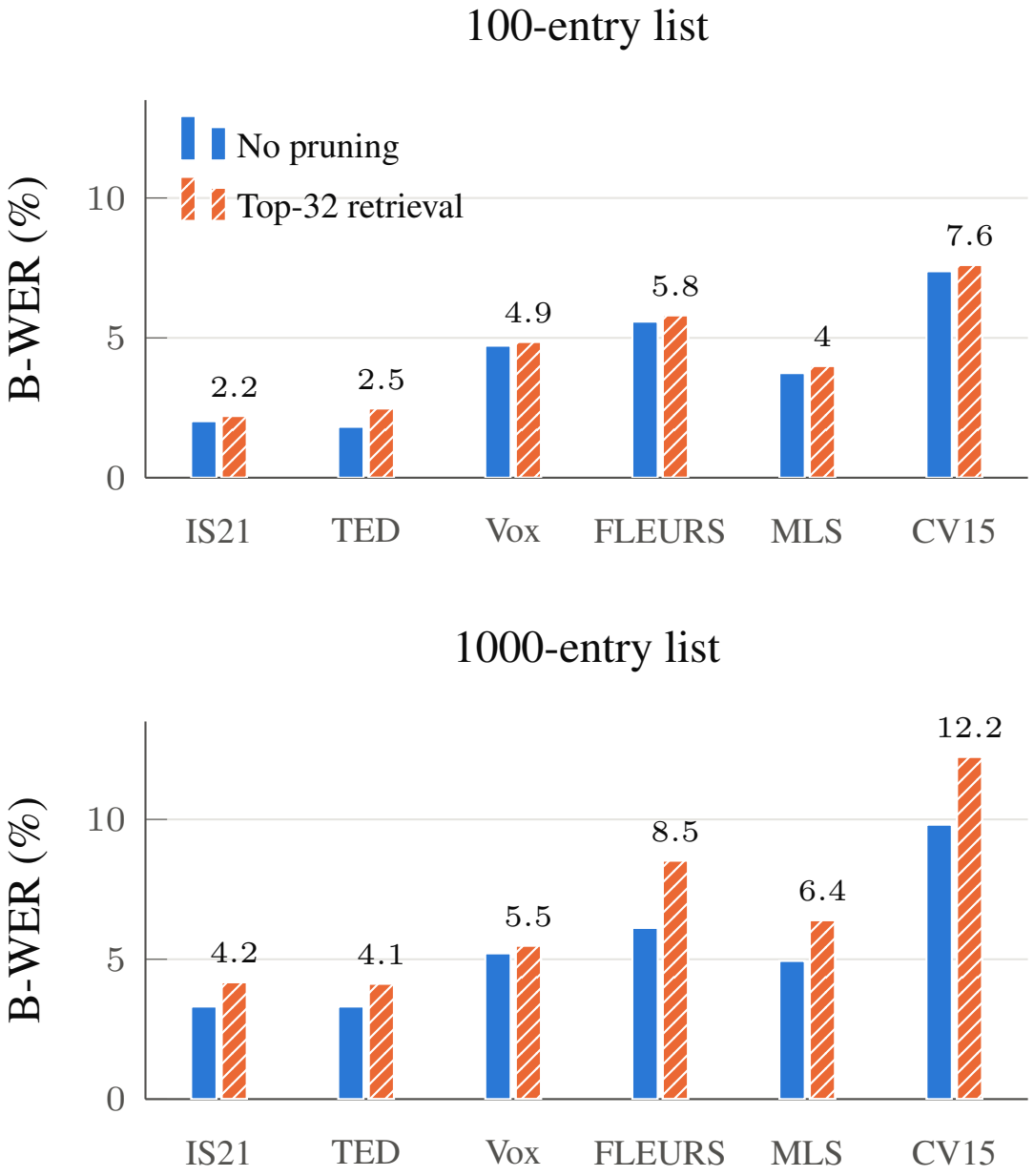

Figure~\ref{fig:f6both} compares top-32 retrieval with attending to the whole list, per test set and for both list sizes (Table~\ref{tab:t23} gives the numbers). With 100-entry lists, top-32 keeps a third of the list and costs only 0.3 B-WER on average (4.21 $\rightarrow$ 4.50), and U-WER barely changes (8.37 $\rightarrow$ 8.41 on average). With 1000-entry lists it keeps 3.2\% of the list and costs 1.4 B-WER (5.45 $\rightarrow$ 6.83), with the largest losses on FLEURS, CommonVoice and MLS. In WER terms, the move from 100 to 1000 entries costs more (+0.22) than top-32 does (+0.05 at 100 entries, +0.13 at 1000), but for entity words the two costs are similar.

Table~\ref{tab:t23} gives the per-set comparison between the full list and top-32, with the number of entity words that top-32 fixes and breaks. With 100 entries the net loss is 3--22 entity words per set, and with 1000 entries it is 6--104, and in B-WER terms FLEURS, MLS and CommonVoice lose the most (1.5--2.4 points).

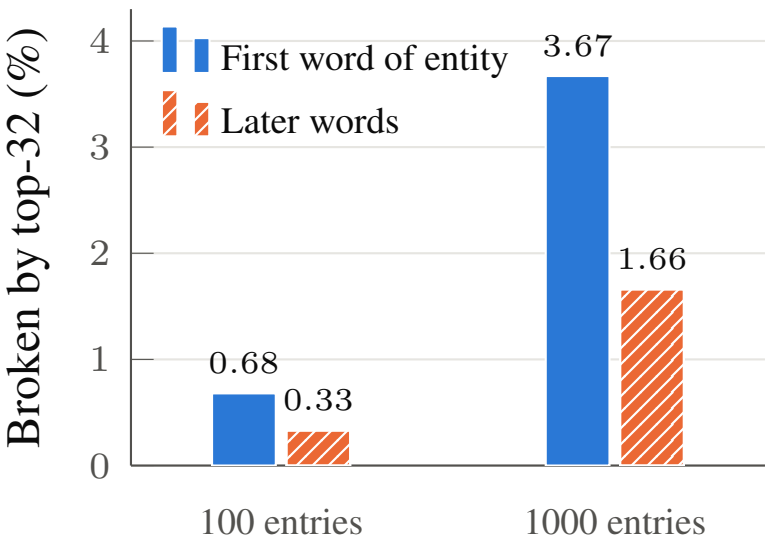
\begin{figure}[!htbp]
\centering
\begin{tikzpicture}
\begin{axis}[paperbars, width=0.75\columnwidth, height=4.6cm, bar width=12pt, ybar=2pt,
    ymax=4.3, ylabel={Broken by top-32 (\%)},
    xtick={0,1}, xticklabels={100 entries,1000 entries}, enlarge x limits=0.45,
    legend style={at={(0.02,0.99)}, anchor=north west}]
  \addplot[series1, barlabels2] coordinates {(0,0.68) (1,3.67)};
  \addplot[series2, barlabels2] coordinates {(0,0.33) (1,1.66)};
  \legend{First word of entity, Later words}
\end{axis}
\end{tikzpicture}
\caption{Share of entity words that top-32 breaks (correct with the full list, wrong with top-32), by position in a multi-word entity. Broken first words: 27 (100 entries) and 146 (1000 entries) of 3,979. Broken later words: 18 and 90 of 5,423.}
\label{fig:f7}
\end{figure}

\begin{table}[!htbp]
\centering
\footnotesize
\setlength{\tabcolsep}{3.5pt}
\begin{adjustbox}{max width=\columnwidth}
\begin{tabular}{lccccc}
\toprule
\multirow{2}{*}{Layer} & \multirow{2}{*}{Head} & \multirow{2}{*}{Top-1} & \multirow{2}{*}{Top-8} & \multicolumn{2}{c}{Top-32 query} \\
\cmidrule(lr){5-6}
 & & & & \begin{tabular}[c]{@{}c@{}}Previous\\step (used)\end{tabular} & \begin{tabular}[c]{@{}c@{}}Same\\step\end{tabular} \\
\midrule
\textbf{13} & \textbf{5} & \textbf{0.683} & \textbf{0.922} & \textbf{0.970} & \textbf{0.994} \\
13 & 11 & 0.473 & 0.766 & 0.928 & 0.988 \\
13 & 8 & 0.497 & 0.820 & 0.922 & 0.994 \\
13 & 7 & 0.527 & 0.778 & 0.922 & 1.000 \\
9 & 14 & 0.246 & 0.605 & 0.808 & 0.826 \\
\bottomrule
\end{tabular}
\end{adjustbox}
\caption{Head sweep on 100 IS21 utterances with 1000-entry lists: recall of the true entity in the head's top-k entries when its token is emitted.}
\label{tab:t22}
\end{table}

\begin{table}[!htbp]
\centering
\footnotesize
\setlength{\tabcolsep}{2.5pt}
\begin{adjustbox}{max width=\columnwidth}
\begin{tabular}{lccccccc}
\toprule
\multirow{2}{*}{Test set} & \multirow{2}{*}{List} & \multicolumn{2}{c}{WER} & \multicolumn{2}{c}{B-WER} & \multicolumn{2}{c}{Entity words} \\
\cmidrule(lr){3-4}
\cmidrule(lr){5-6}
\cmidrule(lr){7-8}
 &  & Full & Top-32 & Full & Top-32 & Fixed & Broken \\
\midrule
IS21 & 100 & 2.70 & 2.72 & 2.02 & 2.21 & 7 & 29 \\
TED-LIUM 3 & 100 & 5.33 & 5.38 & 1.82 & 2.48 & 1 & 5 \\
VoxPopuli & 100 & 8.92 & 8.95 & 4.72 & 4.88 & 1 & 5 \\
FLEURS & 100 & 9.59 & 9.72 & 5.58 & 5.81 & 2 & 5 \\
MLS & 100 & 8.15 & 8.17 & 3.74 & 4.00 & 8 & 26 \\
CommonVoice 15 & 100 & 13.58 & 13.65 & 7.38 & 7.61 & 12 & 20 \\
IS21 & 1000 & 3.01 & 3.10 & 3.31 & 4.18 & 32 & 128 \\
TED-LIUM 3 & 1000 & 5.41 & 5.43 & 3.31 & 4.13 & 5 & 11 \\
VoxPopuli & 1000 & 8.94 & 8.97 & 5.19 & 5.52 & 7 & 17 \\
FLEURS & 1000 & 9.76 & 9.98 & 6.12 & 8.53 & 1 & 32 \\
MLS & 1000 & 8.36 & 8.47 & 4.94 & 6.40 & 30 & 134 \\
CommonVoice 15 & 1000 & 14.12 & 14.40 & 9.81 & 12.24 & 26 & 110 \\
\bottomrule
\end{tabular}
\end{adjustbox}
\caption{Full list versus top-32 (biasing RL): WER and B-WER in \%, and entity words fixed and broken by top-32. VoxPopuli uses all 1,834 utterances here, so its numbers differ slightly from Tables~\ref{tab:t6} and~\ref{tab:t7}, which keep only the 1,744 utterances that can be paired with the fixed-SI decode.}
\label{tab:t23}
\end{table}

\section{Qualitative Examples}
\label{sec:app_hard}
\label{sec:qualitative_analysis}
\begin{table}[!htbp]
\centering
\footnotesize
\setlength{\tabcolsep}{3pt}
\newcommand{\casehead}[1]{\multicolumn{2}{@{}l}{\textit{#1}}\\}
\begin{tabularx}{\columnwidth}{@{}>{\raggedright\arraybackslash}p{0.41\columnwidth}>{\raggedright\arraybackslash}X@{}}
\toprule
Reference & Output \\
\midrule
\casehead{List fixes spelling (IS21)}
cried he waving the \textbf{lanthorn} before him & no list: ``the \entbad{lantern}'', list: ``the \entgood{lanthorn}'' \\
\addlinespace
\casehead{List fixes name (FLEURS)}
beyond wednesday's event \textbf{carpanedo} competed & no list: ``\entbad{carpinito}'', list: ``\entgood{carpanedo}'' \\
\addlinespace
\casehead{List rescues utterance (CommonVoice)}
including \textbf{bob hope betty grable} and \textbf{rita hayworth} & no list: ``including \entbad{obo} \entbad{bede} \entbad{grabel} and \entbad{rhetor} \entbad{hewers}'', list: ``including \entgood{bob} \entgood{hope} \entgood{betty} \entgood{grable} and \entgood{rita} \entgood{hayworth}'' \\
\addlinespace
\casehead{RL completes truncation (CommonVoice)}
the fire that arose in the wooden \textbf{kremlin} was put out & SFT: ``the world war two'', RL: ``the world war two wooden \entgood{kremlin} was put out'' \\
\addlinespace
\casehead{RL regression (FLEURS)}
by having a \textbf{schengen} visa & SFT: correct, RL: ``\entbad{shenzhen}'' \\
\addlinespace
\casehead{Top-32 first-word loss (VoxPopuli, 1000 entries)}
china and \textbf{saudi arabia} & full list: correct, top-32: ``\entbad{soda} arabia'' \\
\addlinespace
\casehead{Top-32 first-word loss (FLEURS)}
\textbf{sachin tendulkar} and \textbf{rahul dravid} & full list: correct, top-32: ``\entbad{shelton} tendulkar'' \\
\bottomrule
\end{tabularx}
\caption{Example outputs (normalized). Entity words are in bold. In the outputs, green bold marks entities transcribed correctly with the list and red italics mark wrong words.}
\label{tab:t25}
\end{table}

This appendix lists hard entities from the public test sets that only the biasing model transcribes correctly (\secref{sec:top_k_retrieval}).

Table~\ref{tab:t25} shows typical cases. The list fixes spellings that the audio alone cannot reveal (``lanthorn'', ``Carpanedo'') and rescues whole utterances on hard CommonVoice audio. Failures fall into three groups. The first is hard audio where both models fail and the biasing model grabs a list word. The second is a frequent near-homophone replacing a correct list entry (``schengen'' $\rightarrow$ ``shenzhen'' after RL), and the third is the first-word losses of top-32. Among the remaining entity errors of the biasing RL model, near-miss spellings account for 1.05 points, deletions for 0.74, other substitutions for 1.22, and wrong list picks for only 0.22, with 100-entry lists (Table~\ref{tab:t18}).

Table~\ref{tab:t26} collects some of the hardest entities that the biasing model gets right. We select them from the full test sets with four criteria. Our biasing RL model, given a 1000-entry list, outputs the whole reference exactly. The entity is also correct with a 100-entry list and with top-32 retrieval. Neither no-list model (fixed-SI SFT and fixed-SI RL) produces it, and on CommonVoice, Whisper large-v2 misses it too. Hundreds of entity occurrences meet these criteria (883 in utterances of at most 22 words), and the table shows those that the no-list output distorts most. Without a list, the models write a plausible English word or a phonetic spelling: Herodotus becomes ``rhododendrons'', and the Iroquois become ``ukraine'' for fixed-SI RL and ``uruguay'' for Whisper large-v2. With the list, they come out exactly, including multi-word names such as Giancarlo Fisichella and a six-word place name.

\begin{table}[!htbp]
\centering
\footnotesize
\setlength{\tabcolsep}{3pt}
\newcommand{\sethead}[1]{\multicolumn{3}{@{}l}{\textit{#1}}\\}
\begin{tabularx}{\columnwidth}{@{}>{\raggedright\arraybackslash}p{0.38\columnwidth}>{\raggedright\arraybackslash\hsize=1.15\hsize}X>{\raggedright\arraybackslash\hsize=0.85\hsize}X@{}}
\toprule
Reference (our output with a 1000-entry list) & Fixed-SI RL, no list & Whisper large-v2, no list \\
\midrule
\sethead{IS21}
\entgood{fauchelevent} thought that it was an orison \ldots{} & ``\entbad{fosdiveaux}'' & - \\
and i \entgood{sicut} \entgood{terra} sine aqua & ``\entbad{siccartarus} \entbad{inaqua}'' & - \\
\addlinespace
\sethead{TED-LIUM 3}
so according to \entgood{herodotus} they invented dice games \ldots{} & ``\entbad{rhododendrons}'' & - \\
\ldots{} his career in the \entgood{mikumi} \entgood{national} \entgood{park} in africa & ``\entbad{macumazana} national park'' & - \\
\addlinespace
\sethead{VoxPopuli}
\ldots{} the resignation of \entgood{professor} \entgood{ghalioun} as chairman of the snc & ``professor \entbad{gallium}'' & - \\
\addlinespace
\sethead{FLEURS}
\entgood{giancarlo} \entgood{fisichella} lost control of his car \ldots{} & ``\entbad{john} \entbad{carlo} \entbad{ficicella}'' & - \\
\entgood{aerosmith} have cancelled their remaining concerts \ldots{} & ``\entbad{erewhonth}'' & - \\
\ldots{} most have shade provided by \entgood{pohutukawa} \entgood{trees} & ``\entbad{pahotowahs} trees'' & - \\
\addlinespace
\sethead{CommonVoice}
\ldots{} secure the friendship of the \entgood{iroquois} & ``\entbad{ukraine}'' & ``\entbad{uruguay}'' \\
badian is southwest of \entgood{cebu} \entgood{city} & ``\entbad{fabiani's} southwest \entbad{was} \entbad{obesity}'' & ``\entbad{faryan} is southwest of \entbad{serbia} city'' \\
it is part of the \entgood{blacksburg} \entgood{christiansburg} \entgood{radford} \entgood{metropolitan} \entgood{statistical} \entgood{area} & ``\entbad{blackbird} \entbad{christianburg} \entbad{rodeo} metropolitan \ldots{}'' & ``\entbad{blackburn} \entbad{kistenburg} \entbad{rodroff} metropolitan \ldots{}'' \\
\entgood{port} \entgood{de} \entgood{paix} is served by \entgood{port} \entgood{de} \entgood{paix} airport & ``\entbad{porto} \entbad{peigues}'' & ``port \entbad{dupage}'' \\
\ldots{} developed by \entgood{jerrold} \entgood{katz} in his book realistic rationalism & ``\entbad{charles} \entbad{catesby's}'' & ``\entbad{gerald} katz'' \\
\bottomrule
\end{tabularx}
\caption{Hard entities transcribed correctly with a list (normalized text, entities in bold, ``\ldots{}'' marks omitted words). Green bold: entities our model transcribes correctly with the list, and red italics mark wrong words written by the systems without a list. Whisper large-v2 was decoded only on CommonVoice.}
\label{tab:t26}
\end{table}

\end{document}